%% file: main.tex
\documentclass[11pt, a4paper, logo, copyright]{pluralisresearchiclr}
\input{math_commands.tex}

\ifdefined\pdfinfoomitdate \pdfinfoomitdate 1 \pdftrailerid{redacted}\fi

\usepackage{array}
\usepackage{flafter}
\usepackage{placeins}
\usepackage{xurl}

\newcommand{\denserule}{\specialrule{\lightrulewidth}{-0.35ex}{0.35ex}}

\renewcommand{\eqref}[1]{\textup{(\ref{#1})}}
\newtheorem{theorem}{Theorem}[section]
\newtheorem{proposition}[theorem]{Proposition}
\newtheorem{lemma}[theorem]{Lemma}

\theoremstyle{definition}

\newtheorem{assumption}[theorem]{Assumption}
\theoremstyle{remark}
\newtheorem{remark}[theorem]{Remark}

\title{SSN++: Layerwise Subspace Networks for Low-Bandwidth Pipeline Training}
\correspondingauthor{evan.markou@anu.edu.au and aj@pluralis.ai}
\renewcommand{\today}{}

\author{Evan~Markou\textsuperscript{*}, Thalaiyasingam~Ajanthan, Sameera~Ramasinghe, Hadi~Mohaghegh~Dolatabadi,
Chamin~P~Hewa~Koneputugodage, Violetta~Shevchenko, Karol~Pajak, James~Snewin, Harry~Xi,
Shamane~Siriwardhana, Erfan~Miahi, Rodney~O'Donnell and Alexander~Long\\
{\Affilfont Pluralis Research, \textsuperscript{*}Work done during an internship at Pluralis Research}}

\begin{abstract}
Subspace networks (SSNs) make pipeline-parallel training
communication-efficient by constraining every layer to write into one shared
low-dimensional subspace. This ensures lossless compression of activations and gradients at pipeline boundaries. 
This shared subspace, however, limits the expressivity of the model, and with it the loss an SSN can reach relative to an uncompressed
transformer. We propose SSN++, which removes this constraint without
additional communication. We let each layer, attention and the MLP within it, and each
group of their hidden features write into a subspace of its own. Together,
these exceed the rank of the shared subspace at equal parameters. We add
learned gates that choose what each layer passes on,
and we introduce a norm-preserving orthogonal transform that losslessly
transports each compressed activation from one layer's subspace into the
next. Because the compressed
activations of preceding tokens have already crossed the boundary, we also decode each
layer's input from them with a learned causal filter,
raising its rank beyond one subspace. We also show that the random
subspaces of SSNs and SSN++ spread activations like rotation-based quantisers, which makes their
communication amenable to quantisation, and we spend the saved bits on a
higher rank. Our approximation theory results and empirical measurements during training,
on models from 229M to 2B parameters, support each choice. Across all sizes, SSN++ outperforms a parameter-matched
SSN in loss and eval accuracy at equal communication. Relative to the
uncompressed transformer, we close 58 to 78\% of the matched SSN's loss gap
with quantised communication, while training 12 to 26 times faster per update
over 200\,Mb/s links. Most of the loss that compression costs can thus be recovered
without extra communication, which improves the trade-off between efficiency
and model quality and makes training over internet-grade links a more viable
alternative to a single data centre.
\end{abstract}

\begin{document}
\maketitle

\input{sections/introduction}
\input{sections/preliminaries}

\input{sections/architecture}

\input{sections/experiments}
\input{sections/results}
\input{sections/discussion}
\input{sections/conclusion}

\clearpage
\subsubsection*{Reproducibility statement}
Appendix~\ref{app:architecture-details} defines every component of SSN++, and
Appendices~\ref{lin:section}, \ref{dec:section}, and~\ref{sec:boundary} state
the assumptions and complete proofs of the theoretical results. The model
configurations, parameter counts, and communication volumes are in
Appendix~\ref{app:setup-models} and Tables~\ref{tab:communication-config}
and~\ref{tab:current-parameter-ledger}, the MAPL implementation in
Appendix~\ref{app:baseline-adaptations}, and the data, training budgets,
optimiser, evaluation protocol, and aggregation of the reported losses in
Appendix~\ref{app:budgets-evaluation}.
Appendices~\ref{app:communication-computation} and~\ref{app:pipeline-timing}
describe the byte accounting and the timing protocols. The populations, statistics, and
definitions behind the representation analyses and the training-dynamics
measurements are in Appendices~\ref{app:superposition},
\ref{app:design-analysis}, and~\ref{app:dyn-protocol}.

\subsubsection*{AI use statement}
We used generative AI tools to draft and edit parts of the manuscript. We
reviewed all AI-assisted text and take responsibility for the final content of
this work.

\bibliographystyle{plainnat}
\bibliography{references}
\clearpage
\appendix
\section*{Organisation of the appendices}
Appendix~\ref{app:extended-related-work} extends the related work, and
Appendix~\ref{app:architecture-details} gives the implementation details of
SSN++. Appendices~\ref{lin:section}, \ref{dec:section},
and~\ref{sec:boundary} develop the theory of grouped output projections, of
decoding from preceding tokens, and of the stage boundary, each followed by
its proofs. Appendices~\ref{app:experimental-details} and~\ref{app:evidence}
give the experimental setup and the additional results.
Appendices~\ref{app:superposition}, \ref{app:design-analysis},
and~\ref{app:fresh-measurements} interpret the superposition measurements,
report the measurements behind the design choices, and follow SSN++ through
training.

\input{sections/extended_related_work}
\FloatBarrier
\input{sections/architecture_details}
\FloatBarrier
\input{sections/linear_theory}
\input{sections/linear_proofs}
\FloatBarrier
\input{sections/decoder_theory}
\input{sections/decoder_proofs}
\FloatBarrier
\input{sections/boundary_theory}
\input{sections/boundary_proofs}
\FloatBarrier
\input{sections/experimental_details}
\FloatBarrier
\input{sections/evidence_appendix}
\FloatBarrier
\input{sections/superposition_appendix}

\FloatBarrier
\input{sections/design_analysis_appendix}
\FloatBarrier
\input{sections/probe_results_appendix}
\FloatBarrier

\end{document}

%% file: math_commands.tex
\usepackage{amsmath,amsfonts,bm, amssymb}
\usepackage{mathrsfs}

\newcommand{\C}{\mathrm{C}}

\def\eqref#1{equation~\ref{#1}}

\def\1{\bm{1}}

\DeclareMathAlphabet{\mathsfit}{\encodingdefault}{\sfdefault}{m}{sl}
\SetMathAlphabet{\mathsfit}{bold}{\encodingdefault}{\sfdefault}{bx}{n}

\usepackage{xspace}
\makeatletter
\DeclareRobustCommand\onedot{\futurelet\@let@token\@onedot}
\def\@onedot{\ifx\@let@token.\else.\null\fi\xspace}

\makeatother

%% file: sections/introduction.tex
\section{Introduction}
\label{sec:introduction}

Pipeline parallelism trains a transformer across devices by placing
successive layers on different accelerators, so activations and gradients
cross device boundaries throughout training~\citep{huang2019gpipe}. Over
limited bandwidth, as in heterogeneous and geographically distributed
settings~\citep{ryabinin2023swarm, avraham2026agora}, this communication can leave the
available compute idle. Subspace networks (SSNs) remove most of this cost
by construction~\citep{ramasinghe2025protocol}. Every attention and MLP output
projection writes into one shared subspace of dimension $k$, much smaller than
the model width, so the residual stream between any two layers is the token
embedding plus $k$ coefficients in that subspace. Stages exchange only these compressed activations and their
gradients, and because the receiving stage rebuilds the residual stream
exactly, the compression is lossless in both the forward and the backward
pass.

The shared subspace that makes compression lossless also limits what the
model can represent. Every layer, and both of its sublayers, attention and the
MLP, must write into the same $k$ directions, although different computations generally
prefer different directions, and features superposed in few
dimensions~\citep{elhage2022superposition} interfere more when all
computations share one space. The input of each layer is limited in the same
way, since apart from the token embedding it lies in that $k$-dimensional
subspace. At the ranks that make communication feasible over internet-links,
SSNs therefore reach a higher loss than uncompressed transformers trained on
the same number of tokens. We ask \emph{whether the capacity of the model can be
increased at all while its communication stays lossless and as small as
before, and how much of the loss gap this would close.}

Our work, SSN++ (Figure~\ref{fig:layerwise-construction}),
is a layerwise subspace network whose layers have many more
output directions than $k$ and inputs that are no longer confined to one
$k$-dimensional subspace, while the volume communicated between layers is
unchanged. On the output side,
attention and the MLP write into
separate subspaces that differ between layers, and the output projection of
each sublayer is split further into groups of hidden features, each writing
into its own subspace. This grouping applies to any attention or MLP layer.
With grouped-query
attention (GQA)~\citep{ainslie2023gqa}, the key--value heads give a natural
number of attention groups.
The MLP has no such structure, and we split its hidden
features into the same number of equal groups.
Learned gates aggregate the
group outputs into the $k$ transmitted coefficients, and an orthogonal
transform between consecutive subspaces preserves every compressed activation
and gradient, so communication stays lossless. On the input side, the
compressed activations of the preceding tokens have already crossed the
boundary, so the receiving layer can use them at no extra communication.
SSN++ decodes each token from them as well as from its own compressed
activation, with a learned causal finite impulse response (FIR) filter. Finally, SSN subspaces are
random orthonormal bases, which spread activations across hidden channels in
the way rotation-based quantisers do~\citep{ashkboos2024quarot}, and the
compressed activations of trained SSNs are free of outlier coordinates. They
therefore tolerate integer quantisation, and we spend the
saved bits on a higher rank at the same number of transmitted bytes. We make the following contributions:
\begin{itemize}[leftmargin=*]
 \item We introduce SSN++, which increases the capacity of
 SSNs inside each layer at the same lossless communication volume, motivate
 each change with measurements of rank and superposition, and show that during
 training it uses increasingly many directions beyond the transmitted rank.
 \item We provide theoretical arguments for why sharing one
 subspace limits capacity and why SSN++ raises it at equal communication
 through separate and grouped output projections and decoding from preceding
 tokens, and bound the error added by quantisation.
 \item At three model sizes, SSN++ lowers cross-entropy loss and raises eval
 accuracy at equal communication volume, and over 200\,Mb/s links it trains
 12 to 26 times faster than the uncompressed transformer.
\end{itemize}

\subsection{Related Work}
Low-rank gradient and parameter methods reduce optimisation or adaptation
costs~\citep{vogels2019powersgd,zhao2024galore,hu2022lora}, while data-aware
compression and layer-specific rotations motivate different approximation
spaces across a transformer~\citep{wang2025svdllm,ashkboos2024slicegpt}.
MAPL instead learns narrow representations between
layers~\citep{janson2026mapl}, whereas our focus is the
capacity and training dynamics of the computation around lossless SSN
communication. Appendix~\ref{app:extended-related-work} discusses related work
in more detail.

%% file: sections/preliminaries.tex
\section{Preliminaries}
\label{sec:preliminaries}
\label{sec:architecture}

\paragraph{Why pipeline compression must be lossless.}
In pipeline-parallel training each stage boundary carries every token's
$d$-dimensional residual stream forward and its gradient backward, $4d$ bytes
per token in BF16 precision. Compressing these tensors is harder than
compressing parameter gradients in data parallelism, where an error only
perturbs the update and can be corrected by error
feedback~\citep{vogels2019powersgd}. In a pipeline, an error at one boundary changes the
input of every later layer in the forward pass and the gradient of every
earlier layer in the backward pass, errors from successive boundaries
compound, and they recur at every update, which is why the effect of
activation compression on training must be evaluated separately from its
savings~\citep{bian2024activations}. Exact compression, such as SSNs~\citep{ramasinghe2025protocol}, avoids this
altogether, because the partitioned model then computes the same function and
gradients as the unpartitioned one.

\begin{figure}[t]
 \centering
 \includegraphics[width=\linewidth]{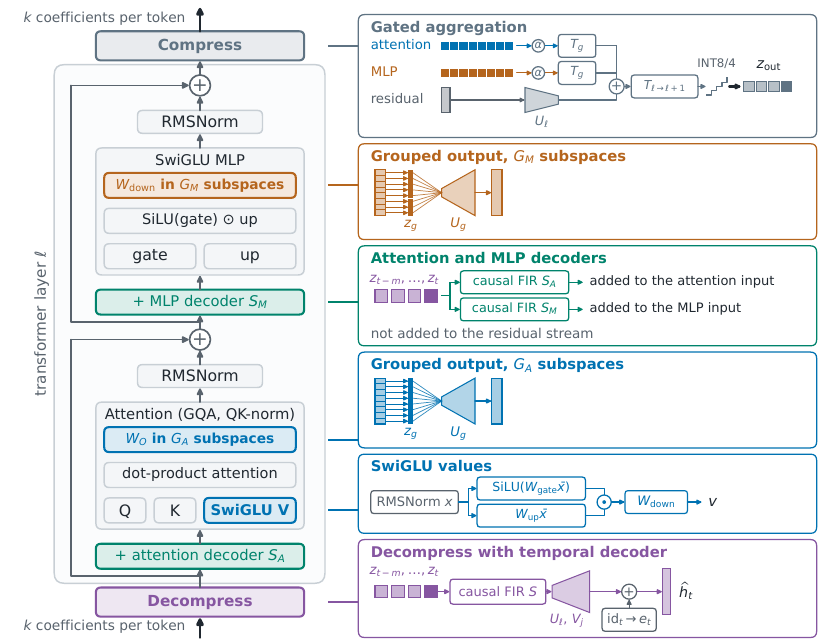}
 \caption{One SSN++ layer between two stage boundaries. Grey is the SSN layer,
 which normalises each sublayer output with a parameter-free RMSNorm and uses
 QK-norm, and colour marks the SSN++ additions. The receiving layer
 decompresses its input in its own basis $U_\ell$ from the locally
 reconstructed token embedding, the current compressed activation, and a
 temporal decoder $S$ over the last $m$ ones (Eq.~\ref{eq:compact-synthesis}), while
 separate attention and MLP decoders $S_A$ and $S_M$, causal filters of the same
 form, add to the sublayer inputs only. Attention uses a SwiGLU value map, and both output projections
 write through $G_A$ and $G_M$ group subspaces (Eq.~\ref{eq:compact-writer}). The
 sending side aggregates three inputs, the gated attention and MLP group
 outputs and the rest of the residual stream projected onto $U_\ell$, and
 transforms the result into the basis of the next
 layer (Eq.~\ref{eq:compact-fold}).}
 \label{fig:layerwise-construction}
\end{figure}

\paragraph{SSNs.}
Let $d$ be the residual width, $k\ll d$ the rank of the compressed
activations, and $U\in\mathbb R^{d\times k}$ an orthonormal basis with
$U^\top U=I_k$. An SSN makes compression exact by constraining every
attention and MLP output projection to write into the span of
$U$~\citep{ramasinghe2025protocol}. Residual addition then keeps the
residual stream $h_t\in\mathbb R^{1\times d}$ of token $t$ in the form
$h_t=e_t+z_tU^\top$ with $z_t\in\mathbb R^{1\times k}$, where
$e_t\in\mathbb R^{1\times d}$ is a fixed embedding of the token and
$z_t$ collects the coefficients, in the basis $U$, of all outputs added so
far, which we call the compressed activation of token $t$. Each stage
recomputes $e_t$ from the token identifier, so the forward boundary needs
only the $k$ coefficients $z_t$. The training loss $L$ depends on the sending
stage only through $z_t$, so the backward boundary needs only
$\partial L/\partial z_t=(\partial L/\partial h_t)U$, which is again $k$
numbers per token. Both directions are exact and together cost $4k$ bytes per token.
The price is that every output projection of every layer
must share the same $k$ directions, which is the constraint that SSN++ relaxes
while keeping the exact $k$-dimensional boundary
(Section~\ref{sec:layerwise-ssn}).

\paragraph{Projection and reparametrisation.}
The original SSN enforces the constraint by projection, storing full output
matrices $W\in\mathbb R^{d\times p}$ and projecting them back after each
optimiser step, $W\leftarrow UU^\top W$. The reparametrised version of
SSN~\citep{avraham2026agora} instead writes each output projection as
$W=UB$ with $B\in\mathbb R^{k\times p}$, so that $xW^\top=(xB^\top)U^\top$,
and learns $B$ directly. Both describe the same set of weight matrices, since
every projected matrix equals $UB$ with $B=U^\top W$ and every $UB$ is
unchanged by projection, and under plain gradient descent they follow the
same trajectory, because a step on $B$ moves $W=UB$ by
$-\eta\,UU^\top\nabla_WL$, exactly the projected step. The reparametrisation
stores $kp$ trainable coefficients instead of $dp$, a factor of $d/k$ fewer,
shrinks the optimiser state by the same factor, and needs no
projection, although AdamW then normalises updates in the coordinates of $B$
rather than $W$. We adopt the reparametrised form of the SSN~\citep{avraham2026agora}, which we improve upon in the next section.

\paragraph{Measuring expressivity through superposition.}
A rank-$k$ subspace always has $k$ independent directions, so its rank alone
cannot tell how much a constrained layer expresses. Networks represent more
features than they have dimensions by superposing sparse features along
overlapping directions, at the price of interference that grows with the
overlap~\citep[Proposition~\ref{sp:prop:matchedfilter};][]{elhage2022superposition}. What a rank-$k$ subspace can express
therefore depends on how many features it carries at once and how cleanly it
separates them.
To compare subspace designs, we treat the output direction of each MLP hidden unit as a
feature and measure the first as the number of features active at once, the
inverse participation ratio of their per-token energy shares divided by $k$
($\bar s$ in Eq.~\eqref{sp:eq:measures}), and the second as the Welch ratio
($W$ in Eq.~\eqref{sp:eq:measures}), the mean squared overlap of the unit
output directions divided by its lower bound in
Eq.~\eqref{sp:eq:welch}~\citep{welch1974bounds}, which is one for the tightest
possible packing. For the computation inside a
layer we track the
participation ratio $r_{\rm PR}(C)=\operatorname{tr}(C)^2/\operatorname{tr}(C^2)$
of an output covariance $C$, its effective number of directions, and the
fraction $\tau_k(C)/\operatorname{tr}C$ of its spectral mass beyond the leading
$k$ (Theorem~\ref{lin:covariance}). Because overlap cannot
tell whether superposed outputs reinforce or cancel, we also measure their
signed interactions and intervene on the computation that uses each output
(Appendices~\ref{app:superposition} and~\ref{app:dyn-capacity}).

%% file: sections/architecture.tex
\section{SSN++}
\label{sec:layerwise-ssn}

SSN++ keeps the lossless exchange of $k$ coefficients per token between
layers and removes the requirement that every output projection share one
subspace, adding capacity inside each layer without changing what is
communicated (Figure~\ref{fig:layerwise-construction} and
Appendix~\ref{app:architecture-details}).
With $G$ groups per sublayer and $m$ preceding tokens, the
outputs of a sublayer can reach rank $\min\{d,Gk\}$ and its decoded inputs
rank $(m+1)k$, against $k$ for both in an SSN, while each token still
transmits $k$ coefficients (Propositions~\ref{lin:fixedgroup}
and~\ref{dec:prop:rank}). Appendices~\ref{lin:section}, \ref{dec:section},
and~\ref{sec:boundary} state and prove the results cited in this section.

\subsection{Layer-specific subspaces without loss of information}
\label{sec:frame-hierarchy}

Low rank does not imply a common orientation. For output projections with
update second moments $C_j$ and $\tau_k(C)=\sum_{i>k}\lambda_i(C)$, the sum of
all but the $k$ largest eigenvalues $\lambda_i(C)$ of $C$, the optimal shared
subspace incurs an extra expected projection error of exactly
$\Gamma_k=\tau_k(\sum_jC_j)-\sum_j\tau_k(C_j)\ge0$, which vanishes only when
all projections admit a common optimal rank-$k$ projector
(Theorem~\ref{lin:covariance}), and relaxing the shared-subspace constraint
from the whole network to layers, sublayers, and groups can only reduce the
best error
(Theorem~\ref{lin:refinement}). SSN++ therefore first gives each layer its own
subspace, although for random subspaces this benefit is measured rather than
implied by $\Gamma_k$. A compressed activation must then change basis between layers, and
projecting it, which multiplies it by $U_s^\top U_r$, would shrink it by the
cosines of the principal angles between the two subspaces. We instead align
the two bases with the closed-form solution of the orthogonal Procrustes
problem $T_{s\to r}=\arg\min_{T\in O(k)}\|U_s-U_rT^\top\|_F$~\citep{schonemann1966procrustes},
which for the singular value decomposition $U_s^\top U_r=P\Sigma Q^\top$ is
\begin{equation}
 T_{s\to r}=PQ^\top=\operatorname{polar}(U_s^\top U_r),
 \qquad z_r=z_sT_{s\to r}.
 \label{eq:compact-transport}
\end{equation}
This rotation preserves the norms of the compressed activation and its
gradient and is exactly invertible, so the change of basis loses no
information, and the receiving layer expresses the same coefficients in its
own subspace (Appendix~\ref{app:detail-frame-hierarchy},
Proposition~\ref{bd:transport}). In trained 1B models
(Appendix~\ref{app:superposition-hierarchy}), one subspace per layer makes the
output directions of the MLP interfere less, lowering the Welch ratio from
1.33 to 1.25, but leaves the loss
unchanged, because attention and the MLP of each layer
still compete for one subspace.

\subsection{Sublayer and group subspaces}
\label{sec:grouped-frames}

\paragraph{Attention and MLP subspaces.}
Separate subspaces $U_{\ell,A}$ and $U_{\ell,M}$ for attention and the MLP of
each layer turn this better packing into lower loss. The MLP outputs then pack
more tightly than those of an uncompressed model projected to the same rank
(Figure~\ref{fig:superposition-hierarchy}), and the model no
longer relies on one direction that attention and the MLP share
(Appendix~\ref{app:superposition-hierarchy}). The MLP also reads the
attention output in attention's own subspace, before anything is compressed.

\paragraph{Group subspaces.}
Each sublayer can also split its output projection into groups with
subspaces of their own. For sublayer $b\in\{A,M\}$, the input of the output
projection is partitioned into $G_b$ groups $x_{b,g}$, and
\begin{equation}
 z_{b,g}=x_{b,g}B_{b,g}^{\top},\qquad
 y_b=\sum_{g=1}^{G_b}z_{b,g}U_{b,g}^{\top}.
 \label{eq:compact-writer}
\end{equation}
The factors still hold $kp_b$ coefficients for input width $p_b$, but the
output can reach rank $\min\{d,\sum_g\min(k,p_g)\}$ instead of $k$
(Proposition~\ref{lin:fixedgroup}). This applies to any attention or MLP
layer, and only the number of groups must be chosen.

\paragraph{Choice of groups.}
The superposition view of Section~\ref{sec:preliminaries}
decides how to divide attention among groups. The
shared-subspace constraint costs nothing only when the computations use the same leading
directions (Theorem~\ref{lin:covariance}), and superposed outputs interfere
only when they are active together. For the contributions $z_{h,t}$ of heads
$h$ at tokens $t$, with covariances $C_h$, we therefore measure both
conditions, through a geometric affinity, the normalised overlap of two heads'
covariances, and a co-activation affinity, the correlation of their output
energies across tokens,
\begin{equation}
 A^{\rm geo}_{hh'}=
 \frac{\operatorname{tr}(C_hC_{h'})}
 {\sqrt{\operatorname{tr}(C_h^2)\operatorname{tr}(C_{h'}^2)}},
 \qquad
 A^{\rm co}_{hh'}=\operatorname{corr}_t
   \bigl(\|z_{h,t}\|^2,\|z_{h',t}\|^2\bigr).
 \label{eq:prelim-affinities}
\end{equation}
Heads with a high geometric affinity can share a subspace at little cost, and
grouping heads with a high co-activation affinity leaves different groups less
often active together, so that their outputs can be superposed in the one
transmitted activation with less interference
(Appendix~\ref{app:dyn-gates}). Spectral
clustering~\citep{ng2001spectral} of either affinity partitions the heads of a
layer into $G$ groups. We compare partitions with the adjusted Rand
index~\citep[ARI;][]{hubert1985comparing}, which is one for identical
partitions and zero in expectation for random ones, and score a consensus
partition by its mean ARI with the individual partitions
(Appendix~\ref{app:head-groups}).
Clustering the 32 query
heads of a layer by these affinities, with no knowledge of the architecture, is
most reproducible at eight groups, with a consensus ARI of 0.57, and the
consensus partition matches the key--value groups of GQA head for head
(Figure~\ref{fig:head-group-selection}, Appendix~\ref{app:head-groups}).
Heads that retrieve the same values also produce related outputs, so SSN++
uses these eight groups for attention. The MLP has no comparable structure
and the same
clustering of its hidden units gives no stable partition at any group count
(Appendix~\ref{app:head-groups}), so its eight equal groups are a
capacity choice rather than a recovered structure.

\subsection{Gated aggregation}
\label{sec:gated-folds}

The group outputs must still leave the layer as one compressed activation.
Their sum contains signed cross terms, so simultaneously active groups can
reinforce or cancel one another, and a small nonlinear gate weights each group
according to the relative energies of all groups at the current token. For
sublayer $b$ with $G_b$ groups, the gate maps the log-energy of each group
output relative to the geometric mean over the groups, $u_{b,t}\in\mathbb
R^{G_b}$, through one tanh layer to a scalar gain per group,
\begin{equation}
 \alpha_{b,g,t}=1+\delta\tanh\Bigl(\beta_{b,g}+\sum_{h=1}^{G_b}A_{b,gh}\,u_{b,h,t}\Bigr),
 \qquad
 u_{b,g,t}=\log\frac{\|z_{b,g,t}\|_2+\epsilon}
   {\bigl(\prod_{h=1}^{G_b}(\|z_{b,h,t}\|_2+\epsilon)\bigr)^{1/G_b}},
 \label{eq:compact-gate}
\end{equation}
with learned $A_b\in\mathbb R^{G_b\times G_b}$ and $\beta_b\in\mathbb R^{G_b}$,
$\epsilon=10^{-5}$, and $\delta=1$, so every gain lies in $(0,2)$. Zero
initialisation of $A_b$ and $\beta_b$ starts every gain at one, so the
aggregation begins as a plain sum. Each $\alpha_{b,g,t}$ multiplies the whole
$k$-dimensional output $z_{b,g,t}$ of its group, and with $G_A=G_M=8$ the gates
add $2G(G+1)=144$ parameters per layer, or 2016 in the 1B model. Let $U_\ell$ be
the basis in which layer $\ell$ receives its input. If $c_t$ is the residual
stream projected onto $U_\ell$ after removing the layer's own outputs and the
fixed embedding, the transmitted activation is
\begin{equation}
 z_{\rm out}=\Bigl(c_t+\sum_{b,g}\alpha_{b,g,t}z_{b,g,t}T_{b,g}\Bigr)T_{\ell\to\ell+1},
 \label{eq:compact-fold}
\end{equation}
where $T_{b,g}$ transforms group $g$ of sublayer $b$ into $U_\ell$ and
$T_{\ell\to\ell+1}$ transforms the result into the basis of the next layer,
both as in Eq.~\eqref{eq:compact-transport}.
Unlike a change of
basis, this gated aggregation is many-to-one, and it is where each layer
selects which part of its richer computation to pass on
(Appendix~\ref{app:detail-gated-folds}).

\subsection{Richer inputs at the receiving layer}
\label{sec:causal-synthesis}
\label{sec:nonlinear-values}

Expanding the received activation only as $z_tU_\ell^\top$ would confine the
communicated part of the next layer's input to one $k$-dimensional image. The
compressed activations of preceding tokens have already crossed the same
boundary and provide further coefficients without extra communication, and a
temporal decoder turns them into additional features,
\begin{equation}
 \widehat y_t=z_tU_\ell^\top+S(H_t),\qquad
 S(H_t)=\sum_{j=0}^{m}z_{t-j}G_j^\top V_j^\top,
 \label{eq:compact-synthesis}
\end{equation}
where $H_t=(z_t,\ldots,z_{t-m})$ collects the compressed activations of the
current token and the $m$ preceding ones, with $m=8$, $G_j$ is learned, and
$V_j$ is a fixed orthonormal basis. This causal filter raises the attainable rank of the
decoded inputs from $k$ to $(m+1)k$ (Proposition~\ref{dec:prop:rank}).
Attention and MLP decoders $S_A$ and $S_M$ of the same form add to the two
sublayer inputs without entering the residual stream, so each sublayer can
read the same history differently (Appendices~\ref{app:detail-causal-synthesis}
and~\ref{dec:section}). The parameters saved by the reparametrisation also
pay for a SwiGLU value map, the gated form of the model's own
MLPs~\citep{shazeer2020glu}, which removes the input-rank ceiling of a linear
value projection while queries and keys stay linear, and more than doubles the stable rank of the values, from 7.6 to 16.9
(Appendices~\ref{app:detail-nonlinear-values},
\ref{app:value-spectra}, and~\ref{app:dyn-values}).

\subsection{Applicability to complementary compression mechanisms}
\label{sec:wire-budget}

The compressed activations are the coefficients of each output in a random
orthonormal basis, which spreads large hidden channels over all $k$
coefficients in the way rotation-based quantisers
do~\citep{ashkboos2024quarot}, and SSNs avoid a known source of
outliers~\citep{bondarenko2023quantizable}, since their random subspaces rule
out massive activations by construction (Appendix~\ref{app:dyn-values}).
A basis drawn independently of the coefficients is a sufficient condition
for them to be free of outliers (Appendix~\ref{bd:quantisation}), and the
coefficients that trained SSNs transmit have none, whereas the residual stream
of a dense transformer does (Appendix~\ref{app:dyn-wire}). Because SSN
activations are outlier-free, they tolerate low precision, so we quantise the communicated
activations and gradients with per-token integer scales, while all matrix
multiplications stay in floating point. Rounding makes the communicated values
inexact, but the error it adds is small, less than
$5\times10^{-5}$ of the activation energy with INT8
(Appendix~\ref{app:dyn-wire}). The error at the output is bounded by the sum
of the per-boundary errors, each amplified by the later layers
(Theorem~\ref{bd:propagation}), and with errors this small its measured
effect on the loss is negligible
(Section~\ref{sec:quantisation-results}). With one two-byte scale per
quantised direction, the forward-plus-backward volume per token and stage
boundary is $4k$ bytes in BF16, $2k+4$ with INT8, and $k+\lceil k/2\rceil+4$
with INT8 activations and INT4 gradients,
so INT8/INT4 carries rank $k=104$ in the 160 bytes that BF16 needs for $k=40$, which raises capacity once more without
increasing communication (Appendix~\ref{app:detail-wire-budget}).

%% file: sections/experiments.tex
\section{Experiments and Results}
\label{sec:experiments}
\label{sec:results}

\subsection{Evaluation setting}

We train Llama-3-family models~\citep{grattafiori2024llama3} on
FineWeb-Edu~\citep{penedo2024fineweb} and validate on
C4~\citep{raffel2020t5}, with GPT-2 tokenisation and length-1024 sequences
(Appendix~\ref{app:setup-models}). The 1B budget of 20.97B tokens is
approximately compute-optimal under the 20-token-per-parameter
heuristic~\citep{hoffmann2022chinchilla}, whereas 229M is trained much longer.

We compare SSN++ with the SSN of Section~\ref{sec:preliminaries}, with a
parameter-matched SSN that has the same SwiGLU values and embedding
factorisation as SSN++ and differs from it in parameter count by less than
$0.06\%$ (Appendix~\ref{app:setup-models}), with MAPL
implemented in the same backbone (Appendix~\ref{app:baseline-adaptations}),
and with uncompressed transformers, labelled Dense in tables and figures. All
compressed models keep one dense final
layer and communicate about 50 times fewer bytes per token than the dense
residual stream at every stage boundary (Tables~\ref{tab:multiscale-validation}
and~\ref{tab:communication-config}). We report
cross-entropy losses on FineWeb-Edu training data and C4 validation data
(Appendix~\ref{app:budgets-evaluation}) and the mean eval accuracy over four
tasks from the Language Model Evaluation Harness~\citep{biderman2024evaluation}. Training runs each model whole on eight
data-parallel GPUs, so the compressed activations pass between transformer
layers within a GPU exactly as they would cross stage boundaries, and
throughput measures local computational cost
(Appendix~\ref{app:communication-computation}).
Section~\ref{sec:transfer-cost} also times every model as a pipeline whose
stage boundaries are 200\,Mb/s links (Appendix~\ref{app:pipeline-timing}).

%% file: sections/results.tex
\subsection{Capacity at the same communication volume}

\begin{figure}[!htb]
\centering
\includegraphics[width=\linewidth]{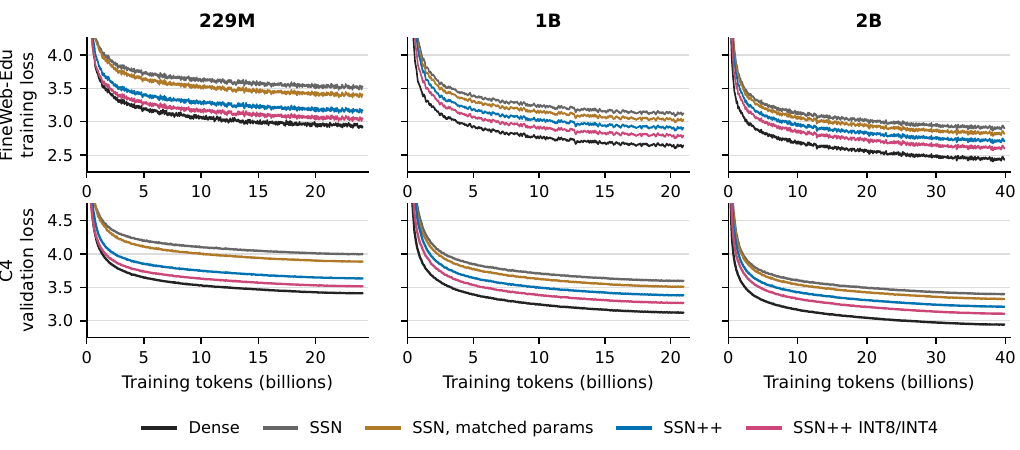}
\caption{FineWeb-Edu training loss (top), as a mean over the preceding 100
updates, and C4 validation loss (bottom), on loss axes cut to show the final
differences.}

\label{fig:current-validation}
\end{figure}

SSN++ lowers both losses at all three sizes
(Table~\ref{tab:multiscale-validation}, Figure~\ref{fig:current-validation}).
With BF16 communication at the same rank as the parameter-matched SSN, it
reduces C4 validation loss by 0.252, 0.128, and 0.116 nats at 229M, 1B,
and 2B, and FineWeb-Edu training loss by 0.234, 0.123, and 0.111 nats. At 1B, this closes $33.0\%$ of the matched SSN's
validation-loss gap to the uncompressed transformer, so the rank of the
communicated activations alone does not explain the loss of SSNs.
At every size, SSN++ is ahead of the matched SSN at every validation
evaluation after update 500, and SSN++ INT8/INT4 is ahead after the first.

\begin{table}[!htb]
\caption{Cross-entropy loss (nats/token) on FineWeb-Edu training data (mean
of the final 500 updates) and C4 validation data (mean of the final six
evaluations), with the forward-plus-backward bytes per token that cross each
stage boundary. Every compressed model communicates roughly 50 times fewer
bytes than the dense transformer. SSN++ uses ranks 20, 40, and 50 with
BF16, 40, 80, and 100 with INT8, and 52, 104, and 130 with INT8/INT4
communication.}
\label{tab:multiscale-validation}
\label{tab:medium-main}
\centering
\footnotesize
\setlength{\tabcolsep}{3.2pt}
\begin{tabular}{lrrrrrrrrr}
\toprule
& \multicolumn{3}{c}{229M (24.12B tokens)}
& \multicolumn{3}{c}{1B (20.97B tokens)}
& \multicolumn{3}{c}{2B (39.85B tokens)} \\
\cmidrule(lr){2-4}\cmidrule(lr){5-7}\cmidrule(lr){8-10}
Model & Bytes & FineWeb & C4 & Bytes & FineWeb & C4 & Bytes & FineWeb & C4 \\
\midrule
Dense & 4096 & 2.9311 & 3.4126 & 8192 & 2.6428 & 3.1227 & 10240 & 2.4487 & 2.9437 \\
\denserule
SSN & 80 & 3.5196 & 3.9964 & 160 & 3.1264 & 3.5980 & 204 & 2.9168 & 3.3998 \\
SSN, matched params & 80 & 3.4020 & 3.8865 & 160 & 3.0321 & 3.5102 & 204 & 2.8336 & 3.3269 \\
MAPL & 80 & 3.2404 & 3.6970 & 160 & 3.0902 & 3.5490 & 200 & 2.9089 & 3.3797 \\
\denserule
SSN++ & 80 & 3.1680 & 3.6345 & 160 & 2.9089 & 3.3824 & 200 & 2.7231 & 3.2110 \\
SSN++ INT8 & 84 & 3.0698 & 3.5378 & 164 & 2.8157 & 3.2898 & 204 & 2.6361 & 3.1252 \\
SSN++ INT8/INT4 & 82 & \textbf{3.0459} & \textbf{3.5167} & 160 & \textbf{2.7915} & \textbf{3.2677} & 199 & \textbf{2.6159} & \textbf{3.1060} \\
\bottomrule
\end{tabular}
\end{table}

MAPL, which also compresses the activations exchanged between stages, trails
SSN++ by 0.06 to 0.17 nats of validation loss as a whole method implemented in
our backbone (Appendix~\ref{app:baseline-adaptations}).

\subsection{Higher rank at the same communication volume}
\label{sec:quantisation-results}

At fixed rank $k=40$, the 10,000-update 1B ablations show validation-loss
increases of only $0.0023$ nats with INT8 in both directions and $0.0063$
nats with INT8 activations and INT4 gradients (Table~\ref{tab:tail1-main},
Appendix~\ref{app:ablation-study}). Quantisation is therefore essentially free
at these precisions, without specialised objectives or low-bit matrix
multiplication, and the quantised gradients stay aligned with the exact ones
throughout training (Appendix~\ref{app:dyn-wire}). Spending the saved bytes on
rank completes SSN++. At 1B, SSN++ INT8/INT4 at $k=104$ costs the same 160
bytes and reaches validation loss $3.2677$, 0.242 nats below the matched SSN,
which closes $62.6\%$ of its gap to the uncompressed transformer with 1.093B
trainable parameters against 1.077B. The matched SSN gains from the
same trade. With INT8/INT4 communication at $k=104$ and 1.089B trainable
parameters, it reaches $3.3578$ (Table~\ref{tab:quantised-ssn}), and SSN++ INT8/INT4 remains 0.090 nats lower
on C4 and 0.089 on FineWeb-Edu, against 0.128 and 0.123 with BF16 at $k=40$.
SSN++ thus recovers $38.3\%$ of this SSN's gap to the uncompressed
transformer, against $33.0\%$ at $k=40$, so the advantage of SSN++ persists at the
higher rank. Across the three sizes, the higher rank
lowers validation loss by a further 0.118, 0.115, and 0.105 nats relative to
SSN++ with BF16 communication, at 82, 160, and 199 bytes against 80, 160, and
200, gains that include the parameters higher ranks add
(Table~\ref{tab:current-parameter-ledger}).

\subsection{Transfer and computational cost}
\label{sec:transfer-cost}

Lower loss is accompanied by higher mean eval accuracy
(Table~\ref{tab:benchmarks}). SSN++ improves on the matched SSN by $2.43$,
$1.94$, and $2.20$ percentage points with BF16 communication and by $3.74$,
$3.97$, and $4.29$ points as SSN++ INT8/INT4, with gains that vary by task
(Appendix~\ref{app:transfer-results}).

\begin{table}[!htb]
\footnotesize
\setlength{\tabcolsep}{4pt}
\begin{minipage}[b]{0.49\linewidth}
\caption{Mean eval accuracy (\%) on \mbox{ARC-Easy}, \mbox{ARC-Challenge}, PIQA, and
HellaSwag.}
\label{tab:benchmarks}
\centering
\begin{tabular}{lrrr}
\toprule
Model & 229M & 1B & 2B \\
\midrule
Dense & 43.68 & 49.99 & 56.76 \\
\denserule
SSN & 37.88 & 41.67 & 43.98 \\
SSN, matched params & 38.53 & 42.20 & 45.94 \\
MAPL & 39.73 & 41.61 & 44.16 \\
\denserule
SSN++ & 40.96 & 44.14 & 48.14 \\
SSN++ INT8 & 42.14 & 46.06 & 49.01 \\
SSN++ INT8/INT4 & \textbf{42.27} & \textbf{46.17} & \textbf{50.23} \\
\bottomrule
\end{tabular}
\end{minipage}\hfill
\begin{minipage}[b]{0.49\linewidth}
\caption{Measured 1B seconds per update on one node of eight H100s and over
200\,Mb/s pipeline links (Appendix~\ref{app:pipeline-timing}).}
\label{tab:pipeline-wallclock}
\centering
\begin{tabular}{lrr}
\toprule
Model & One node & 200\,Mb/s \\
\midrule
Dense & 2.97 & 486.1 \\
\denserule
SSN & 3.26 & 18.6 \\
SSN, matched params & 4.14 & 19.1 \\
MAPL & 3.43 & 18.5 \\
\denserule
SSN++ & 4.97 & 19.6 \\
SSN++ INT8 & 5.15 & 20.0 \\
SSN++ INT8/INT4 & 5.27 & 20.3 \\
\bottomrule
\end{tabular}
\end{minipage}
\end{table}

The additional computation inside each layer has a cost on one node
(Table~\ref{tab:pipeline-wallclock}), but it pays for itself even there, since
by the time each compressed baseline finishes its budget,
SSN++ has already reached a lower validation loss, by 0.04 to 0.33 nats at
229M, 0.11 to 0.16 nats at 1B, and 0.08 to 0.12 nats at 2B, although the uncompressed
model remains both faster and more accurate on one node
(Figures~\ref{fig:pipeline-wallclock}--\ref{fig:pipeline-wallclock-2b},
Appendix~\ref{app:pipeline-timing}).

\paragraph{Training time under a 200\,Mb/s pipeline.}
We also ran the 1B models as a 15-stage pipeline across two nodes, with a cut
at each of the 14 stage boundaries, the one-forward-one-backward (1F1B)
schedule~\citep{narayanan2019pipedream}, and 32 microbatches per update, where every
stage boundary is a 200\,Mb/s link with 50\,ms latency that carries
activations and gradients at the volumes of Section~\ref{sec:wire-budget}
(Appendix~\ref{app:pipeline-timing}), with steady update times in
Table~\ref{tab:pipeline-wallclock}. The 8192-byte residual stream of the
uncompressed model makes each update $25$ times slower than SSN++, so the
20,000-update budget takes 2,701 hours against 109, and SSN++ INT8/INT4 at
$k=104$ trains in 113 hours at the same 160 bytes. Among compressed models,
the additional computation of SSN++ costs $2.6\%$ per update relative to the
matched SSN.\footnote{We wrote no specialised kernels for SSN++. Quantisation,
for example, runs as separate floating-point scaling and rounding operations
rather than fused low-bit kernels, so this overhead could be reduced further.} At this bandwidth, communication rather than local arithmetic
sets the training time.

\subsection{How SSN++ uses the added capacity}
\label{sec:representation-results}
\label{sec:checkpoint-study}
\label{sec:dynamics}

\begin{figure}[!htb]
\centering
\includegraphics[width=\linewidth]{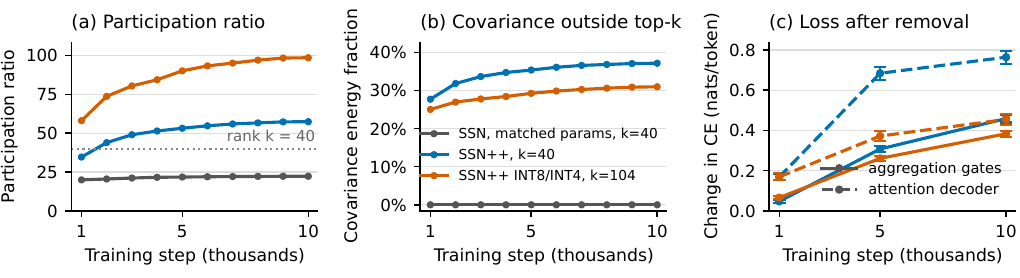}
\caption{Representation dynamics in the 10,000-update 1B ablations. Over
training, SSN++ uses more directions beyond rank $k$ and relies more on its
gates and attention decoder. (a) Participation ratio of the grouped outputs, with the rank $k=40$ dotted,
and (b) their covariance energy outside the best rank-$k$ subspace. (c) Loss
increase when the aggregation gates are deactivated (solid) or the
attention decoder is removed (dashed), with standard errors over 32 sequences
as bars.}

\label{fig:probe-dynamics-main}
\end{figure}

For ablations we train 1B models for 10,000 updates. Adding to the SSN the
layer and sublayer subspaces with grouped attention, grouped MLP outputs with
aggregation gates, the temporal decoder with attention and MLP decoders, and
SwiGLU values with a factorised embedding lowers the validation loss at every
step, from $3.6941$ to $3.4976$ overall (Appendix~\ref{app:architecture-ablations}
lists the steps, some of which combine components).

The learned representations increasingly use the added capacity
(Figure~\ref{fig:probe-dynamics-main}). Between updates 1000 and 10,000, the
participation ratio of the grouped outputs of SSN++ at $k=40$ rises from
$34.6$ to $57.4$, above the transmitted rank, compared with $20.0$ to $22.3$
for the matched SSN, and their variance beyond rank 40 grows from $27.7\%$ to
$37.2\%$ while remaining zero in the SSN. The activation received
by the next layer keeps a nearly constant effective rank, $34.2$ to $33.1$, so
the added capacity accumulates inside the layers rather than in communication
(Appendix~\ref{app:dyn-capacity}), and the aggregation becomes more selective
as the mean gate falls from $0.93$ to $0.68$ and the transmitted share of the
output energy from $0.98$ to $0.54$ (Appendix~\ref{app:dyn-gates}). Setting the
gates to neutral raises the loss by $0.047$ nats initially and $0.459$
finally, and removing the attention decoder raises it by $0.169$ and $0.764$
nats, which measures reliance on these computations rather than their value
in training (Appendix~\ref{app:dyn-interventions}).

%% file: sections/discussion.tex
\section{Discussion}
\label{sec:discussion}

The loss gap of SSNs therefore comes less from the rank of the communicated
activations than from how capacity is organised around them, since giving each
computation its own subspace lowers the loss at nearly equal parameter counts
and the same communication volume. The pipeline measurement also changes which
resource the trade-off concerns. On one
node the uncompressed model is both faster and more accurate, but over
200\,Mb/s links the bytes per token set the training time, so the extra
computation of SSN++ costs little and trading precision for rank at a fixed
volume costs nothing in communication.

Our results cover one architectural family, dense Llama-style decoders with
grouped-query attention and SwiGLU MLPs from 229M to 2B parameters. Hybrid
architectures, other attention mechanisms, and mixture-of-experts layers are
left to future work. The idea of separate subspaces should carry over to them,
although where and in what form it helps most remains to be tested. Learned
subspaces are a natural extension, but in preliminary
experiments they gave no loss benefit over fixed subspaces at equal rank.
After recent prior work on large-scale SSN training~\citep{avraham2026agora},
fixed subspaces are preferred, and the approximation theory bounds their error
directly (Appendix~\ref{lin:randomframes}). Two directions appear more
promising. Ranks need not be equal across depth, since the projection
penalties and the use of local directions vary with layer position, and a
deployment over real wide-area links between clusters, as
in~\citet{avraham2026agora}, would test what the fixed-rate links only
approximate.

%% file: sections/conclusion.tex
\section{Conclusion}
\label{sec:conclusion}

SSNs showed that pipeline-parallel training can communicate a few
coefficients per token without loss, at the price of a shared subspace that
limits capacity. SSN++ keeps that lossless communication at the same volume
and relaxes the shared subspace in deliberate steps, each following from
measurements of rank and superposition, and at every model size studied it
lowers training and validation loss and improves eval accuracy, closing
$63\%$ of the gap between a parameter-matched SSN and the uncompressed
transformer at 1B. Communication-efficient training therefore need not give
up as much capacity as a single shared subspace implies. More broadly, this
work aims to let large models be trained on compute spread across many sites,
by bringing low-bandwidth pipeline training closer to the quality of a single
data centre.

%% file: sections/extended_related_work.tex
\section{Extended related work}
\label{app:extended-related-work}

\paragraph{Communication-efficient training.}
GPipe improves pipeline utilisation through microbatch
scheduling~\citep{huang2019gpipe}, while SWARM constructs rebalanced pipelines
for heterogeneous, unreliable devices~\citep{ryabinin2023swarm}.
Communication compression addresses a complementary constraint. QSGD
quantises stochastic gradients~\citep{alistarh2017qsgd}, and PowerSGD uses
low-rank gradient factors compatible with all-reduce~\citep{vogels2019powersgd}.
Pufferfish trains factorised networks to reduce distributed-training
costs~\citep{wang2021pufferfish}. These approaches principally concern
parameter-gradient exchange. \citet{bian2024activations} study activation
compression in model parallelism and show why its costs and effects require
separate evaluation. Subspace networks (SSNs) instead constrain the attention
and MLP output projections to a common subspace, which enables exact
transmission of compressed activations within that
architecture~\citep{ramasinghe2025protocol}. The reparametrised version of
SSN~\citep{avraham2026agora} parametrises the constrained maps directly,
reducing the trainable state while keeping the constraint inside the
computation graph.
We adopt this formulation and study how the remaining parameter and
communication budgets can support richer local representations. Our integer
formats quantise only the communication across stage boundaries, while matrix
multiplications remain in floating point.

MAPL learns an orthonormal projection at each
boundary using Stiefel-constrained optimisation and reconstructs activations
with factorised token embeddings~\citep{janson2026mapl}. We compare an adaptation
of this boundary construction within the same Llama-3 backbone. Our MAPL
baseline uses the original architecture without its optional
vector-quantisation extension, which combines grouped residual vector
quantisation with per-stage codebooks and streaming dictionary
synchronisation. SSN++ instead quantises the compressed activations and their
gradients with per-token scalar quantisers that need no codebook.

\paragraph{Rotations and integer quantisation.}
QuaRot uses randomised Hadamard rotations to spread large activation
coordinates and make integer quantisation more accurate while preserving
the full-precision computation~\citep{ashkboos2024quarot}. Its objective is
low-bit inference, including weights, activations, and the key--value cache.
In an SSN, the orthonormal basis $U$ already mixes low-dimensional
updates across hidden channels while preserving their norms. SSN++
additionally applies orthogonal transforms to compressed activations that pass
between its subspaces. Only the compressed activations and their gradients are
quantised, while local matrix multiplications remain in floating point. This
provides a connection between the choice of representation coordinates and
the precision needed to communicate them.

\paragraph{Low-rank weights, activations, and updates.}
Low-dimensional structure has been studied in several distinct objects.
\citet{gurari2018tiny} observe gradient concentration in leading Hessian
eigenspaces in classification networks. GaLore uses periodically updated
low-rank gradient projections while learning full-parameter
models~\citep{zhao2024galore}. LoRA parameterises low-rank changes to frozen
pretrained weights~\citep{hu2022lora}, and AdaLoRA distributes adaptation
capacity across matrices according to importance~\citep{zhang2023adalora}.
These results motivate structured optimisation, but do not imply that complete
weights or residual activations share one subspace across depth.

For model compression, DRONE uses data-aware matrix decomposition to preserve
layer outputs~\citep{chen2021drone}, and SVD-LLM relates truncation after
whitening to activation reconstruction error~\citep{wang2025svdllm}.
ASVD incorporates activation statistics and matrix-specific compression
sensitivity~\citep{yuan2025asvd}. Most directly, SliceGPT rotates the signals
at successive attention and feed-forward sublayers into their own principal
coordinates before removing low-energy directions~\citep{ashkboos2024slicegpt}.
Together, these studies motivate approximation spaces adapted to each local
computation. They concern post-training compression, whereas we study learning
with separate output subspaces and fixed-rank communication across stage
boundaries.

\paragraph{Approximation and representation capacity.}
Classical low-rank approximation and spectral variational
principles~\citep{eckart1936approximation,fan1949eigenvalues} underlie the
projection objectives used here. Kolmogorov widths characterise the best
uniform approximation of a set by a subspace of prescribed
dimension~\citep{kolmogoroff1936widths,pinkus1985widths}. Their row-space
restriction captures the requirement that every token share the same output
subspace, which makes the difference between a shared subspace and separate
subspaces an approximation-theoretic question. Polynomial constructions for
smooth function classes~\citep{birman1967piecewise} motivate the smooth-image
bound in our appendix, with separate assumptions for matrix-valued target
sets. Nonlinear widths extend approximation beyond fixed linear
spaces~\citep{devore1989nonlinear}, while stable manifold widths impose
regularity on the encoder and decoder~\citep{cohen2022stable}. These theories
provide context for richer local decoding, whereas the guarantees here concern
the specific causal-filter class implemented by the temporal decoder of SSN++.

\paragraph{Superposition and feature organisation.}
Toy models show how sparse features can occupy overlapping directions and
produce polysemantic representations~\citep{elhage2022superposition}.
Classical coherence bounds constrain the packing of unit vectors in a
finite-dimensional space~\citep{welch1974bounds}. In SSN and SSN++, the
normalised columns of the output projections provide accessible directions for
such geometric measurements, but those parameters are not automatically
semantic features. We combine overlap and the number of active features per
dimension with signed moments and downstream sensitivity to distinguish useful
superposition from harmful interference.

\paragraph{Temporal filtering and local features.}
Compact feedforward sequential memory networks combine low-rank projections
with learned filters over neighbouring hidden states for speech
recognition~\citep{zhang2016cfsmn}. Gated convolutional networks establish
finite causal contexts as an effective basis for language
modelling~\citep{dauphin2017gatedconv}, and Primer combines short convolutions
with transformer attention~\citep{so2021primer}. These works motivate local
temporal features alongside a compact representation or an attention
mechanism. In our setting, the filtered inputs are compressed activations that
have already crossed a stage boundary. The temporal decoder and the attention
and MLP decoders use separate subspaces to map the causal history of these
compressed activations into residual-stream, attention, and MLP features,
while the number of transmitted coefficients per token stays fixed. This use
of filtering complements the separation of output subspaces with richer
representations in the receiving layer.

\paragraph{Attention sinks and nonlinear values.}
StreamingLLM identifies disproportionate attention to initial tokens and
uses their retained key--value states to support streaming
inference~\citep{xiao2024streaming}. \citet{bondarenko2023quantizable} connect
activation outliers to attention heads that suppress residual updates by
concentrating attention on tokens whose value vectors have small magnitudes. Their
clipped-softmax and gated-attention variants reduce outliers and improve
integer quantisation. This links attention behaviour to numerical precision,
although attention concentration and coordinate outliers are distinct
quantities. Gated-attention experiments distinguish
the benefit of nonlinear processing from query-dependent sparse gating
after scaled dot-product attention, linking the latter to reduced attention
sinks~\citep{qiu2025gated}. SwiGLU was introduced as a gated feed-forward
transformation~\citep{shazeer2020glu}. Our SwiGLU values place this
transformation in the value path before attention aggregation. They therefore
change the available value features at a different location from
post-attention output gating. In our measurements attention sinks are already
weak in SSNs with linear values, so the SwiGLU values do not act by removing
sinks (Appendix~\ref{app:dyn-values}).

%% file: sections/architecture_details.tex
\section{Architectural details}
\label{app:architecture-details}

This appendix records the implementation details of SSN++ that
Section~\ref{sec:layerwise-ssn} leaves out. Appendix~\ref{app:detail-architecture}
describes the SSN layer that SSN++ builds on, Appendix~\ref{app:detail-frame-hierarchy}
the fixed bases and the orthogonal transforms between them, and
Appendices~\ref{app:detail-grouped-frames} and~\ref{app:detail-gated-folds} the
grouped output projections and the gated aggregation.
Appendices~\ref{app:detail-causal-synthesis}, \ref{app:detail-nonlinear-values},
and~\ref{app:detail-wire-budget} give the decoders, the SwiGLU values, and the
quantisers.

\subsection{The SSN layer}
\label{app:detail-architecture}
Every compressed layer normalises the output of each sublayer rather than its
input. Attention and the MLP read the residual stream directly, their outputs
pass through a parameter-free RMSNorm before the residual addition, and
attention applies a parameter-free RMSNorm to every query and key head
(QK-norm). All norms use $\epsilon=10^{-5}$. Normalising an output scales the
$d$-dimensional output of a sublayer and the coefficients of its groups by the
same factor, so the coefficients that enter the gated aggregation stay
consistent with the normalised output. The trainable token embedding is
factorised as $EU_e^\top$ with $E\in\mathbb R^{V\times k}$ for vocabulary size
$V$ and its own fixed basis $U_e$, and its coefficients are mapped into the
subspace of the first layer by an orthogonal transform before the fixed
embedding $e_t$ is added. The final layer is dense and keeps linear values, and
the last compressed layer passes its full residual stream to it without
aggregation.

\subsection{Bases and orthogonal transforms}
\label{app:detail-frame-hierarchy}
All bases are drawn at random from the Haar distribution and stay fixed
during training. Each layer $\ell$ has a backbone basis $U_\ell$ in which
it receives and transmits its compressed activation, a separate basis for the
output of each group of each sublayer, a basis for every lag of each decoder,
and the embedding its own basis $U_e$. The group bases $U_{b,g}$ are mapped
into $U_\ell$ by $T_{b,g}=\operatorname{polar}(U_{b,g}^\top U_\ell)$, and the
aggregated activation is mapped into the backbone basis of the next layer by
$T_{\ell\to\ell+1}=\operatorname{polar}(U_\ell^\top U_{\ell+1})$. Because the
bases are fixed, every transform is computed once before training. At equal
ranks each transform is orthogonal, so the backward pass multiplies gradients
by its transpose and preserves their norm as well.
Appendix~\ref{sec:boundary} bounds how far the $d$-dimensional vectors that the
same coefficients expand to in two subspaces can differ.

\subsection{Grouped output projections}
\label{app:detail-grouped-frames}
Attention has eight key--value heads at every size, so there are $G_A=8$
groups, and group $g$ collects the outputs of the query heads that read
key--value head $g$, which are four of the 32 query heads at 1B and two of the
16 at 229M. The MLP hidden features are split into $G_M=8$ blocks of equal
size.
Group $g$ of sublayer $b$ has its own reduced factor $B_{b,g}$ and basis
$U_{b,g}$ as in Eq.~\eqref{eq:compact-writer}, so the grouped projection holds the
same $kp_b$ trainable coefficients as an ungrouped one, and $G_A=G_M=1$
recovers one attention subspace and one MLP subspace per layer. The MLP
receives the full $d$-dimensional attention output, including every group,
before the attention groups are aggregated for transmission.

\subsection{Gated aggregation}
\label{app:detail-gated-folds}
The gates of Eq.~\eqref{eq:compact-gate} are computed in FP32 precision from the
coefficients of each group after output normalisation. Their input is the
log-energy of each group relative to the geometric mean over the groups of
the same sublayer, so the gates respond to the relative energies of the
groups rather than to their common scale. Gating changes only what is transmitted, not the $d$-dimensional
output that the MLP and the residual stream receive, which lets the network
separate a feature's local use from its importance to the next layer. With
$Y$ the layer output, $e$ the fixed embedding, and $y_A$ and $y_M$ the two
sublayer outputs, the transmitted activation of Eq.~\eqref{eq:compact-fold} is
\begin{equation}
 z_{\rm out}=
 \Bigl[(Y-y_A-y_M-e)\,U_\ell+
 \sum_{b\in\{A,M\}}\sum_g\alpha_{b,g}z_{b,g}T_{b,g}\Bigr]T_{\ell\to\ell+1}.
 \label{eq:encode}
\end{equation}
Subtracting the two sublayer outputs before projecting the residual stream
onto $U_\ell$ avoids projecting them a second time, because their group
coefficients enter through the gated sum instead. Gates exist only in the
compressed layers that transmit.

\subsection{Decoders}
\label{app:detail-causal-synthesis}
The temporal decoder of Eq.~\eqref{eq:compact-synthesis} and the attention and MLP
decoders use $m=8$ lags, so each holds nine learned matrices
$G_j\in\mathbb R^{k\times k}$ with fixed bases $V_j\in\mathbb R^{d\times k}$,
the three decoders adding $3\cdot 9k^2$ parameters per receiving layer. All
$G_j$ start at zero, so every layer initially uses the direct expansion
$z_tU_\ell^\top$ and learns how much of the history to add. Positions before
the start of a sequence are zero-padded. In a streaming implementation the
receiving layer keeps the compressed activations of the preceding $m$ tokens,
and during sequence training they are already present in the received tensor.
The bases $V_j$ need not be orthogonal to $U_\ell$, so the decoders can both
modify existing directions and add new ones. The attention decoder adds
$S_A(H_t)$ to the input of attention and the MLP decoder adds $S_M(H_t)$ to the
input of the MLP, while only the temporal decoder writes into the residual
stream.

\subsection{SwiGLU values}
\label{app:detail-nonlinear-values}
In compressed layers the linear value projection is replaced by
\begin{equation}
 v=W_{\rm down}
   \left[\operatorname{SiLU}(W_{\rm gate}\bar x)
          \odot W_{\rm up}\bar x\right],
 \qquad \bar x=\operatorname{RMSNorm}(x),
 \label{eq:nonlinear-value}
\end{equation}
in column notation, with a parameter-free input normalisation that controls
the scale presented to the quadratic form. Queries and keys stay linear. The
hidden width, 5024 at 229M, 5688 at 1B, and 6648 at 2B, is chosen within the
parameter budget freed by reparametrising the output projections and the
trainable embedding, and the dense final layer keeps ordinary linear values. We use
SwiGLU because it is the gated unit of the backbone's own MLPs and outperforms
ungated activations in transformer feed-forward layers~\citep{shazeer2020glu}.
Any nonlinear value map removes the rank ceiling of a linear one, and we did
not consider alternatives.

\subsection{Quantisers}
\label{app:detail-wire-budget}
Compressed activations are quantised per token with symmetric scalar
quantisation and one BF16 scale per token and direction, using nearest
rounding for INT8 activations and stochastic rounding for INT4 gradients. The
quantisers are active throughout ordinary language-model training and need no
learned codebook, calibration, or auxiliary objective.
Section~\ref{sec:wire-budget} motivates such simple quantisers by the random
bases and the weak attention sinks of SSNs. The coefficients that
trained SSNs transmit are free of outliers, which is why such quantisers
suffice, and an SSN trained with a coordinate-aligned basis keeps this
property (Appendix~\ref{app:dyn-wire}). Received activations
and gradients are dequantised for floating-point computation, so no low-bit
matrix-multiplication kernels are needed. Section~\ref{sec:wire-budget} gives
the resulting communication volumes and Appendix~\ref{bd:width-budget} derives
them, and Appendix~\ref{bd:rounding} bounds the rounding and saturation
errors.

%% file: sections/linear_theory.tex
\section{Kolmogorov widths and the shared-subspace constraint}
\label{lin:section}

SSNs transmit their compressed activations exactly~\citep{ramasinghe2025protocol},
but exact transmission does not make them as expressive as an uncompressed
transformer, because every output projection must write into one shared
subspace even when the directions that each would prefer differ. Kolmogorov
widths make the cost of this shared-subspace constraint precise. They measure
the best approximation that a linear space of a given dimension offers a whole
set of targets, and holding the targets fixed separates the geometric cost of
the constraint from the training of a particular network.
Appendix~\ref{lin:rowspace} defines the row-space width that describes an SSN,
and Appendix~\ref{lin:sharing} compares one global subspace with per-layer,
per-sublayer and group subspaces, both through worst-case widths and through
the exact expected cost of Theorem~\ref{lin:covariance} that
Section~\ref{sec:frame-hierarchy} quotes. Appendix~\ref{lin:randomframes}
bounds how much a subspace adapted to its targets can improve on a fixed
random one, and Appendix~\ref{lin:proofs} contains the proofs.

\subsection{Kolmogorov widths and the row-space constraint}
\label{lin:rowspace}

For a nonempty compact set $\mathcal F$ in a normed space $X$ and an integer
$r\ge0$, its Kolmogorov $r$-width is
\begin{equation}
 d_r(\mathcal F;X)
 =\inf_{\substack{V\subseteq X\ \text{linear}\\\dim V\le r}}
       \sup_{f\in\mathcal F}\inf_{v\in V}\|f-v\|_X.
 \label{lin:kolmogorov}
\end{equation}
The approximating space is common to the entire target set, while the
coefficients of the approximation may depend on each target
\citep{kolmogoroff1936widths,pinkus1985widths}. This is exactly the situation
of subspace communication, in which one fixed subspace serves every input and
each token has its own coefficients in it.

An SSN imposes additional structure when the target is a matrix of $n$ token
updates in $\mathbb R^{n\times d}$. For an orthonormal basis
$U\in\mathbb R^{d\times k}$ spanning $S$, the admissible updates form
\begin{equation}
 V_S=\{ZU^\top\mid Z\in\mathbb R^{n\times k}\}
     =\{Y\in\mathbb R^{n\times d}\mid\operatorname{Row}(Y)\subseteq S\}.
 \label{lin:structuredspace}
\end{equation}
Every row uses the same output space $S$, giving $k$ communicated coefficients
per token and $nk$ coefficients for the sequence. Thus $\dim V_S=nk$, although
$V_S$ belongs to a restricted family of $nk$-dimensional matrix subspaces.
The corresponding \emph{row-space Kolmogorov width} is
\begin{equation}
 \begin{aligned}
 d_k^{\mathrm{row}}(\mathcal F)
 &=\min_{\substack{S\subseteq\mathbb R^d\\\dim S=k}}
       \sup_{\Delta\in\mathcal F}\inf_{Y\in V_S}\|\Delta-Y\|_F\\
 &=\min_{\dim S=k}\sup_{\Delta\in\mathcal F}
       \|\Delta(I-P_S)\|_F.
 \end{aligned}
 \label{lin:rowkolmogorov}
\end{equation}
Here $P_S=UU^\top$, the orthogonal projection $\Delta P_S$ is the best
approximant in the Frobenius norm, and the squared Frobenius error sums the
squared errors of all token rows. The minimum exists for integers
$0\le k\le d$ because both the target set and the Grassmannian of candidate
spaces are compact.

Because the spaces $V_S$ are only some of the $nk$-dimensional subspaces of
$\mathbb R^{n\times d}$, the row-space width is at least the ordinary width of
the same dimension,
\begin{equation}
 d_{nk}(\mathcal F;\mathbb R^{n\times d})
 \le d_k^{\mathrm{row}}(\mathcal F),
 \label{lin:ordinarycomparison}
\end{equation}
and the two coincide with the usual vector formulation when $n=1$
(Lemma~\ref{lin:projectionlemma}). The difference between them is the
structural restriction that an SSN imposes at a stage boundary, where each
token communicates its own $k$ coefficients but all tokens must use the same
$k$-dimensional output space. The finite-dimensional Hilbert setting also
permits optimal linear projection, whereas Kolmogorov and linear-operator
widths are distinct notions in general normed spaces
\citep[Chapters~II, IV and VI]{pinkus1985widths}. The SSN approximation problem is the structured
Kolmogorov problem in Eq.~\eqref{lin:rowkolmogorov}, whose admissible ranges
have the specific form $V_S$. Its projection formula does not remove that
structural restriction.

\subsection{The approximation cost of the shared-subspace constraint}
\label{lin:sharing}

\paragraph{Targets and subspace partitions.}
Let $\mathcal J$ be a nonempty finite set of output projections and let
$\mathcal F_j\subset\mathbb R^{n\times d}$ be the nonempty compact set of
target updates of output projection $j$. An output projection can be indexed
by a layer, a sublayer, or an individual attention or MLP group, and all
comparisons below use the same atomic output projections and target sets. The
worst-case error of output projection $j$ for a prescribed output space is
\begin{equation}
 e_j(S)=\sup_{\Delta\in\mathcal F_j}
       \|\Delta(I-P_S)\|_F,\qquad
 d^{\mathrm{row}}_k(\mathcal F_j)=\min_{\dim S=k}e_j(S).
 \label{lin:rowwidth}
\end{equation}
A partition $\Pi$ of $\mathcal J$ specifies which output projections share a
subspace. Its optimal worst-case error across output projections is
\begin{equation}
 E_\Pi(k)=\min_{\substack{S_C\subseteq\mathbb R^d,\ \dim S_C=k\\C\in\Pi}}
                \max_{C\in\Pi}\max_{j\in C}e_j(S_C).
 \label{lin:partitionerror}
\end{equation}
Since each cell chooses its space independently, the objective has the
equivalent width representation
\begin{equation}
 E_\Pi(k)=\max_{C\in\Pi}
       d_k^{\mathrm{row}}\!\left(\bigcup_{j\in C}\mathcal F_j\right).
 \label{lin:partitionwidth}
\end{equation}
In particular, one global subspace and a separate subspace for every atomic
output projection give
\begin{equation}
 E_{\mathrm{global}}(k)
 =d_k^{\mathrm{row}}\!\left(\bigcup_j\mathcal F_j\right),\qquad
 E_{\mathrm{private}}(k)=\max_jd_k^{\mathrm{row}}(\mathcal F_j).
 \label{lin:sharedprivate}
\end{equation}
The global subspace must approximate the union of all target updates, whereas
the private subspaces can follow the directions that each output projection
requires, which is why updates that are individually low-dimensional need not
have an equally accurate common low-dimensional representation.

An atomic index $j=(\ell,b,g)$ records a layer, a sublayer and a group, and
one global subspace and per-layer, per-sublayer and group subspaces correspond
to partitions that retain successively more of these indices. SSN++ relaxes
the shared-subspace constraint along exactly this sequence
(Sections~\ref{sec:frame-hierarchy} and~\ref{sec:grouped-frames}). With
per-sublayer subspaces, a sublayer that contains several groups is
approximated through the union of their targets.

\begin{theorem}[Relaxing the shared-subspace constraint]
\label{lin:refinement}
If $\Pi'$ refines $\Pi$, meaning every cell of $\Pi'$ is contained in a cell
of $\Pi$, then $E_{\Pi'}(k)\le E_\Pi(k)$. In particular, the optimal errors
with group, per-sublayer, per-layer and global subspaces satisfy
\begin{equation}
 E_{\mathrm{group}}(k)\le E_{\mathrm{sublayer}}(k)
 \le E_{\mathrm{layer}}(k)\le E_{\mathrm{global}}(k).
 \label{lin:hierarchy}
\end{equation}
\end{theorem}

The inequality holds because a finer partition can always keep its parent's
subspace. It compares the updates at equal rank \emph{per atomic output
projection}, and the finer partition pays only for storing more bases.
Independently sampled fixed subspaces cannot keep a parent's subspace, and
Proposition~\ref{lin:fixedalignment} below shows what replaces the ordering
for them.

The width allows the best coefficients for every target, and the
reparametrised SSN layer can realise them. For features $H_j$ and an update
$\Delta_j=H_jW_j^\top$, the reduced factor $B_j=U_j^\top W_j$ gives
$H_jB_j^\top U_j^\top=\Delta_jP_{S_j}$, the optimal projection of the update
onto the subspace.

\paragraph{Angular mismatch.}
Let $S_j^\star$ attain $d_j=d^{\mathrm{row}}_k(\mathcal F_j)$ and set
$a_j=\sup_{\Delta\in\mathcal F_j}\|\Delta P_{S_j^\star}\|_F$.
With $\theta_{\max}$ denoting the largest principal angle, define
\begin{equation}
 A_\Pi=\min_{\dim S_C=k}\max_{C\in\Pi}\max_{j\in C}
     a_j\sin\theta_{\max}(S_j^\star,S_C).
 \label{lin:angularpenalty}
\end{equation}
For $1\le k<d$, these angles bound the cost of the shared-subspace
constraint.
\begin{proposition}[Mismatch upper bound]
\label{lin:angular}
$0\le E_\Pi(k)-\max_jd_j\le A_\Pi$.
\end{proposition}
The constraint therefore costs at most the largest component of each output
projection's targets in their optimal subspace, scaled by the sine of the
largest angle between that subspace and the shared one. Although both errors
decrease with $k$, this cost need not, as the example in
Appendix~\ref{lin:counterexamples} shows.

\paragraph{An exact expected-error diagnostic.}
Worst-case widths control every target in a set. The expected squared
projection error instead weights the targets by their distribution, has an
exact spectral expression through the variational principle of
\citet{fan1949eigenvalues}, and can be estimated from measured second moments.
For random target updates with
finite second moments, define the uncentred matrices
$C_j=\mathbb E[\Delta_j^\top\Delta_j]$ and fix weights $w_j>0$.
For a cell $C$, let $C_C=\sum_{j\in C}w_jC_j$, and write
$\tau_k(M)=\sum_{i>k}\lambda_i(M)$ for the eigenvalue tail of a positive
semidefinite matrix, with eigenvalues in decreasing order. The expected
projection objective is
\begin{equation}
 R_\Pi(k)=\min_{\dim S_C=k}
   \sum_{C\in\Pi}\sum_{j\in C}w_j
      \mathbb E\|\Delta_j(I-P_{S_C})\|_F^2.
 \label{lin:expectedrisk}
\end{equation}

\begin{theorem}[Spectral cost of the shared-subspace constraint]
\label{lin:covariance}
The exact optimum is $R_\Pi(k)=\sum_{C\in\Pi}\tau_k(C_C)$.
If a cell $C$ is split into $C_1,\ldots,C_r$, its reduction in optimal error is
\begin{equation}
 \tau_k\!\left(\sum_{a=1}^r C_{C_a}\right)
       -\sum_{a=1}^r\tau_k(C_{C_a})\ \ge\ 0.
 \label{lin:spectralgain}
\end{equation}
Equality holds exactly when there is one rank-$k$ orthogonal projector
maximising $\operatorname{tr}(PC_{C_a})$ for every child $a$.
Consequently, distinct unique top-$k$ eigenspaces of two children imply a
strictly positive reduction.
\end{theorem}

With unit weights, splitting the global cell into single output projections
gives the cost $\tau_k(\sum_jC_j)-\sum_j\tau_k(C_j)$ of the shared-subspace
constraint, which is the energy that the output projections could capture in
their own top-$k$ subspaces but lose in the best common one. It vanishes only
when all of them prefer the same principal directions, and it is largest when
their preferred subspaces are mutually orthogonal.

\paragraph{The effect of fixed-subspace alignment.}
The spectral objective also separates the cost of the shared-subspace
constraint from the cost of a particular fixed subspace. For fixed rank-$k$ orthogonal projectors
$P=(P_C)_{C\in\Pi}$, let $\widehat R_\Pi(P)$ be the objective
in Eq.~\eqref{lin:expectedrisk} evaluated at those projectors.
\begin{proposition}[Fixed-subspace excess error]
\label{lin:fixedalignment}
With the second moments defined above,
\begin{equation}
 \widehat R_\Pi(P)=R_\Pi(k)+\mathcal D_\Pi(P),\qquad
 \mathcal D_\Pi(P)=\sum_{C\in\Pi}
 \left[\sum_{i=1}^k\lambda_i(C_C)-\operatorname{tr}(P_CC_C)\right]\ge0.
 \label{lin:alignmentdeficit}
\end{equation}
\end{proposition}
The deficit measures the target energy missed because the fixed subspace is
not an optimal principal subspace. With unit weights on all output
projections, the difference between the actual shared and fully private
projection errors is
\begin{equation}
 \widehat R_{\mathrm{global}}-\widehat R_{\mathrm{private}}
 =\Gamma_{k,\mathcal J}+\mathcal D_{\mathrm{global}}-\mathcal D_{\mathrm{private}},
 \label{lin:fixedsharing}
\end{equation}
where
$\Gamma_{k,\mathcal J}=\tau_k(\sum_{j\in\mathcal J}C_j)
-\sum_{j\in\mathcal J}\tau_k(C_j)$.
With the attention and MLP sublayers as the atomic output projections,
$\Gamma_{k,\mathcal J}$ is the cost $\Gamma_k$ quoted in
Section~\ref{sec:frame-hierarchy}. Theorem~\ref{lin:covariance} guarantees
$\Gamma_{k,\mathcal J}\ge0$ only for optimally chosen subspaces. For
independently sampled fixed subspaces, Eq.~\eqref{lin:fixedsharing} applies
instead, and relaxing the shared-subspace constraint lowers the error only
when $\Gamma_{k,\mathcal J}$ exceeds the increase in alignment deficit
$\mathcal D_{\mathrm{private}}-\mathcal D_{\mathrm{global}}$.

\paragraph{Grouped matrices and the parameter budget.}
In column-vector notation, split the input of a grouped output projection
into $G$ blocks of sizes $p_g$, with $p=\sum_g p_g$. Given orthonormal bases
$U_g\in\mathbb R^{d\times k}$, its linear map before the output normalisation
is
\begin{equation}
 \widehat W=[U_1B_1\ \cdots\ U_GB_G],\qquad
 B_g\in\mathbb R^{k\times p_g}.
 \label{lin:groupmatrix}
\end{equation}
\begin{proposition}[Fixed-subspace grouped approximation]
\label{lin:fixedgroup}
For a target $W=[W_1\ \cdots\ W_G]$,
\begin{equation}
 \min_{B_1,\ldots,B_G}\|W-\widehat W\|_F^2
   =\sum_g\|(I-U_gU_g^\top)W_g\|_F^2.
 \label{lin:groupresidual}
\end{equation}
The minimum is attained at $B_g=U_g^\top W_g$. The reduced factors contain $kp$ trainable
scalars, and
$\operatorname{rank}(\widehat W)\le
\min\{d,\sum_g\min(k,p_g)\}$.
\end{proposition}

A grouped output projection can therefore write into more than $k$ ambient
directions with the same $kp$ trainable coefficients as a single $k\times p$
factor. It is not an arbitrary matrix of rank $Gk$, however, because each
input block writes only into its own subspace. The fixed bases add $Gdk$
stored values and, like the orthogonal transforms between them, are not
trained. The gates and decoders add trainable parameters, which the counts of
Table~\ref{tab:current-parameter-ledger} include. Proposition~\ref{lin:fixedgroup}
describes this linear map before the output normalisation. The normalisation
only rescales each token's output, so the outputs keep the range of
$\widehat W$, and the gates act only on the transmitted coefficients, whose
aggregation Proposition~\ref{bd:gate} bounds. Locally the groups together hold
$Gk$ coefficients, and how much of this information survives their gated
aggregation into the $k$ communicated coefficients depends on the aggregation
rather than on the ambient rank.

\subsection{Random subspaces and the value of subspace adaptation}
\label{lin:randomframes}

The optima above describe subspaces that adapt to their targets, as the
Grassmannian updates of the original SSN formulation
do~\citep{ramasinghe2025protocol}. SSNs with fixed subspaces instead learn only
the reduced factors, inside output spaces drawn at random, which raises the
question of how much expected projection error adapting the subspaces could
remove. Work on gradient compression suggests that it can be little. The
studies of \citet{rajabi2026principled,rajabi2026randomright}, developed
further by \citet{rajabi2026geometrically}, find randomised gradient subspaces
competitive when optimiser states and discarded gradient components are
handled appropriately, and \citet{thomas2026nosubspace} finds that estimated
gradient subspaces vary substantially across minibatches beyond a small
reproducible core. What matters is therefore the energy that distinguishes
candidate subspaces, rather than any particular basis.

\paragraph{The expected cost of a random subspace.}
For a fixed positive semidefinite second moment $C\in\mathbb R^{d\times d}$,
define $K_k(C)=\sum_{i=1}^k\lambda_i(C)$ and
\begin{equation}
 \begin{aligned}
 R_C(P)&=\operatorname{tr}((I-P)C),\qquad
 R_C^\star=\operatorname{tr}C-K_k(C),\\
 D_C(P)&=R_C(P)-R_C^\star
        =K_k(C)-\operatorname{tr}(PC).
 \end{aligned}
 \label{lin:singlerisk}
\end{equation}
Here $P$ is a rank-$k$ orthogonal projector and $1\le k<d$. Orthonormalising
an independent Gaussian $d\times k$ matrix, as the SSN initialisation does,
gives a uniformly distributed subspace, whose projector is Haar distributed
whatever signs the QR factorisation selects.

\begin{proposition}[Random-subspace excess error]
\label{lin:haarrisk}
If $P$ is a Haar-distributed rank-$k$ orthogonal projector independent of $C$,
then
\begin{equation}
 \mathbb E_P R_C(P)=\left(1-\frac{k}{d}\right)\operatorname{tr}C,
 \qquad
 \mathbb E_P D_C(P)=K_k(C)-\frac{k}{d}\operatorname{tr}C.
 \label{lin:haardeficit}
\end{equation}
Writing $L_C=\lambda_1(C)-\lambda_d(C)$ gives
\begin{equation}
 0\le\mathbb E_P D_C(P)\le\frac{k(d-k)}{d}L_C.
 \label{lin:haarspread}
\end{equation}
\end{proposition}

The expected deficit is the gain of an optimally chosen subspace over a
random one on the same targets. It vanishes for an isotropic second moment,
although the unavoidable rank-$k$ error then still retains the fraction
$1-k/d$ of the target energy, so a small benefit from adapting the subspace is
compatible with a large error from compression.

\paragraph{A uniform guarantee under near-isotropy.}
Spectral spread also controls every candidate subspace, including one
selected after observing the targets.
\begin{proposition}[Limited gain from subspace adaptation]
\label{lin:neariso}
For every rank-$k$ orthogonal projector $P$, with $q=\min\{k,d-k\}$,
\begin{equation}
 0\le D_C(P)\le
 K_k(C)-\sum_{i=d-k+1}^d\lambda_i(C)\le qL_C.
 \label{lin:uniformspread}
\end{equation}
If $\|C-\alpha I\|_2\le\varepsilon\alpha$ for $\alpha>0$ and
$0\le\varepsilon<1$, then
\begin{equation}
 \frac{D_C(P)}{R_C^\star}
 \le\frac{2\varepsilon q}{(d-k)(1-\varepsilon)}.
 \label{lin:nearisoall}
\end{equation}
For an independent Haar projector, the corresponding expectation satisfies
\begin{equation}
 \frac{\mathbb E_P D_C(P)}{R_C^\star}
 \le\frac{2\varepsilon k}{d(1-\varepsilon)}.
 \label{lin:nearisoh}
\end{equation}
\end{proposition}
These bounds make precise when optimising a subspace barely changes its
approximation error, namely when the whole target spectrum is nearly flat,
which a small eigengap at the rank cutoff does not ensure. For several output
projections, the absolute bounds add over the cell moments $C_C$ of
Proposition~\ref{lin:fixedalignment} and bound the total gain from adapting
every subspace.

\paragraph{A stable component and an isotropic remainder.}
Adapting the subspace matters when a few directions carry substantial energy.
Let $C=\alpha I+S$, where $\alpha>0$, $S\succeq0$, and
$\operatorname{rank}S=s\le k$. Then
\begin{equation}
 R_C^\star=\alpha(d-k),\qquad
 D_C(P)=\operatorname{tr}((I-P)S),\qquad
 \mathbb E_P D_C(P)=\left(1-\frac{k}{d}\right)\operatorname{tr}S.
 \label{lin:spikedrisk}
\end{equation}
Any rank-$k$ space that contains $\operatorname{Range}(S)$ is optimal,
whatever its remaining directions, whereas a fully random space generally
misses part of this stable component, at an expected cost of
$(1-k/d)\operatorname{tr}S$. The model thus separates an identifiable core from
an interchangeable remainder, as \citet{thomas2026nosubspace} observes for
gradient subspaces, and shows that the energy of the core rather than its
dimension decides whether adapting the subspace pays off.
Appendix~\ref{lin:randomproofs} proves these identities and the preceding
propositions.

\paragraph{A reference spectrum for random targets.}
The flatness that Proposition~\ref{lin:neariso} requires is a property of the
targets, and randomness alone does not provide it. Let
$X\in\mathbb R^{d\times m}$ hold $m$ independent standard Gaussian samples in
$\mathbb R^d$, with second moment
\begin{equation}
 C_{\mathrm G}=\frac{\alpha}{m}XX^\top,\qquad
 \mathbb E_X C_{\mathrm G}=\alpha I
 \label{lin:wishart}
\end{equation}
Although it is isotropic in expectation, its empirical eigenvalue distribution
converges to the Marchenko--Pastur law as $d,m\to\infty$ with
$d/m\to\gamma\in(0,1)$ \citep{marchenko1967distribution}, whose support is
\begin{equation}
 [\lambda_-,\lambda_+]
 =\bigl[\alpha(1-\sqrt\gamma)^2,
         \alpha(1+\sqrt\gamma)^2\bigr].
 \label{lin:mpedges}
\end{equation}
The spectrum is therefore nearly flat only when there are many samples per
dimension. In the notation of Proposition~\ref{lin:neariso}, $\varepsilon$
tends to $2\sqrt\gamma+\gamma$, which is below one only for
$\gamma<3-2\sqrt2\approx0.17$, that is, with more than about six samples per
dimension. A subspace fitted to such a sample can exploit this spread although
the population has no preferred directions, so an adapted subspace may beat a
random one on the data it was fitted to without generalising. Real targets
can also carry isolated spikes outside the bulk, like the stable component
above.

The SSN bases do not have this spectrum, because orthonormalising the Gaussian
draw leaves a projector with eigenvalues zero and one, and so
Proposition~\ref{lin:haarrisk} rests on their random orientation alone.

\paragraph{Consequences for SSN++.}
Fixed random subspaces are therefore justified when the target spectrum is
nearly flat or its stable component is weak, since changing their orientation
can then gain little, and both conditions can be measured.

Separating random subspaces plays a different role. For fixed target moments
that are independent of the sampled subspaces, linearity gives
\begin{equation}
 \mathbb E_P\widehat R_\Pi(P)
 =\left(1-\frac{k}{d}\right)
   \sum_{j\in\mathcal J}w_j\operatorname{tr}C_j
 \label{lin:randompartition}
\end{equation}
for every partition whose cell subspaces have Haar marginals, so shared and
separate random subspaces have the same expected error while the targets stay
fixed. In training, however, the features and updates of each layer adapt to
the subspaces it is given, and grouping, gated aggregation and the decoders
change how the local representations combine. Any benefit of separate random
subspaces therefore arises from these effects, which
Sections~\ref{sec:frame-hierarchy} and~\ref{sec:grouped-frames} measure in
trained models, whereas the cost of the shared-subspace constraint describes
what optimally adapted subspaces would gain. In preliminary experiments,
learned subspaces gave no loss benefit over fixed ones at equal rank
(Section~\ref{sec:discussion}).

%% file: sections/linear_proofs.tex
\subsection{Proofs}
\label{lin:proofs}

This subsection proves the results above.
Appendices~\ref{lin:projectionproofs} and~\ref{lin:expectedproofs} prove the
refinement and angular-mismatch bounds and the spectral cost of the
shared-subspace constraint, Appendix~\ref{lin:groupproofs} treats grouped
output projections, and Appendix~\ref{lin:randomproofs} proves the
random-subspace results. Appendix~\ref{lin:manifold} bounds the width of
smooth images of a manifold, and Appendix~\ref{lin:counterexamples} bounds the
width of a shared subspace by dividing its dimensions among the output
projections and shows that the cost of the constraint need not decrease with
the rank.

\subsubsection{Projection geometry and partition refinement}
\label{lin:projectionproofs}

\begin{lemma}[Row-space projection]
\label{lin:projectionlemma}
For $S\subseteq\mathbb R^d$, define
$V_S=\{G\in\mathbb R^{n\times d}:\operatorname{Row}(G)\subseteq S\}$.
Then $\dim V_S=n\dim S$, and for every $\Delta\in\mathbb R^{n\times d}$,
\begin{equation}
 \inf_{G\in V_S}\|\Delta-G\|_F
       =\|\Delta(I-P_S)\|_F.
 \label{lin:projectionidentity}
\end{equation}
If $\mathcal F$ is nonempty and compact, the minimum over $k$-dimensional $S$
exists for each integer $0\le k\le d$. Furthermore,
$d^{\mathrm{row}}_k(\mathcal F)\ge
d_{nk}(\mathcal F,\mathbb R^{n\times d})$, where the right-hand side is the
ordinary Kolmogorov width with the Frobenius norm.
\end{lemma}
\begin{proof}
Every row of $G$ can independently occupy $\dim S$ coordinates, proving the
dimension statement. For $G\in V_S$, $G=GP_S$, and the Frobenius inner product
between $\Delta(I-P_S)$ and $\Delta P_S-G$ is zero. Hence
\[
 \|\Delta-G\|_F^2=
 \|\Delta(I-P_S)\|_F^2+\|\Delta P_S-G\|_F^2,
\]
which is minimised at $G=\Delta P_S$. To show attainment, put
$M=\sup_{\Delta\in\mathcal F}\|\Delta\|_F<\infty$. For projectors $P,Q$,
\[
 \left|\sup_{\Delta\in\mathcal F}\|\Delta(I-P)\|_F
       -\sup_{\Delta\in\mathcal F}\|\Delta(I-Q)\|_F\right|
       \le M\|P-Q\|_2.
\]
The objective is therefore continuous on the compact set of rank-$k$
orthogonal projectors. Finally, the family $\{V_S:\dim S=k\}$ is a subset of
all $nk$-dimensional linear subspaces of $\mathbb R^{n\times d}$, so its
approximation infimum cannot be smaller.
\end{proof}

For each cell $C$, the supremum over
$\mathcal F_C=\bigcup_{j\in C}\mathcal F_j$ equals the maximum of the
suprema over its constituent sets. Every choice of cell subspaces therefore
has a worst-case error across output projections of at least
$\max_Cd_k^{\mathrm{row}}(\mathcal F_C)$.
Conversely, the finite union $\mathcal F_C$ is compact and has an optimal
subspace by Lemma~\ref{lin:projectionlemma}. Choosing these minimisers
independently for all cells attains that maximum. This proves
Eq.~\eqref{lin:partitionwidth} and its global and private specialisations.

\begin{proof}[Proof of Theorem~\ref{lin:refinement}]
For each $C'\in\Pi'$, choose the subspace of its unique parent $C\in\Pi$.
Every atomic output projection then has exactly the same approximating
subspace and error as before refinement. This constructs a feasible refined solution with the
coarse optimum's objective value, proving the inequality. The displayed
hierarchy follows by successive refinements. The compactness argument in
Lemma~\ref{lin:projectionlemma} applies to the finite product of Grassmannians,
so all minima exist.
\end{proof}

Equality in Theorem~\ref{lin:refinement} has a direct characterisation. Let
$e'=E_{\Pi'}(k)$. Then $E_\Pi(k)=e'$ if and only if each
coarse cell $C$ admits a $k$-dimensional subspace $S_C$ such that
$e_j(S_C)\le e'$ for every $j\in C$. Necessity uses an attained coarse
optimum. Sufficiency constructs a coarse solution with objective at most $e'$
and then uses refinement. Unlike the expected-error criterion below, this
condition allows a coarse subspace to be suboptimal for an output projection
whose individual optimum is strictly below the threshold set by the worst
output projection.

\begin{proof}[Proof of Proposition~\ref{lin:angular}]
Fix $j$, set $P_j=P_{S_j^\star}$, and let $P=P_{S_C}$ for its assigned cell.
For any $\Delta\in\mathcal F_j$,
\begin{align*}
 \|\Delta(I-P)\|_F
 &\le\|\Delta P_j(I-P)\|_F
       +\|\Delta(I-P_j)(I-P)\|_F\\
 &\le\|\Delta P_j\|_F\|P_j(I-P)\|_2
       +\|\Delta(I-P_j)\|_F\\
 &\le a_j\sin\theta_{\max}(S_j^\star,S_C)+d_j.
\end{align*}
For equal-dimensional subspaces, the projector norm in the second line equals
the sine of the largest principal angle. Taking the supremum, the maximum
over output projections, and then the minimum over cell subspaces gives
$E_\Pi(k)\le\max_jd_j+A_\Pi$. Conversely, every output projection's error
under any subspace is at least $d_j$, which proves the lower inequality. The
decomposition uses a triangle inequality because the two residual components
need not be orthogonal.
\end{proof}

\subsubsection{Expected errors and strictness}
\label{lin:expectedproofs}

\begin{proof}[Proof of Theorem~\ref{lin:covariance}]
For any orthogonal projector $P$, cyclicity of the trace and
$(I-P)^2=I-P$ give
\[
 \mathbb E\|\Delta_j(I-P)\|_F^2
   =\operatorname{tr}\bigl((I-P)C_j\bigr).
\]
No independence between output projections is needed, since the objective
is a sum of individual squared errors rather than the squared error of a sum.
Thus the problem separates over cells, with cell objective
$\operatorname{tr}(C_C)-\operatorname{tr}(PC_C)$.

The spectral maximisation follows from the eigendecomposition. If
$M=\sum_{i=1}^d\lambda_i u_i u_i^\top$ is positive semidefinite and
$P$ has rank $k$, let $q_i=u_i^\top P u_i$. Then $0\le q_i\le1$,
$\sum_iq_i=k$, and
$\operatorname{tr}(PM)=\sum_i\lambda_iq_i\le\sum_{i=1}^k\lambda_i$.
For example, the last inequality follows by moving any available mass from an
index above $k$ to a deficient index at most $k$, which cannot decrease the
sum. The projector onto $\operatorname{span}(u_1,\ldots,u_k)$ attains the
bound. Subtracting from $\operatorname{tr}(M)$ proves the tail formula.

For a split, put $M_a=C_{C_a}$ and
$K_k(M)=\max_{\operatorname{rank}P=k}\operatorname{tr}(PM)$, where all
projectors are orthogonal. Then
\[
 K_k\left(\sum_aM_a\right)
 =\max_P\sum_a\operatorname{tr}(PM_a)
 \le\sum_aK_k(M_a).
\]
The trace terms cancel when subtracting the fine risk from the coarse risk,
yielding Eq.~\eqref{lin:spectralgain}. If one projector maximises every summand,
it attains equality. Conversely let $P_\star$ maximise the sum. Under equality,
\[
 0=\sum_a\left[K_k(M_a)-\operatorname{tr}(P_\star M_a)\right].
\]
Each bracket is nonnegative and must therefore be zero, which makes $P_\star$
a simultaneous maximiser. If $\lambda_k(M_a)>\lambda_{k+1}(M_a)$, its maximising subspace is
unique. Two different such subspaces preclude a simultaneous maximiser and
therefore force strict inequality.
\end{proof}

\begin{proof}[Proof of Proposition~\ref{lin:fixedalignment}]
The fixed-subspace objective is
$\widehat R_\Pi(P)=\sum_{C\in\Pi}
[\operatorname{tr}(C_C)-\operatorname{tr}(P_CC_C)]$.
Subtracting
$R_\Pi(k)=\sum_C[\operatorname{tr}(C_C)-\sum_{i=1}^k\lambda_i(C_C)]$
gives Eq.~\eqref{lin:alignmentdeficit}. Every summand is nonnegative by the same
spectral variational principle. Taking the difference of this identity for
global and fully private partitions, with $w_j=1$, gives
Eq.~\eqref{lin:fixedsharing}.
\end{proof}

\subsubsection{Grouped output projections}
\label{lin:groupproofs}

\begin{proof}[Proof of Proposition~\ref{lin:fixedgroup}]
The columns belonging to different input blocks are disjoint in the matrix
Frobenius norm. Within a block,
\[
 \|W_g-U_gB_g\|_F^2
 =\|(I-U_gU_g^\top)W_g\|_F^2
   +\|U_g^\top W_g-B_g\|_F^2,
\]
using orthogonality and $U_g^\top U_g=I$. The unique minimiser is
$B_g=U_g^\top W_g$, giving Eq.~\eqref{lin:groupresidual}. Counting its entries
gives $\sum_gkp_g=kp$. Each block has rank at most $\min(k,p_g)$ and the
column space of the concatenation is the sum of the block column spaces.
The rank of that sum is at most the sum of the ranks and at most $d$.
\end{proof}

If the $U_g$ may also be chosen optimally, applying the spectral argument above
to each $W_gW_g^\top$ yields
\begin{equation}
 \min_{\substack{U_g^\top U_g=I\\B_g}}
       \|W-[U_1B_1\ \cdots\ U_GB_G]\|_F^2
       =\sum_g\tau_k(W_gW_g^\top).
 \label{lin:grouporacle}
\end{equation}
The corresponding shared-subspace optimum is
$\tau_k(WW^\top)=\tau_k(\sum_gW_gW_g^\top)$, so Theorem~\ref{lin:covariance}
gives the exact benefit of optimal group subspaces over one optimal shared
subspace for this matrix objective. For fixed subspaces the ordering can go
either way. With $d=2$, $k=1$, two scalar input groups, target $W_1=e_1$,
$W_2=0$, shared basis $U=e_1$, and group bases $U_1=e_2$, $U_2=e_1$, the fixed
shared error is zero and the fixed grouped error is one, and reversing the
target to $W_1=e_2$, $W_2=0$ reverses the ordering.

\subsubsection{Random subspaces, spectral spread, and stable components}
\label{lin:randomproofs}

\begin{proof}[Proof of Proposition~\ref{lin:haarrisk}]
Orthogonal invariance implies that $\mathbb E_P P$ commutes with every
orthogonal matrix and hence is a scalar multiple of $I$. Taking its trace
gives $\mathbb E_P P=(k/d)I$. Independence from the target second moment
then gives $\mathbb E_P\operatorname{tr}(PC)=(k/d)\operatorname{tr}C$,
which proves Eq.~\eqref{lin:haardeficit}. With eigenvalues in decreasing order,
\[
 K_k(C)-\frac{k}{d}\operatorname{tr}C
 =\frac{1}{d}\sum_{i=1}^k\sum_{j=k+1}^d
             (\lambda_i(C)-\lambda_j(C)).
\]
Every summand lies between zero and $L_C$, proving Eq.~\eqref{lin:haarspread}.
Applying the expectation identity to each cell and summing proves
Eq.~\eqref{lin:randompartition} without requiring independence between cell
projectors. Gaussian QR gives the stated Haar law because left
multiplication by an orthogonal matrix preserves the Gaussian distribution
and rotates its column space by that same matrix.
\end{proof}

\begin{proof}[Proof of Proposition~\ref{lin:neariso}]
The spectral variational principle bounds $\operatorname{tr}(PC)$ between
the sums of the smallest and largest $k$ eigenvalues. Their difference is
at most $kL_C$. Rewriting the same difference as the sum of the largest
$d-k$ eigenvalues minus the smallest $d-k$ eigenvalues also bounds it by
$(d-k)L_C$. This proves Eq.~\eqref{lin:uniformspread}.
The near-isotropy assumption gives
$L_C\le2\varepsilon\alpha$ and
$R_C^\star\ge(d-k)\alpha(1-\varepsilon)>0$.
Substitution proves Eq.~\eqref{lin:nearisoall}, and the expectation bound
in Eq.~\eqref{lin:haarspread} proves Eq.~\eqref{lin:nearisoh}.
\end{proof}

For Eq.~\eqref{lin:spikedrisk}, all eigenvalues of $C$ are $\alpha$ plus the
corresponding eigenvalues of $S$. Since $s\le k$,
$K_k(C)=k\alpha+\operatorname{tr}S$ and
$R_C^\star=(d-k)\alpha$. Subtracting
$\operatorname{tr}(PC)=k\alpha+\operatorname{tr}(PS)$ gives
$D_C(P)=\operatorname{tr}((I-P)S)$. Its expectation follows from
$\mathbb E_P P=(k/d)I$. Finally,
\[
 \operatorname{tr}((I-P)S)
 =\|(I-P)S^{1/2}\|_F^2
\]
vanishes exactly when $\operatorname{Range}(S)\subseteq\operatorname{Range}(P)$.

\subsubsection{A smooth-manifold upper bound with explicit chart assumptions}
\label{lin:manifold}

Kolmogorov widths relate the approximation error to the dimension of the
output space, but their definition gives no rate at which the error decays
with that dimension. Smooth targets supply one. When the updates depend
smoothly on a few underlying parameters, the row-space width decays
polynomially in the rank. The construction adapts the local polynomial
approximation principle developed for Sobolev classes by
\citet{birman1967piecewise}, surveyed with the classical width theory by
\citet[Chapter~VII]{pinkus1985widths}, to a matrix-valued image of a compact
manifold that one subspace of $\mathbb R^d$ approximates for all token rows.

\begin{assumption}[Quantitative atlas and smooth target map]
\label{lin:atlas}
Let $M$ be a compact manifold of positive dimension $m$, and let $s\ge1$ be an
integer. There are finitely many parametrisations
$\psi_a:\Omega_a\subset\mathbb R^m\to M$ and compact coordinate sets
$K_a\subset\Omega_a$ such that $M=\bigcup_a\psi_a(K_a)$.
For some $0<\varepsilon_0\le1$ and $C_0\ge1$, at each
$0<\varepsilon\le\varepsilon_0$ the sets $K_a$ admit a combined collection
of at most $C_0\varepsilon^{-m}$ centres in their respective $K_a$, so every
$z\in K_a$ is within $\varepsilon$ of a centre from the same chart.
The $\varepsilon_0$-neighbourhood of each $K_a$ lies inside $\Omega_a$.
Let $\Psi:M\to\mathbb R^{n\times d}$ be $C^s$, and write its rows in chart
$a$ as $f_{a,i}:\Omega_a\to\mathbb R^d$. On these neighbourhoods assume
\[
 \max_{a,i}\max_{0\le q\le s}\sup_z
              \|D^q f_{a,i}(z)\|_{\mathrm{op}}\le M_s<\infty,
\]
where $D^0f=f$ is measured in Euclidean norm. All derivatives are derivatives
of the chart pullbacks, and bounds on $D\psi_a$ alone are not substituted for
bounds on higher chart derivatives.
\end{assumption}

Such an atlas exists on every compact smooth manifold, by restricting finitely
many charts to smaller compact sets, and the constants depend on that choice.
Smoothness bounds in ambient coordinates give $M_s$ through the chain rule,
which then needs bounds on $D^q\psi_a$ for every $1\le q\le s$.

\begin{theorem}[Row-space widths of smooth images]
\label{lin:smoothwidth}
Under Assumption~\ref{lin:atlas}, let
$P=\binom{m+s-1}{s-1}$ and $K_0=C_0nP\varepsilon_0^{-m}$. For every integer
$1\le k<d$ satisfying $k\ge K_0$,
\begin{equation}
 d_k^{\mathrm{row}}(\Psi(M))
 \le \frac{\sqrt n M_s}{s!}
             (C_0nP)^{s/m}k^{-s/m}.
 \label{lin:smoothlargerank}
\end{equation}
For all $1\le k\le d$, a valid, possibly loose bound is
\begin{equation}
 d_k^{\mathrm{row}}(\Psi(M))
 \le \sqrt n M_s K_0^{s/m}k^{-s/m},
 \qquad d_d^{\mathrm{row}}(\Psi(M))=0.
 \label{lin:smoothallranks}
\end{equation}
\end{theorem}
\begin{proof}
Fix a resolution $\varepsilon\le\varepsilon_0$ and choose the centres in
Assumption~\ref{lin:atlas}. Expanding each row function about a centre $z_{a,t}$ gives
\[
 f_{a,i}(z)=\sum_{|\beta|\le s-1}
       \frac{\partial^\beta f_{a,i}(z_{a,t})}{\beta!}
                         (z-z_{a,t})^\beta+R_{a,t,i}(z).
\]
For $z\in K_a$ within distance $\varepsilon$, the segment to the centre lies
in the stated neighbourhood. Taylor's integral remainder along this segment
therefore gives
$\|R_{a,t,i}(z)\|_2\le M_s\varepsilon^s/s!$.
Let $S$ span every vector coefficient of these Taylor polynomials for all
centres and all $n$ rows. There are $P$ multi-indices of degree at most $s-1$,
so
\[
 \dim S\le nP C_0\varepsilon^{-m}.
\]
At any point of $M$, select a covering chart and centre. Each row's Taylor
polynomial belongs to $S$. Applying the projection lemma and summing the
$n$ squared remainder bounds gives
\[
 \|\Psi(x)(I-P_S)\|_F
       \le\sqrt n M_s\varepsilon^s/s!.
\]
When $k\ge K_0$, choose
$\varepsilon=(C_0nP/k)^{1/m}\le\varepsilon_0$. Then $\dim S\le k$, and
extending $S$ to dimension exactly $k$ cannot increase the error. Substitution
proves Eq.~\eqref{lin:smoothlargerank}. For $1\le k<K_0$, the zeroth-order bound
gives $d_k^{\mathrm{row}}(\Psi(M))\le\sqrt n M_s$, which is bounded above by
the right-hand side of Eq.~\eqref{lin:smoothallranks}. For $k\ge K_0$, that
right-hand side is at least the bound in Eq.~\eqref{lin:smoothlargerank}, since
$\varepsilon_0\le1$ and $s!\ge1$. Finally the whole ambient space gives exact
representation at $k=d$.
\end{proof}

The factor $n$ in the dimension budget reflects that one output subspace must
serve every token position, and the joint sequence manifold accounts for
attention's dependence on all tokens without assuming independence between
positions.

For a merely Lipschitz chart pullback with rowwise Lipschitz bound
$L$, spanning the row values at the centres instead gives error
$\sqrt nL\varepsilon$ with at most $nC_0\varepsilon^{-m}$ vectors, and hence a
$k^{-1/m}$ rate over the admissible resolutions. Faster rates for nonsmooth
networks require further regularity assumptions. In particular, a transformer
containing a ReLU is not globally piecewise affine simply because its MLP
activation is piecewise affine.

The target map enters the constants of Theorem~\ref{lin:smoothwidth} through
the derivative bound $M_s$ and the covering constant $C_0$ of
Assumption~\ref{lin:atlas}. Estimates of $M_s$ for a trained network scale with
products of the weight norms along its layers, so the bound can lie far above
the actual width, and the atlas itself has to be assumed. Tameness removes
both limitations. A structure on the real numbers is o-minimal if every subset
of $\mathbb R$ that it defines is a finite union of points and
intervals~\citep{vandendries1998tame}, and the sets and maps definable in an
o-minimal structure are called tame. Semialgebraic sets are tame, and so are
sets built with the exponential and with analytic functions restricted to
bounded domains, which together form the o-minimal structure
$\mathbb R_{\mathrm{an},\exp}$~\citep{vandendries1994elementary}. Tameness
excludes infinite oscillation, such as that of $\sin(1/x)$ near zero, and it
bounds the complexity of all members of a definable family uniformly, which is
what replaces the weight-dependent constants of
Theorem~\ref{lin:smoothwidth}.

\begin{remark}[Tame networks]
\label{lin:tame}
Networks built from polynomial, ReLU, exponential, softmax and normalisation
operations are definable in $\mathbb R_{\mathrm{an},\exp}$ and hence tame,
whether or not they are smooth. By the o-minimal form of the Yomdin--Gromov
lemma~\citep{yomdin1987resolution,gromov1987entropy,pila2006rational}, every
bounded definable set of dimension $m$ is covered, for every order $s$, by
finitely many $C^s$ maps from the unit cube whose derivatives up to order $s$
are bounded by the size of the set, and the number of maps is uniform over a
definable family, such as all weight settings of one architecture. An analogue
of Assumption~\ref{lin:atlas} therefore holds for every such network, with the
derivative bound $M_s$ replaced by the size of the targets and the covering
constant $C_0$ by the number of maps. The rate remains $k^{-s/m}$, but its
constant depends on the architecture rather than on the weights.
\end{remark}

\subsubsection{Allocation bounds and the dependence on rank}
\label{lin:counterexamples}

\begin{proposition}[A valid dimension-allocation upper bound]
\label{lin:allocation}
For finitely many nonempty compact sets $\mathcal F_j\subset\mathbb R^{n\times d}$
and nonnegative integers $k_j$ with $\sum_jk_j\le k\le d$,
\begin{equation}
 d_k^{\mathrm{row}}\!\left(\bigcup_j\mathcal F_j\right)
       \le\max_j d_{k_j}^{\mathrm{row}}(\mathcal F_j),
 \label{lin:allocationbound}
\end{equation}
where $d_0^{\mathrm{row}}(\mathcal F_j)=
\sup_{\Delta\in\mathcal F_j}\|\Delta\|_F$.
\end{proposition}
\begin{proof}
Choose an optimal $k_j$-dimensional subspace $S_j$ for each set. Their sum has
dimension at most $\sum_jk_j\le k$. Extend it to a $k$-dimensional subspace
$S$. Since $S_j\subseteq S$, projecting onto $S$ is no worse for any element
of $\mathcal F_j$ than projecting onto $S_j$. Taking suprema proves the claim.
\end{proof}

A shared subspace of rank $k$ is therefore never worse than private subspaces
whose ranks add up to $k$, so the shared-subspace constraint costs at most
what dividing the $k$ dimensions among the output projections costs. For
example, if there are $J$ sets and
$d_r^{\mathrm{row}}(\mathcal F_j)\le c_jr^{-a}$ for positive ranks, with
$a>0$ and $c_j>0$, giving every set $\lfloor k/J\rfloor$ dimensions for
$k\ge J$ yields
\[
 d_k^{\mathrm{row}}\!\left(\bigcup_j\mathcal F_j\right)
       \le\max_j c_j\lfloor k/J\rfloor^{-a}.
\]
In the positive-real relaxation of the allocation, the optimum gives the sets
dimensions in proportion to $c_j^{1/a}$,
\[
 k_j^\star=
   \frac{k c_j^{1/a}}{\sum_i c_i^{1/a}},\qquad
 \lambda_\star=\left(\frac{\sum_j c_j^{1/a}}{k}\right)^a,
\]
because a maximum error of at most $\lambda$ requires
$k_j\ge(c_j/\lambda)^{1/a}$, and summing these requirements proves both
formulas. The relaxed optimum $\lambda_\star$ bounds the best integer
allocation from below.

\paragraph{The cost of the constraint need not decrease with rank.}
Take $n=1$, $d=3$, and let $\mathcal F_1$ and $\mathcal F_2$ be the Euclidean
unit balls of $\operatorname{span}(e_1,e_2)$ and
$\operatorname{span}(e_2,e_3)$, respectively. At rank one, each ball has width
one because every one-dimensional candidate leaves a unit vector in the ball
orthogonal to it. The shared width is also one, since all targets have norm
at most one. At rank two, both individual widths are zero. Write a shared
plane as $v^\perp$, $\|v\|_2=1$. Its errors on the two balls are
\[
 \sqrt{v_1^2+v_2^2},\qquad \sqrt{v_2^2+v_3^2}.
\]
The squared maximum is at least their squared average
$(1+v_2^2)/2\ge1/2$, attained at
$v_2=0$ and $|v_1|=|v_3|=1/\sqrt2$. Thus the shared-minus-private gap at
ranks one, two, and three is, respectively, $0$, $1/\sqrt2$, and $0$. The
constraint costs most at the intermediate rank, where each set fits its own
subspace exactly but no common subspace fits both.

%% file: sections/decoder_theory.tex
\section{Decoding from preceding tokens}
\label{dec:section}

The compressed activations of preceding tokens have already crossed the stage
boundary, so the receiving layer can build a richer representation of each
token from its causal history without additional communication. The analysis
below characterises what the temporal decoder and the attention and MLP
decoders can represent in this way. Appendix~\ref{dec:history} bounds the rank that a decoder over received
history can reach, and Appendix~\ref{dec:reconstruction} characterises the
part of a residual that the implemented decoder family can predict.
Appendix~\ref{dec:private} shows when separate attention and MLP decoders
improve on a single shared decoder. Appendix~\ref{dec:appendix} gives
the proofs.

\subsection{A decoder over received history}
\label{dec:history}

In column-vector notation, consider one stage boundary at which the receiving
layer has orthonormal basis $U\in\mathbb R^{d\times k}$. Let
$z_t\in\mathbb R^k$ be the compressed activation already expressed in the
receiving layer's basis, and set $z_t=0$ for $t\leq0$.  With token embeddings
subtracted, the implemented linear reconstruction is
\begin{equation}
 \widehat y_t=Uz_t+S_G(H_t),\qquad
 S_G(H_t)=\sum_{j=0}^{m}V_jG_jz_{t-j},\qquad
 H_t=(z_t,\ldots,z_{t-m}).
 \label{dec:eq:fir}
\end{equation}
In the temporal decoder, each $V_j\in\mathbb R^{d\times k}$ is a fixed
orthonormal basis and the $G_j\in\mathbb R^{k\times k}$ are learned. The bases
$V_j$ need not be orthogonal to $U$, and the output of the decoder is not
projected onto $U^\perp$. Since gated aggregation also need not produce
$z_t=U^\top y_t$, the residual that the decoder can fill in is
$r_t=y_t-Uz_t$ rather than $(I-UU^\top)y_t$.

\begin{proposition}[Linear history rank]
\label{dec:prop:rank}
For fixed decoder parameters, let $\widehat Y\in\mathbb R^{n\times d}$ contain
the reconstructed vectors in Eq.~\eqref{dec:eq:fir}.  Then
\begin{equation}
 \operatorname{rank}(\widehat Y)\leq \min\{n,d,(m+1)k\}.
 \label{dec:eq:rank}
\end{equation}
\end{proposition}

The terms $Uz_t$ and $V_0G_0z_t$ both depend on the current compressed
activation, so together they contribute only one set of $k$ features. The
further $mk$ directions come from the history, which lets the decoder raise
the attainable rank above $k$ while each token still transmits only $k$
coefficients, drawing on information that has already crossed the boundary.

\subsection{Predictable residuals within the decoder family}
\label{dec:reconstruction}

Fix the encoder, backbone, bases, and distribution of $(r,H)$, with finite
second moments, define $\|f\|_{L^2}^2=\mathbb E\|f\|_2^2$, and let
$\mathcal C$ be the linear space of FIR functions $S_G(H)$ in
Eq.~\eqref{dec:eq:fir}, a finite-dimensional subspace of $L^2$.

\begin{theorem}[Predictable residual in the implemented class]
\label{dec:thm:projection}
If $\Pi_{\mathcal C}$ denotes orthogonal projection in $L^2$, then
\begin{equation}
 \inf_G\mathbb E\|r-S_G(H)\|_2^2
 =\mathbb E\|r\|_2^2-\|\Pi_{\mathcal C}r\|_{L^2}^2.
 \label{dec:eq:projection}
\end{equation}
The improvement is strict exactly when some $S\in\mathcal C$ satisfies
$\mathbb E\langle r,S(H)\rangle\neq0$.
\end{theorem}

The predictable part of the residual thus depends both on the information in
the compressed activations and on how well the fixed bases of the decoder can
express it. More generally, put $\mu(H)=\mathbb E[r\mid H]$.  For any family
$\mathcal F$ of square-integrable functions of $H$,
\begin{equation}
 \inf_{f\in\mathcal F}\mathbb E\|r-f(H)\|_2^2
 =\mathbb E\|r-\mu(H)\|_2^2
   +\inf_{f\in\mathcal F}\mathbb E\|\mu(H)-f(H)\|_2^2.
 \label{dec:eq:conditional}
\end{equation}
The two terms separate information that the history does not contain from
the approximation error of the decoder class. Reconstruction is only one way
in which the decoder can help, since it can also build useful features from
the token history without reproducing any reference residual, and the lag
statistics of Appendix~\ref{app:dyn-synthesis} are consistent with this use.

\subsection{Attention and MLP decoders}
\label{dec:private}

SSN++ adds to the temporal decoder an attention decoder and an MLP decoder,
two further linear FIR filters over the same history with fixed bases of their
own. Attention takes $x+S_A(H)$ as input and the MLP takes $h+S_M(H)$ after the
attention update, so the two decoders reach the residual stream only through
the outputs of their sublayers.

A least-squares model in which every decoder uses the same linear family makes
the potential benefit precise. For targets $r_a$ of the temporal, attention,
and MLP decoders, weights $w_a>0$, and a common linear decoder space
$\mathcal C$, let $u_a=\Pi_{\mathcal C}r_a$ and
$\bar u=(\sum_aw_au_a)/(\sum_aw_a)$.  Then
\begin{equation}
 \underbrace{\inf_{s\in\mathcal C}\sum_aw_a\|r_a-s\|_{L^2}^2}_{R_{\rm shared}}
 -\underbrace{\sum_aw_a\inf_{s_a\in\mathcal C}\|r_a-s_a\|_{L^2}^2}_{R_{\rm private}}
 =\sum_aw_a\|u_a-\bar u\|_{L^2}^2.
 \label{dec:eq:disagreement}
\end{equation}
Separate decoders therefore gain exactly the disagreement between the
representable targets of the sublayers. In SSN++ the fixed bases of the
attention and MLP decoders also differ, so each draws on a function space of
its own, and the architecture retains every function of the temporal decoder
alone, since both added decoders can be set to zero. The removal interventions
of Appendix~\ref{app:dyn-interventions}, in which the attention decoder
matters far more than the MLP decoder, indicate that the two sublayers do ask
for different decoded inputs. Separate decoders also keep separate gradients,
whereas tied parameters would sum them and could cancel.
Appendix~\ref{dec:proof-private} extends this comparison to any number of
decoders and to the separate function spaces of SSN++.

%% file: sections/decoder_proofs.tex
\subsection{Proofs}
\label{dec:appendix}

This subsection proves the results above.
Appendix~\ref{dec:proof-rank} proves the rank bound for a decoder with fixed
parameters, and Appendix~\ref{dec:proof-prediction} derives the optimal
residual prediction within a fixed decoder family.
Appendix~\ref{dec:proof-private} extends the comparison of shared and private
decoders to any number of targets.

\subsubsection{Fixed-parameter rank}
\label{dec:proof-rank}

\begin{proof}[Proof of Proposition~\ref{dec:prop:rank}]
With compressed activations as column vectors, define
\begin{equation}
 M_0=U+V_0G_0,\qquad M_j=V_jG_j\quad(1\leq j\leq m),\qquad
 M=[M_0\ M_1\ \cdots\ M_m].
 \label{dec:eq:blockmatrix}
\end{equation}
Then $M\in\mathbb R^{d\times(m+1)k}$ and
$\widehat y_t=M h_t$, where
$h_t=[z_t^\top,z_{t-1}^\top,\ldots,z_{t-m}^\top]^\top$.
Let $H_n\in\mathbb R^{n\times(m+1)k}$ have rows $h_t^\top$.
Equation~\eqref{dec:eq:fir} gives $\widehat Y=H_nM^\top$, hence
\[
 \operatorname{rank}(\widehat Y)
 \leq\min\{\operatorname{rank}(H_n),\operatorname{rank}(M)\}
 \leq\min\{n,d,(m+1)k\}.
\]
Zero padding at the beginning of the sequence does not change this
factorisation.  No independence assumption on the compressed activations or
mutual orthogonality assumption on the bases is needed.
\end{proof}

The bound concerns the linear reconstruction after the known token embedding
is subtracted, and later nonlinear computation can add further directions to
the hidden states. Within the linear decoder, the extra rank comes only from
using the history, since setting all $G_j=0$ recovers the rank-$k$
expansion.

\subsubsection{Optimal residual prediction in a fixed decoder family}
\label{dec:proof-prediction}

Let
$(\Omega,\mathcal A,\mathbb P)$ describe the fixed distribution of examples
and token positions under consideration.  Let
$r:\Omega\to\mathbb R^d$ and
$H=(z_0,\ldots,z_m):\Omega\to\mathbb R^{(m+1)k}$ have finite second
moments.  Here $z_j$ denotes the compressed activation at lag $j$, not that
of absolute token $j$.
The space $L^2(\Omega;\mathbb R^d)$ has inner product
$\langle f,g\rangle_{L^2}=\mathbb E[f^\top g]$, with functions that are equal
almost surely identified.

\begin{proof}[Proof of Theorem~\ref{dec:thm:projection}]
For fixed bases, define the linear map
\[
 T:\bigl(\mathbb R^{k\times k}\bigr)^{m+1}
 \longrightarrow L^2(\Omega;\mathbb R^d),\qquad
 T(G_0,\ldots,G_m)=\sum_{j=0}^mV_jG_jz_j.
\]
Its image is $\mathcal C$.  Every image has a finite second moment because
the compressed activations do, and $\mathcal C$ has dimension at most
$(m+1)k^2$.
Every finite-dimensional subspace of a Hilbert space is closed; thus the
orthogonal projection $p=\Pi_{\mathcal C}r$ exists and belongs to
$\mathcal C$.  In particular, some collection of mixer matrices realises
$p$, although those matrices need not be unique.

For every $s\in\mathcal C$, orthogonality of $r-p$ to $\mathcal C$ gives
\[
 \|r-s\|_{L^2}^2
 =\|r-p\|_{L^2}^2+\|p-s\|_{L^2}^2.
\]
The minimum is attained at $s=p$.  Applying the same orthogonality to
$r=(r-p)+p$ gives
$\|r-p\|_{L^2}^2=\|r\|_{L^2}^2-\|p\|_{L^2}^2$, proving
Eq.~\eqref{dec:eq:projection}.

The gain is strict if and only if $p\neq0$.  If $p=0$, then $r$ is
orthogonal to every $s\in\mathcal C$.  Conversely, if
$\langle r,s\rangle_{L^2}=0$ for every such $s$, then in particular
$\langle r,p\rangle_{L^2}=\|p\|_{L^2}^2=0$, so $p=0$.
This proves the stated correlation criterion.
\end{proof}

In terms of the fixed bases, the decoder family predicts part of the residual
exactly when the residual, seen through some basis $V_j$, correlates with the
compressed activation at lag $j$,
\begin{equation}
 \Pi_{\mathcal C}r\neq0
 \quad\Longleftrightarrow\quad
 \text{there exists }j\text{ such that }
 \mathbb E[V_j^\top r\,z_j^\top]\neq0,
 \label{dec:eq:moment-criterion}
\end{equation}
because $\mathbb E\langle r,V_jG_jz_j\rangle$ is the Frobenius inner product
between $G_j$ and $\mathbb E[V_j^\top r\,z_j^\top]$ and the $G_j$ vary
independently. These moments, which exist by Cauchy--Schwarz, are uncentred
because the linear FIR has no intercept.

\begin{proof}[Proof of the conditional-expectation identity
in Eq.~\eqref{dec:eq:conditional}]
Let $\mathcal H=\sigma(H)$ and $\mu=\mathbb E[r\mid\mathcal H]$.
Conditional Jensen's inequality gives $\mu\in L^2$.  For every
$\mathcal H$-measurable square-integrable vector $f(H)$,
\[
 \mathbb E\langle r-\mu,\mu-f(H)\rangle=0.
\]
This follows from the defining conditional-expectation property, extended
from bounded to square-integrable test functions by truncation and
Cauchy--Schwarz.  Expanding the square therefore yields
\[
 \mathbb E\|r-f(H)\|_2^2
 =\mathbb E\|r-\mu\|_2^2+\mathbb E\|\mu-f(H)\|_2^2.
\]
The first term is independent of $f$; taking the infimum over
$\mathcal F$ proves Eq.~\eqref{dec:eq:conditional}, whether or not the
infimum in that family is attained.  In the unrestricted family of
square-integrable functions of $H$, choosing $f=\mu$ makes the second
term zero.  Taking $f=0$ also gives
\[
 \mathbb E\|r-\mu\|_2^2
 =\mathbb E\|r\|_2^2-\mathbb E\|\mu\|_2^2.
\]
\end{proof}

\subsubsection{Shared versus private decoder targets}
\label{dec:proof-private}

The common-family comparison in Eq.~\eqref{dec:eq:disagreement} extends to any
finite number of decoder targets, including those of the temporal, attention,
and MLP decoders.

\begin{proposition}[Weighted disagreement cost]
\label{dec:prop:disagreement}
Let $\mathcal C\subseteq L^2(\Omega;\mathbb R^d)$ be a closed linear
subspace, let $r_1,\ldots,r_q\in L^2$, and let $w_a>0$ be constant
weights.  Define $u_a=\Pi_{\mathcal C}r_a$,
$W_{\rm tot}=\sum_aw_a$, and
$\bar u=W_{\rm tot}^{-1}\sum_aw_au_a$.  Then
Eq.~\eqref{dec:eq:disagreement} holds, and equivalently
\begin{equation}
 R_{\rm shared}-R_{\rm private}
 =\frac{1}{W_{\rm tot}}\sum_{a<b}w_aw_b\|u_a-u_b\|_{L^2}^2.
 \label{dec:eq:pairwise-disagreement}
\end{equation}
In particular, the gap is positive exactly when some representable
targets differ in $L^2$.
\end{proposition}

\begin{proof}
Since $r_a-u_a$ is orthogonal to $\mathcal C$, for every $s\in\mathcal C$
\[
 \|r_a-s\|_{L^2}^2
 =\|r_a-u_a\|_{L^2}^2+\|u_a-s\|_{L^2}^2.
\]
Independent minimisation over $s_a$ gives
$R_{\rm private}=\sum_aw_a\|r_a-u_a\|_{L^2}^2$.
For the common $s$, the identity $\sum_aw_a(u_a-\bar u)=0$ gives
\[
 \sum_aw_a\|u_a-s\|_{L^2}^2
 =\sum_aw_a\|u_a-\bar u\|_{L^2}^2
   +W_{\rm tot}\|\bar u-s\|_{L^2}^2.
\]
Because $\bar u\in\mathcal C$, the last term can be made zero.  This
proves Eq.~\eqref{dec:eq:disagreement}.  Expanding both sides of
\[
 \sum_{a<b}w_aw_b\|u_a-u_b\|_{L^2}^2
 =W_{\rm tot}\sum_aw_a\|u_a\|_{L^2}^2
  -\Bigl\|\sum_aw_au_a\Bigr\|_{L^2}^2
\]
proves Eq.~\eqref{dec:eq:pairwise-disagreement}.  All weights are positive,
so this sum vanishes precisely when every $u_a$ is the same element of
$L^2$.
\end{proof}

The identity also covers the temporal decoder with additive attention and MLP
decoders when all three use the same linear family, since any decoded inputs
$(s_0,s_A,s_M)\in\mathcal C^3$ are realised by the temporal decoder output
$s_0$ and the attention and MLP decoder outputs $s_A-s_0$ and $s_M-s_0$, which
belong to $\mathcal C$ by linearity.

In SSN++ the fixed bases define different spaces $\mathcal C_0$,
$\mathcal C_A$, and $\mathcal C_M$, and the attainable tuples are
\begin{equation}
 \mathcal T=\{(s,s+t_A,s+t_M):
     s\in\mathcal C_0,\ t_A\in\mathcal C_A,\ t_M\in\mathcal C_M\}.
 \label{dec:eq:actual-tuples}
\end{equation}
Both added decoders can output zero, so
$\{(s,s,s):s\in\mathcal C_0\}\subseteq\mathcal T$, and for any objective on
these tuples the infimum over $\mathcal T$ is no larger than over the shared
tuples. The separate decoders are therefore never worse than a shared one at
the optimum, and they gain the full disagreement of
Eq.~\eqref{dec:eq:disagreement} whenever $\mathcal C_A$ and $\mathcal C_M$
contain the differences $s_A-s_0$ and $s_M-s_0$ of the optimal decoded
inputs.

%% file: sections/boundary_theory.tex
\section{Orthogonal transforms and quantised communication}
\label{sec:boundary}
A compressed activation transmitted exactly between two layers expands to
different vectors in their two subspaces, and quantised communication adds a
rounding error on top of this architectural change. This appendix separates
the two effects and follows them through depth. Appendix~\ref{bd:results} bounds the ambient defect of an orthogonal
transform (Proposition~\ref{bd:transport}) and the norm and Lipschitz
constant of gated aggregation (Proposition~\ref{bd:gate}), and propagates
both kinds of error through depth (Theorem~\ref{bd:propagation}).
Appendix~\ref{bd:quantisation} relates the rounding of the communicated
activations and the rank allowed by a fixed byte budget to that bound, and
Appendix~\ref{app:boundary} gives the proofs.

\subsection{Transforms, aggregation, and error propagation}
\label{bd:results}

\begin{proposition}[Orthogonal transforms preserve norms of compressed activations, not ambient vectors]
\label{bd:transport}
Let $U,V\in\mathbb{R}^{d\times k}$ have orthonormal columns and let
$T=\operatorname{polar}(U^{\top}V)\in O(k)$. Then $\|bT\|_F=\|b\|_F$, but
\begin{equation}
 \|bU^{\top}-bTV^{\top}\|_F
 \le 2\sin(\theta_{\max}(U,V)/2)\|b\|_F.
 \label{eq:transport-defect}
\end{equation}
The coefficient is the exact operator norm of $U-VT^{\top}$.
\end{proposition}
The defect vanishes when the two bases span the same subspace and is close to
its largest value for independent random subspaces, since the principal angles
between two random 40-dimensional subspaces of $\mathbb R^{2048}$ lie between
about 74 and 90 degrees. The transform therefore keeps the coefficients
exactly while changing the ambient vectors they expand to, and each receiving
layer learns to read them in its own subspace. Unlike an ordinary residual
sum, which can accumulate a union of layer subspaces, SSN++ replaces the
residual stream at every boundary by a transformed $k$-dimensional compressed
activation.

\begin{proposition}[An explicit scalar-gate bound]
\label{bd:gate}
For the gate in Eq.~\eqref{eq:compact-gate}, $\epsilon>0$, $0\le\delta\le1$, orthogonal $T_g$, and
$F(Z)=\sum_g\alpha_g(Z)z_gT_g$, one has
$\|F(Z)\|_2\le(1+\delta)\sqrt{G}\|Z\|_F$.
On $\|Z\|_F\le R$, a Lipschitz bound is
\begin{equation}
 L_F\le\sqrt{G}\left(1+\delta+
                  \frac{R\delta\|A\|_2}{\epsilon}\right).
 \label{eq:gate-lip}
\end{equation}
\end{proposition}
Because every gain lies between $1-\delta$ and $1+\delta$, aggregation can amplify the norm of
the group outputs by at most $(1+\delta)\sqrt G$, but its sensitivity to a
perturbation also grows with the gate weights $\|A\|_2$ and with $R/\epsilon$,
since the gate reads log-energies that change quickly for small group
outputs.

\begin{theorem}[Architectural and communication error through depth]
\label{bd:propagation}
Let $f_\ell,\widetilde f_\ell$ be reference and modified maps on full sequence
states in common domains containing both trajectories. Suppose
$\sup_x\|f_\ell(x)-\widetilde f_\ell(x)\|\le\varepsilon_\ell$ and
$\operatorname{Lip}(f_\ell)\le K_\ell$. Suppose quantisation contributes an
additional discrepancy $\sup_x\|\widetilde f_\ell^{Q}(x)-\widetilde f_\ell(x)\|
\le q_\ell$ on the same domain. From identical
inputs,
\begin{equation}
 \|h_L-\widehat h_L\|
 \le\sum_{\ell=1}^{L}(\varepsilon_\ell+q_\ell)
                    \prod_{j=\ell+1}^{L}K_j.
 \label{eq:propagation}
\end{equation}
\end{theorem}
An error introduced at boundary $\ell$ is thus amplified by the Lipschitz
constants of all later layers, so that with constants above one the early
boundaries weigh most, and exact communication removes the rounding terms
$q_\ell$ altogether. The sequence states include the history of compressed
activations that the decoders read, and a linear FIR decoder changes its
output by at most $(1+\sum_{j=0}^m\|G_j\|_2)\|\eta\|$ under an input
perturbation $\eta$ in sequence Frobenius norm, so a bound on $q_\ell$ covers
the retained history, the attention and MLP decoders, and the rest of the
stage.

\subsection{Quantised communication and rank}
\label{bd:quantisation}
Quantisation acts on the transmitted compressed activation and on its gradient
in the backward pass, and the receiving layer dequantises both for
floating-point computation, so the analysis concerns only the stage boundary.
For nearest rounding to a grid of step $s$ with $2M+1$ levels, no clipping,
and exact arithmetic, a token's compressed activation of $k$ coefficients
satisfies $\|Q(z)-z\|_2\le\sqrt{k}s/2$, and this rounding error is the term
$q_\ell$ of Theorem~\ref{bd:propagation}. With one scale per token, the step
$s=\|z\|_\infty/M$ is set by the largest coefficient, so the relative
error depends on how the energy of $z$ is spread over its coordinates. Let
$\kappa(z)=\|z\|_\infty/\mathrm{RMS}(z)=\sqrt k\,\|z\|_\infty/\|z\|_2$ be the
ratio of the largest absolute coefficient to the root-mean-square, which
ranges from 1, when all coefficients have the same size, to $\sqrt k$, when
one coefficient holds all the energy. Then
\begin{equation}
 \frac{\|Q(z)-z\|_2}{\|z\|_2}\le\frac{\kappa(z)}{2M},
 \label{bd:crest}
\end{equation}
so coefficients without outliers quantise with a small relative error.
Rotation-based quantisers such as QuaRot~\citep{ashkboos2024quarot} and the
incoherence processing of QuIP~\citep{chee2023quip} keep $\kappa$ small by
expressing a vector in a random orthogonal frame that is independent of how
the vector was formed. SSNs build this in, since every layer transmits
coefficients in a basis drawn at random and fixed before training.

\begin{proposition}[Coefficients in an independent random frame]
\label{bd:haar}
Let the transmitted coefficients be $z=wR$, where $w\in\mathbb R^k$ is nonzero
and formed in some frame, and $R$ is a Haar-distributed orthogonal
$k\times k$ matrix independent of $w$. Then $z/\|z\|_2$ is uniform on
$S^{k-1}$ and independent of $\|z\|_2$, so
$\Pr(\kappa(z)\ge\tau)\le 2k\,e^{-\tau^2/2}$ for every $\tau>0$, and with exact
scales the relative error $\|Q(z)-z\|_2/\|z\|_2$ has the same distribution as
for i.i.d.\ Gaussian coefficients. At $k=40$, $\kappa(z)<4.25$ with probability
at least $0.99$.
\end{proposition}

The condition holds at initialisation, and after training if every update is
equivariant under rotations of the transmitted frame. AdamW normalises each
coordinate separately and is equivariant only under signed permutations, so
trained models need not meet the condition. The proposition is therefore a
sufficient condition for outlier-free coefficients, and
Appendix~\ref{app:dyn-wire} measures the coefficients that trained SSNs
transmit. Appendix~\ref{bd:proof-haar} gives the proof. The implementation rounds scales
through BF16 and clips to the finite grid, and Appendix~\ref{bd:rounding}
includes the resulting saturation error. In the backward pass,
straight-through and stochastic-rounding rules optimise through the rounded
forward map, and stochastic rounding is unbiased in the absence of
clipping.

With a fixed readout $A_{\rm out}$, per-token cross-entropy changes by at most
$\sqrt{2}\|A_{\rm out}\|_2\|h-\widehat h\|_2$, with any final normalisation
adding its Lipschitz factor, which turns the state bound of
Theorem~\ref{bd:propagation} into a bound on the loss.

\paragraph{Rank at a fixed byte budget.}
A larger rank lowers the best attainable approximation error, while rounding
adds the term $q_\ell$ of Eq.~\eqref{eq:propagation}, so rank and precision
trade off at a fixed number of bytes. In our models the larger rank wins at
equal bytes (Section~\ref{sec:quantisation-results}), and
Appendix~\ref{bd:width-budget} derives the byte constraint and the
corresponding error bound.

%% file: sections/boundary_proofs.tex
\subsection{Proofs and integer communication}
\label{app:boundary}

This subsection proves the results above and treats the
integer communication format in more detail. Appendices~\ref{bd:proof-transport},
\ref{bd:proof-gate}, and~\ref{bd:proof-propagation} prove
Propositions~\ref{bd:transport} and~\ref{bd:gate} and
Theorem~\ref{bd:propagation}, and Appendix~\ref{bd:inclusion} shows that
models with gated aggregation or a temporal decoder contain their simpler
counterparts. Appendix~\ref{bd:rounding} bounds rounding and saturation
errors and discusses the backward approximations, and
Appendix~\ref{bd:width-budget} derives the byte constraint that sets the
largest rank at a fixed budget.
Appendix~\ref{bd:proof-haar} proves Proposition~\ref{bd:haar}.

\subsubsection{Proof of Proposition~\ref{bd:transport}}
\label{bd:proof-transport}
Let $U^{\top}V=A\Sigma B^{\top}$ be a singular value decomposition, with
$A,B\in O(k)$ and $\Sigma=\operatorname{diag}(\sigma_i)$, where
$\sigma_i=\cos\theta_i$.
Choose $T=AB^{\top}$, including any orthogonal completion at zero singular values.
Orthogonality gives $\|bT\|_F=\|b\|_F$. Moreover,
\[
 (U-VT^{\top})^{\top}(U-VT^{\top})
 =2I-U^{\top}VT^{\top}-TV^{\top}U
 =2A(I-\Sigma)A^{\top}.
\]
Its largest eigenvalue is $2(1-\cos\theta_{\max})$, proving the stated
operator norm and Frobenius inequality. Procrustes also minimises
$\|U^{\top}V-Q\|_F$ over $Q\in O(k)$, with minimum squared distance
$\sum_i(1-\sigma_i)^2$. Indeed, expanding the square reduces the optimisation
to maximising $\operatorname{tr}(Q^{\top}A\Sigma B^{\top})\le\sum_i\sigma_i$.
The transform is unique when all $\sigma_i>0$, which holds almost surely for
independent random subspaces. Summing the transformed compressed activations
of several groups, as the gated aggregation does, is nevertheless many-to-one
even though each transform is orthogonal.

\subsubsection{Proof of Proposition~\ref{bd:gate}}
\label{bd:proof-gate}
Let $r_g(Z)=\|z_g\|_2$ and $C=I-\mathbf{1}\mathbf{1}^{\top}/G$. The maps
$Z\mapsto r(Z)$ and $C$ have Lipschitz constant at most one; $r\mapsto
\log(r+\epsilon)$ has Lipschitz constant at most $1/\epsilon$ on $r\ge0$.
Since componentwise $\tanh$ is one-Lipschitz,
\[
 \|\alpha(Z)-\alpha(Z')\|_2
 \le\delta\|A\|_2\|Z-Z'\|_F/\epsilon.
\]
The linear operation that applies each group's orthogonal transform and then
sums the results has norm $\sqrt G$.
Further, $|\alpha_g|\le1+\delta$ and
\begin{align*}
 \|\alpha(Z)\odot Z-\alpha(Z')\odot Z'\|_F
 &\le(1+\delta)\|Z-Z'\|_F
       +\|[\alpha(Z)-\alpha(Z')]\odot Z'\|_F\\
 &\le\left(1+\delta+R\delta\|A\|_2/\epsilon\right)\|Z-Z'\|_F.
\end{align*}
Here $\odot$ scales complete rows, completing both bounds.

\subsubsection{Baseline inclusion}
\label{bd:inclusion}
Fix all bases, ranks, normalisation choices, and upstream sublayers. A model
with gated aggregation includes its ungated version by setting the gate matrix
and bias to zero. A model with a temporal decoder includes the same
architecture without that decoder by setting all $G_j=0$, and the attention
and MLP decoders may independently be zero. Thus, whenever
$\mathcal{H}_0\subseteq\mathcal{H}_1$ is obtained by these settings, for any
well-defined task risk $R$,
\[
 \inf_{h\in\mathcal{H}_1}R(h)\le\inf_{h\in\mathcal{H}_0}R(h).
\]
The inequality holds for population and empirical risk alike, because it
takes the infimum over a larger function class. Since the gates start at a
gain of one and all decoder mixers at zero (Appendices~\ref{app:detail-gated-folds}
and~\ref{app:detail-causal-synthesis}), each richer model also begins training
exactly as its simpler counterpart.

\subsubsection{Proof of Theorem~\ref{bd:propagation}}
\label{bd:proof-propagation}
Let $e_\ell=\|h_\ell-\widehat h_\ell\|$, and denote the actually communicated
modified map by $\widetilde f_\ell^{Q}$. The assumptions give
\begin{align*}
e_\ell
&\le\|f_\ell(h_{\ell-1})-f_\ell(\widehat h_{\ell-1})\|
 +\|f_\ell(\widehat h_{\ell-1})-\widetilde f_\ell(\widehat h_{\ell-1})\|
 +\|\widetilde f_\ell(\widehat h_{\ell-1})-
             \widetilde f_\ell^Q(\widehat h_{\ell-1})\|\\
&\le K_\ell e_{\ell-1}+\varepsilon_\ell+q_\ell.
\end{align*}
Unrolling from $e_0=0$ proves the result. The common domain allows models of
different ranks to be compared after embedding their representations in a
common ambient or augmented sequence state, and the bounds hold at perturbed
states as well as along the reference trajectory.

For a causal shift $P_j$ with left zero padding, $\|P_j Z\|_F\le\|Z\|_F$.
The orthonormal bases of the temporal decoder have norm one, so
\[
 \|D(Z)-D(Z')\|_F\le
 \left(1+\sum_{j=0}^m\|G_j\|_2\right)\|Z-Z'\|_F.
\]
Finite memory bounds the shift operator, while the learned mixer norms remain
explicit in the decoder's Lipschitz constant.

For logits $a$, cross-entropy for class $y$ has gradient
$\operatorname{softmax}(a)-e_y$ of Euclidean norm at most $\sqrt2$.
The mean-value inequality and a fixed linear readout yield the loss bound in
Appendix~\ref{bd:quantisation}.
For mean loss over $n$ tokens, Cauchy--Schwarz gives
$\sqrt{2/n}\|A_{\rm out}\|_2\|H-\widehat H\|_F$.

\subsubsection{Rounding, saturation, and backward approximations}
\label{bd:rounding}
Let $s>0$ be the \emph{stored} scale and
$Q_s(x)=s\operatorname{clip}(\operatorname{round}(x/s),-M,M)$.
In exact arithmetic,
\begin{equation}
 |Q_s(x)-x|\le s/2+(|x|-Ms)_+.
 \label{eq:quant-clipping}
\end{equation}
Projection onto $[-Ms,Ms]$ moves $x$ by $(|x|-Ms)_+$, and subsequent
rounding within that interval adds at most $s/2$.
Thus for a group of $q$ coefficients,
\[
 \|Q_s(z)-z\|_2\le \sqrt q\,s/2+
       \|(|z|-Ms\mathbf{1})_+\|_2.
\]
For independent scale groups, the squared group bounds add. Rounding the scale
to BF16 can reduce $Ms$ below the group's original maximum, so the saturation
term can be nonzero even when the scale was derived from that maximum, and the
final floating-point cast adds a further rounding error. The implementation
uses a positive scale floor, so zero rows remain zero.

Without clipping, stochastic rounding to adjacent grid points satisfies
$\mathbb{E}[Q_s(x)\mid x,s]=x$ and
$\operatorname{Var}(Q_s(x)\mid x,s)\le s^2/4$. For independent repetitions of
the \emph{same fixed quantity}, averaging $N$ draws divides this variance by
$N$. A straight-through backward rule differentiates through the
piecewise-constant forward quantiser as if it were the identity.

\subsubsection{Increasing the rank at a fixed communication budget}
\label{bd:width-budget}
Ignoring token identifiers, packet headers, padding, and alignment, uniform
BF16 communication uses $2k$ bytes per token per direction. Per-token INT8
quantisation with one BF16 scale uses $k+2$ bytes. Packed per-token INT4
quantisation with one BF16 scale uses $\lceil k/2\rceil+2$ bytes, and INT4
with groups of eight and one scale per group uses $k/2+2k/8$ when $8\mid k$.
A forward-INT8/backward-INT4 format therefore uses $k+2$ and $k/2+2$ bytes in
the two directions, respectively, for even $k$. For communication precisions
$b_F,b_B$ and scale overheads $s_F,s_B$ bytes per token, the
forward-plus-backward constraint at each stage boundary is
\begin{equation}
 B(k,b_F,b_B)=\left\lceil\frac{kb_F}{8}\right\rceil+s_F
             +\left\lceil\frac{kb_B}{8}\right\rceil+s_B
 \le B_0.
 \label{eq:wire-budget}
\end{equation}
Here $s_F=s_B=0$ for the BF16 reference and $s_F=s_B=2$ for the per-token
INT8/INT4 format. At $B_0=160$, the maximal ranks are $40$ and $104$,
respectively. The latter uses $106$ forward and $54$ backward bytes, compared
with $80$ in each direction for BF16.

The comparison of designs uses a common padded state space, norms, reference
maps, and reference Lipschitz bounds $K_j$ valid for every candidate rank.
Let $\eta_\ell(k,b_F)$ uniformly bound the forward perturbation of the history
of compressed activations in the chosen sequence norm at stage boundary
$\ell$. Let $D_{\ell,k}$ map this input to \emph{all affected coordinates} of
the state used in Theorem~\ref{bd:propagation}, including the retained
history, the attention and MLP decoders, and any subsequent computation
assigned to that stage. Holding other inputs fixed, suppose $D_{\ell,k}$ has
Lipschitz constant at most
$L_{D,\ell}(k)$ uniformly on the common domain. Then
$q_\ell\le L_{D,\ell}(k)\eta_\ell(k,b_F)$, and each feasible design has
the certificate
\begin{equation}
 \|h_L-\widehat h_L\|
 \le \Phi(k,b_F):=
 \sum_{\ell=1}^{L}\bigl(\varepsilon_\ell(k)
          +L_{D,\ell}(k)\eta_\ell(k,b_F)\bigr)
                    \prod_{j=\ell+1}^{L}K_j.
 \label{eq:wire-budget-certificate}
\end{equation}
Because $D_{\ell,k}$ covers more than the temporal decoder, its constant
combines those of all affected outputs. For their Euclidean concatenation with
constants $L_0,L_A,L_M,L_H$ a bound is $\sqrt{L_0^2+L_A^2+L_M^2+L_H^2}$, and any
subsequent map multiplies its own Lipschitz factor. A per-token error bound $e$
implies a sequence Frobenius error of at most $\sqrt n\,e$, and stacking $m+1$
lags adds at most a factor $\sqrt{m+1}$, unless $\eta_\ell$ already measures
the stacked history.

Stage boundaries without quantisation have $\eta_\ell=0$, so the certificate
trades the architectural approximation error of a larger rank against the
forward rounding error of a lower precision, subject to
Eq.~\eqref{eq:wire-budget}. The backward precision enters through the byte
constraint and through the training trajectory.

\subsubsection{\texorpdfstring{Proof of Proposition~\ref{bd:haar}}{Proof of the random-frame proposition}}
\label{bd:proof-haar}
With $s=\|z\|_\infty/M$ no coefficient is clipped and each rounding error
is at most $s/2$, so
$\|Q(z)-z\|_2\le\sqrt k\,\|z\|_\infty/(2M)=\kappa(z)\|z\|_2/(2M)$, which is
Eq.~\eqref{bd:crest}.

Fix $w\ne0$. For every orthogonal $O$, $RO$ has the same law as $R$, so the
law of $wR$ is invariant under right multiplication by orthogonal matrices.
The only such law on the sphere of radius $\|w\|_2$ is the uniform one, so
$z/\|z\|_2=(w/\|w\|_2)R$ is uniform on $S^{k-1}$ for every $w$. Its conditional
law does not depend on $w$, so it is independent of $w$ and in particular of
$\|z\|_2=\|w\|_2$.

Let $u$ be uniform on $S^{k-1}$. For $0\le t<1$ the cap bound
$\Pr(u_i\ge t)\le e^{-kt^2/2}$~\citep[Lemma~2.2]{ball1997elementary} and
symmetry give $\Pr(|u_i|\ge t)\le 2e^{-kt^2/2}$, and a union bound over the $k$
coordinates gives
\[
 \Pr(\kappa(z)\ge\tau)=\Pr\bigl(\max_i|u_i|\ge\tau/\sqrt k\bigr)
 \le 2k\,e^{-\tau^2/2}.
\]
For $\tau\ge\sqrt k$ the probability is zero, since $\kappa\le\sqrt k$ and
equality has probability zero. At $k=40$ and $\tau=4.25$ the bound is
$80\,e^{-9.03}<0.0096$.

With exact scales $Q(cz)=cQ(z)$ for every $c>0$, since the step scales with
$\|z\|_\infty$ and the rounded integers do not change. The relative error is
therefore a function of $z/\|z\|_2$ alone. For i.i.d.\ Gaussian coefficients
$g$, $g/\|g\|_2$ is also uniform on $S^{k-1}$, so the two relative errors have
the same law.

%% file: sections/experimental_details.tex
\section{Experimental setup and measurement protocols}
\label{app:experimental-details}

This appendix describes how the experiments of Section~\ref{sec:experiments}
were configured and measured. Appendix~\ref{app:setup-models} gives the model
configurations, the parameter-matched SSNs, and the trainable parameters of
every model,
Appendix~\ref{app:baseline-adaptations} the MAPL implementation, and
Appendix~\ref{app:budgets-evaluation} the training budgets, optimiser, loss
aggregation and downstream evaluation. Appendix~\ref{app:communication-computation}
explains the byte accounting and how measured throughput becomes training
time, and Appendix~\ref{app:pipeline-timing} describes the 200\,Mb/s
pipeline and reports its results at all three sizes. The separate 10,000-update
1B study behind the ablations and the training dynamics is described in
Appendix~\ref{app:ablation-study}.

\subsection{From communication savings to model quality}
\label{app:setup-models}

The central empirical question is whether richer local representations narrow
the loss gap to an uncompressed transformer while preserving the communication
savings of the SSN. Comparisons at similar parameter counts distinguish
this benefit from simply increasing model size, while training throughput and
downstream evaluation establish its computational cost and transfer beyond
language-modelling loss. We study Llama-3-family
transformers~\citep{grattafiori2024llama3} at three sizes.
The 229M setting has eight transformer layers and residual width 1024,
the 1B setting has 16 layers and width 2048, and the 2B setting has 20 layers
and width 2560. All use head width 64 and eight key--value heads. Every
compressed model keeps its final transformer layer dense, and the output head
is dense in every model. The last compressed layer does not compress its output
but passes its full residual stream to that dense layer, so the two share the
final pipeline stage, and a stage boundary follows each earlier transformer
layer, giving $L-2$ boundaries for $L$ layers. The compressed models therefore have
six, fourteen, and eighteen compressed stage boundaries at the three sizes.
With BF16
communication, SSN++ uses ranks $k=20,40,50$, respectively, and
Table~\ref{tab:communication-config} lists the rank, bytes, and compression of
every model. Local computation remains floating point throughout.

\begin{table}[htbp]
\caption{Communication at every stage boundary. Rank is the number of
coefficients per token and direction, the subspace rank $k$ for SSN and SSN++
and the bottleneck width for MAPL. Bytes count the activations and
gradients per token and stage boundary, and compression is the $4d$ bytes of
the dense residual stream divided by a model's bytes. The 229M, 1B, and 2B
models have 8, 16, and 20 transformer layers of width 1024, 2048, and 2560, and
six, fourteen, and eighteen compressed stage boundaries.}
\label{tab:communication-config}
\centering
\footnotesize
\setlength{\tabcolsep}{2.5pt}
\begin{tabular}{lrrrrrrrrr}
\toprule
& \multicolumn{3}{c}{229M} & \multicolumn{3}{c}{1B} & \multicolumn{3}{c}{2B} \\
\cmidrule(lr){2-4}\cmidrule(lr){5-7}\cmidrule(lr){8-10}
Model & Rank & Bytes & Compression & Rank & Bytes & Compression & Rank & Bytes & Compression \\
\midrule
Dense & -- & 4,096 & 1.0 & -- & 8,192 & 1.0 & -- & 10,240 & 1.0 \\
\denserule
SSN & 20 & 80 & 51.2 & 40 & 160 & 51.2 & 51 & 204 & 50.2 \\
SSN, matched params & 20 & 80 & 51.2 & 40 & 160 & 51.2 & 51 & 204 & 50.2 \\
MAPL & 20 & 80 & 51.2 & 40 & 160 & 51.2 & 50 & 200 & 51.2 \\
\denserule
SSN++ & 20 & 80 & 51.2 & 40 & 160 & 51.2 & 50 & 200 & 51.2 \\
SSN++ INT8 & 40 & 84 & 48.8 & 80 & 164 & 50.0 & 100 & 204 & 50.2 \\
SSN++ INT8/INT4 & 52 & 82 & 50.0 & 104 & 160 & 51.2 & 130 & 199 & 51.5 \\
\bottomrule
\end{tabular}
\end{table}

At 229M, the backbone has 16 query heads, an MLP hidden width of 4096,
and a vocabulary of 50,257 tokens. The nonlinear value network has hidden
width 5024 and input normalisation in both SSN++ and the parameter-matched
SSN. SSN++ uses eight groups in each attention and MLP output projection.
Its six compressed stage boundaries follow transformer layers 0--5, and layer
6, the last compressed layer, keeps its compressed output projections.

The SSN establishes the performance of a single shared subspace. The
parameter-matched SSN uses the same nonlinear value network and embedding
reparametrisation as SSN++, separating additional parameter capacity from
the choice of local subspaces and decoders. At every size the
parameter-matched SSN and SSN++ differ by less than $0.06\%$ in trainable
parameters (Table~\ref{tab:current-parameter-ledger}).
Uncompressed transformers provide the quality reference at all three sizes.

\begin{table}[htbp]
\caption{Trainable parameters (millions) of the models in the main
comparisons, excluding the fixed embeddings and the fixed orthonormal bases.
The higher ranks of the quantised SSN++ models add parameters to their output
projections and decoders.}
\label{tab:current-parameter-ledger}
\centering
\small
\setlength{\tabcolsep}{6pt}
\begin{tabular}{lrrr}
\toprule
Model & 229M & 1B & 2B \\
\midrule
Dense & 228.77 & 1078.34 & 1987.57 \\
\denserule
SSN & 192.77 & 800.68 & 1426.10 \\
SSN, matched params & 228.68 & 1077.19 & 1986.49 \\
MAPL & 234.91 & 1107.56 & 2035.00 \\
\denserule
SSN++ & 228.74 & 1077.80 & 1987.43 \\
SSN++ INT8 & 230.66 & 1087.15 & 2004.77 \\
SSN++ INT8/INT4 & 231.87 & 1093.35 & 2016.35 \\
\bottomrule
\end{tabular}
\end{table}

\subsection{MAPL comparison}
\label{app:baseline-adaptations}

MAPL~\citep{janson2026mapl} provides an alternative way to communicate
compressed activations between the same backbone layers. It retains dense
attention and MLP maps and linear value projections. The comparison therefore
concerns this method implemented in our backbone
with the common AdamW configuration of
Appendix~\ref{app:budgets-evaluation}, except for the MAPL projectors
described below, rather than a reproduction of the paper's
original training setup.

In the 229M comparison, MAPL uses a learned orthonormal $d\times20$ projector at each stage boundary
and rank-20 token anchors with learned coefficients and fixed expansion maps.
It shares the rank, BF16 communication, and training-token budget
of the SSN and SSN++, while differing in its local computation.

For this comparison, MAPL updates its projectors using SPEL with peak step
size $2.5\times10^{-3}$ and momentum $0.95$. Polar factors are computed by
thin SVD. Anchor coefficients use AdamW with a $28\times$ learning-rate
multiplier, giving a peak rate of $8.4\times10^{-3}$, and zero weight decay.
All MAPL AdamW groups use $\epsilon=10^{-20}$ instead of the common
$10^{-8}$. The common warmup and cosine schedule scale each group's own
initial rate.

\subsection{Training budgets and evaluation}
\label{app:budgets-evaluation}

All models are trained on FineWeb-Edu~\citep{penedo2024fineweb}, using GPT-2
tokenisation and sequences of 1024 tokens, and validated on
C4~\citep{raffel2020t5}. The 229M experiments complete 46,000 updates with
512 sequences per update, or 24.117B tokens, the 1B experiments 20,000 updates
with 1024 sequences per update, or 20.972B tokens, and the 2B experiments
38,000 updates with 1024 sequences per update, or 39.846B tokens. At 1B and 2B
this is approximately 20 tokens per parameter, following the
compute-allocation heuristic of \citet{hoffmann2022chinchilla}, whereas the
229M schedule reaches approximately 105 tokens per parameter, well beyond this
allocation. The three sizes therefore
test the architecture
under different training budgets, following primarily the Chinchilla scaling law at 1B and 2B, and with a larger budget at 229M to explore the effect of a long training horizon on the loss gap. 

The common AdamW configuration~\citep{loshchilov2019adamw} uses a peak learning
rate of $3\times10^{-4}$, $(\beta_1,\beta_2)=(0.9,0.95)$, weight decay $0.1$,
$\epsilon=10^{-8}$, 150 warmup updates, and cosine decay to $0.1$ of the peak
rate. The MAPL-specific settings are
given in Appendix~\ref{app:baseline-adaptations}. All reported losses are
cross-entropies in nats/token. C4 validation loss averages a common final
window of six validation values spaced every 100 updates, from 45,500--46,000
at 229M, 19,500--20,000 at 1B, and 37,500--38,000 at 2B. FineWeb-Edu training
loss averages the final 500 updates of each run.
This averaging summarises the final part of each trajectory.
Each validation evaluation uses 20 batches of four length-1024 sequences per
replica. Training parameters use BF16 and gradient reduction uses FP32.

To establish whether lower language-modelling loss transfers beyond the
validation corpus, we measure the eval accuracy of the final models with the
Language Model Evaluation Harness~\citep{biderman2024evaluation}, without
in-context examples. The four tasks are
ARC-Easy and ARC-Challenge~\citep{clark2018arc}, PIQA~\citep{bisk2020piqa},
and HellaSwag~\citep{zellers2019hellaswag}. We use normalised accuracy and
report the unweighted mean across the four. Evaluation uses the native model
implementation, BF16 autocast, and the training tokeniser, with no conversion
of the SSN and SSN++ architectures. All examples in each benchmark split are
scored.

\subsection{Communication and computation}
\label{app:communication-computation}

The communication volume counts the compressed activations and their
gradients per token and stage boundary, including the scales of the integer
formats (Section~\ref{sec:wire-budget}, derived in
Appendix~\ref{bd:width-budget}), and Table~\ref{tab:multiscale-validation}
lists it for every model. It excludes token identifiers, framing overhead,
and MAPL projector synchronisation. Reconstruction in SSN, SSN++ and MAPL
depends on the token, so it assumes that receivers have the token
identifiers. At 2B, the SSN and the parameter-matched SSN use rank 51,
inherited from their width-to-rank ratio, and communicate 204 bytes against
200 for SSN++ at rank 50.

Training runs use eight data-parallel replicas of the whole model, so the
compressed activations cross every stage boundary within a GPU, which isolates
the architectural and numerical effects of narrow communication from network
behaviour. The accompanying throughput
measurements characterise the local computational cost of each architecture.
Equivalent training time is the number of updates multiplied by tokens per
update and divided by measured aggregate throughput. For 1B, throughput is the
median recorded during training on eight H100 GPUs. SSN++, for example,
processes 26,363 tokens per second per GPU against 31,662 for the
parameter-matched SSN, which gives 27.6 and 23.0 hours for the 20,000 updates.
For 229M and 2B, throughput is measured in separate short runs of the
optimised implementation on eight L40S and eight H100 GPUs, respectively,
with equal local batches within each size. Equivalent time excludes
interruptions, validation, and other job overheads, so the resulting curves
describe computational cost at the measured throughput.

\subsection{Training time under a 200\,Mb/s pipeline}
\label{app:pipeline-timing}

\begin{figure}[!htb]
\centering
\includegraphics[width=\linewidth]{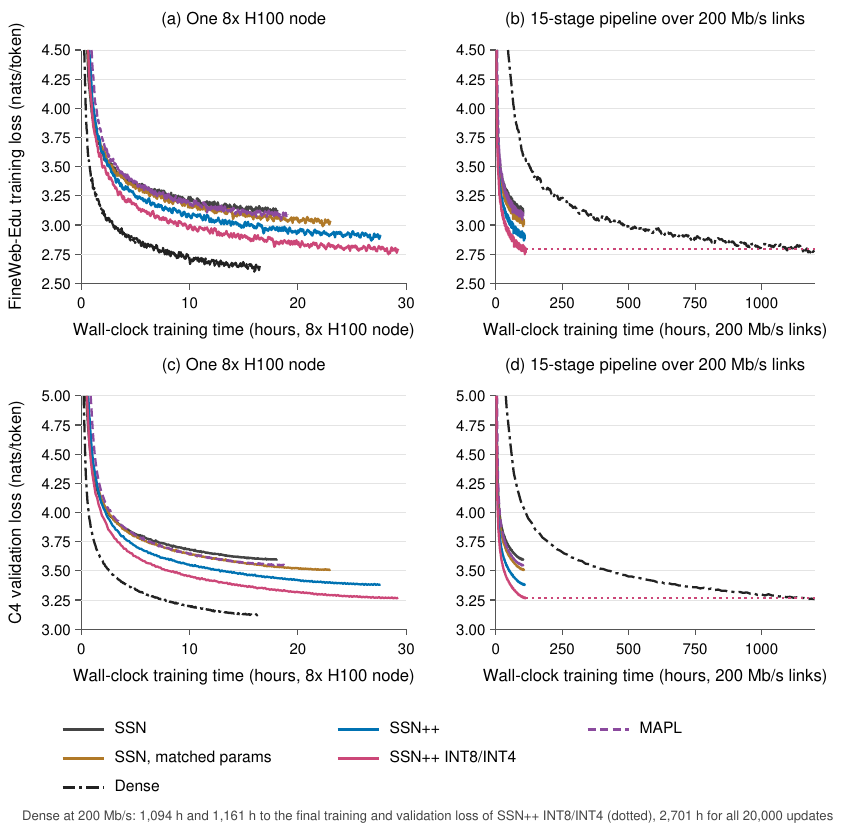}
\caption{FineWeb-Edu training loss, as a mean over the preceding 100 updates
(top), and C4 validation loss (bottom) against measured training time at 1B,
on one eight-H100 node (left) and as a 15-stage pipeline on two nodes over
200\,Mb/s links (right). The dotted lines extend the final losses of
SSN++ INT8/INT4, which the dense transformer reaches over the links after
1,094 and 1,161 hours. The loss axes are cut to show the final differences.}
\label{fig:pipeline-wallclock}
\end{figure}

\begin{figure}[!htb]
\centering
\includegraphics[width=\linewidth]{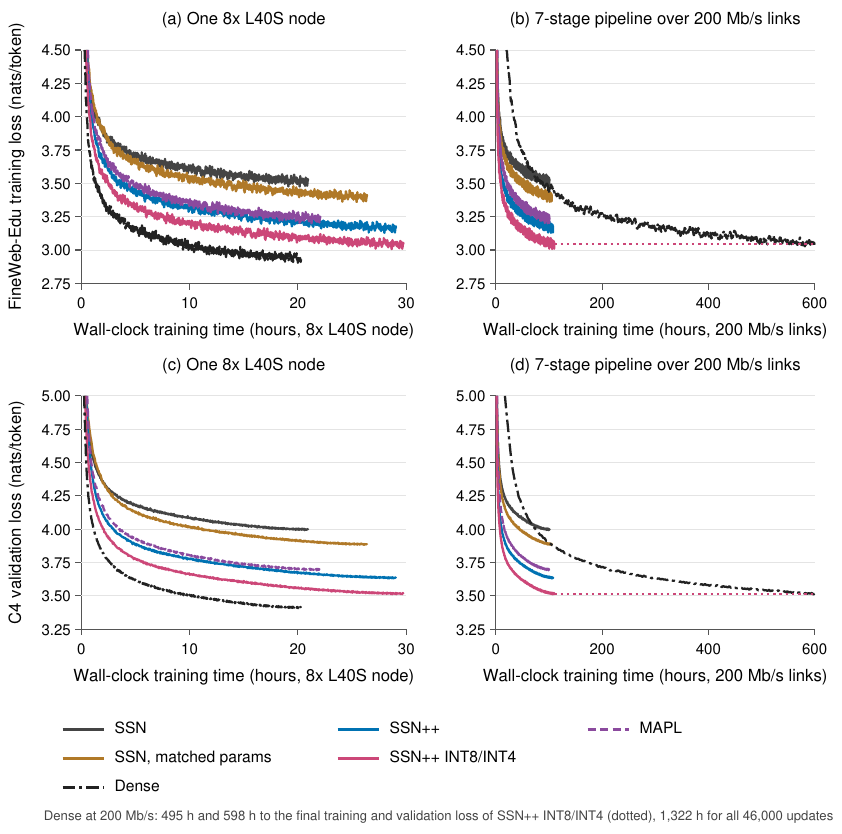}
\caption{FineWeb-Edu training loss, as a mean over the preceding 100 updates
(top), and C4 validation loss (bottom) against measured training time at
229M, on one eight-L40S node (left) and as a seven-stage pipeline over
200\,Mb/s links (right). The dotted lines extend the final losses of
SSN++ INT8/INT4, which the dense transformer reaches over the links after
495 and 598 hours. The loss axes are cut to show the final differences.}
\label{fig:pipeline-wallclock-medium}
\end{figure}

\begin{figure}[!htb]
\centering
\includegraphics[width=\linewidth]{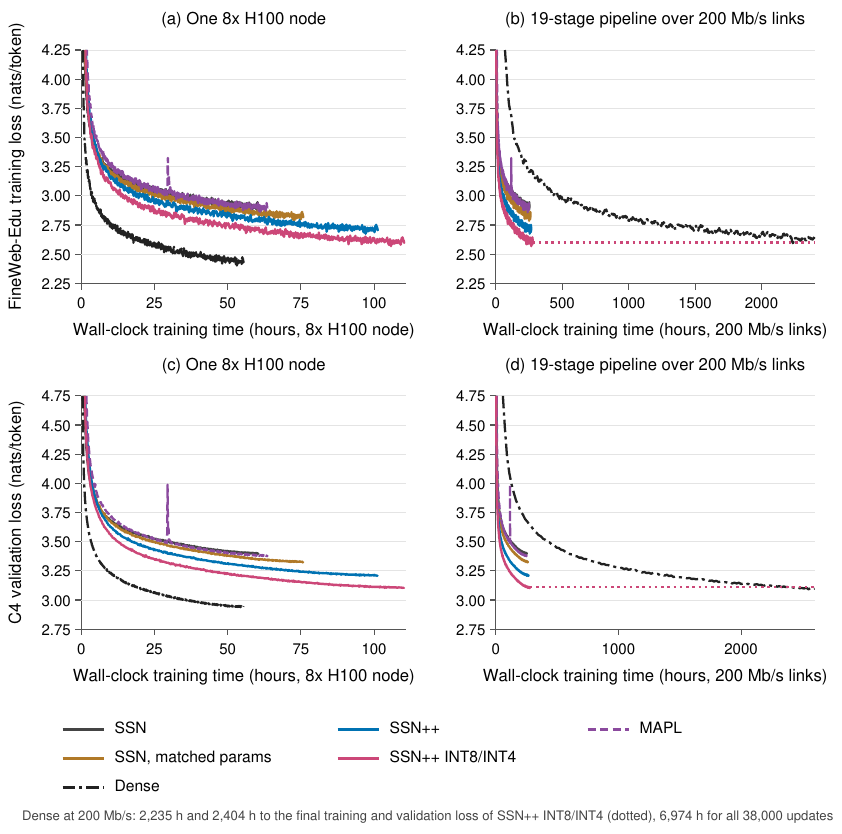}
\caption{FineWeb-Edu training loss, as a mean over the preceding 100 updates
(top), and C4 validation loss (bottom) against measured training time at 2B,
on one eight-H100 node (left) and as a 19-stage pipeline on three nodes over
200\,Mb/s links (right). The dotted lines extend the final losses of
SSN++ INT8/INT4, which the dense transformer reaches over the links after
2,235 and 2,404 hours. The loss axes are cut to show the final
differences.}
\label{fig:pipeline-wallclock-2b}
\end{figure}

Every model of the three comparisons was run as a pipeline-parallel job with
\texttt{torch.distributed.\allowbreak pipelining} and one stage per GPU, seven stages on
the seven L40S GPUs of one node at 229M, 15 stages on 15 H100 GPUs of two
nodes at 1B, and 19 stages on 19 H100 GPUs of three nodes at 2B. Each stage of a compressed model holds one transformer layer,
and its last stage also holds the dense final layer, so that every stage
boundary carries the rank-$k$ compressed activations and the pipeline cuts at
all six stage boundaries at 229M, all fourteen at 1B, and all eighteen at 2B.
The uncompressed
transformer runs with the same number of stages. The jobs use the 1F1B schedule with 32 microbatches per update,
each holding 16 sequences of 1,024 tokens at 229M and 32 at 1B and 2B, so that an
update processes the full training batch. Each stage boundary acts as a link
at 200\,Mb/s with 50\,ms latency.
Each rank's inbound link is a serial queue. Every activation and gradient
transfer pays its bytes at the link rate plus the latency, and the receiving
stage waits until the transfer would have arrived. Bytes are counted by the
communication-volume convention of Section~\ref{sec:wire-budget}, with $4d$ bytes
for the uncompressed residual stream, rather than by the tensors actually
moved, whose transfers within a node and between nodes are far faster than
the 200\,Mb/s links. The steady update time is
the median of the last three 10-update windows after warm-up over 44
updates (8 for the uncompressed model, whose update over the links takes
several minutes). Activation checkpointing is off at 229M, as in the one-node
runs, and recomputes every layer at 1B and 2B, where the activations of the
microbatches in flight would otherwise exceed the memory of a GPU.
Recomputation lengthens the compressed models' updates, while the update of
the uncompressed transformer is set by its link. Table~\ref{tab:pipeline-wallclock-full}
lists all three sizes. Figures~\ref{fig:pipeline-wallclock-medium},
\ref{fig:pipeline-wallclock}, and~\ref{fig:pipeline-wallclock-2b} place the
229M, 1B, and 2B training and validation losses on the measured time axes, on
one node and over the links. Over the links, the
uncompressed transformer needs 598, 1,161, and 2,404 hours at 229M, 1B,
and 2B to reach the final validation loss that SSN++ INT8/INT4 reaches in
110, 113, and 278 hours, although
at 229M it already matches the final loss of the matched SSN within the 105
hours that the matched SSN takes.

\begin{table}[!htb]
\caption{Measured training time as data-parallel replicas on one node and as
a pipeline on one node at 229M, two at 1B, and three at 2B, with every stage
boundary a 200\,Mb/s link with 50\,ms latency. Budgets are 46,000 updates at
229M, 20,000 at 1B, and 38,000 at 2B. Bytes are the forward-plus-backward communication
volume per token per stage boundary.}
\label{tab:pipeline-wallclock-full}
\centering
\small
\setlength{\tabcolsep}{4pt}
\begin{tabular}{llrrrrr}
\toprule
& & & \multicolumn{2}{c}{Seconds per update} & \multicolumn{2}{c}{Hours for the budget} \\
Size & Model & Bytes & One node & 200\,Mb/s & One node & 200\,Mb/s \\
\midrule
229M & Dense & 4096 & 1.59 & 103.4 & 20.3 & 1,321.6 \\
\denserule
229M & SSN & 80 & 1.64 & 7.9 & 20.9 & 100.9 \\
229M & SSN, matched params & 80 & 2.07 & 8.2 & 26.4 & 105.4 \\
229M & MAPL & 80 & 1.73 & 7.9 & 22.1 & 101.0 \\
\denserule
229M & SSN++ & 80 & 2.27 & 8.4 & 29.1 & 107.8 \\
229M & SSN++ INT8 & 84 & 2.30 & 8.6 & 29.4 & 109.4 \\
229M & SSN++ INT8/INT4 & 82 & 2.33 & 8.6 & 29.7 & 110.1 \\
\midrule
1B & Dense & 8192 & 2.97 & 486.1 & 16.5 & 2,700.6 \\
\denserule
1B & SSN & 160 & 3.26 & 18.6 & 18.1 & 103.2 \\
1B & SSN, matched params & 160 & 4.14 & 19.1 & 23.0 & 106.2 \\
1B & MAPL & 160 & 3.43 & 18.5 & 19.0 & 102.9 \\
\denserule
1B & SSN++ & 160 & 4.97 & 19.6 & 27.6 & 109.0 \\
1B & SSN++ INT8 & 164 & 5.15 & 20.0 & 28.6 & 111.0 \\
1B & SSN++ INT8/INT4 & 160 & 5.27 & 20.3 & 29.3 & 112.6 \\
\midrule
2B & Dense & 10240 & 5.25 & 660.6 & 55.4 & 6,973.5 \\
\denserule
2B & SSN & 204 & 5.73 & 24.0 & 60.5 & 253.1 \\
2B & SSN, matched params & 204 & 7.18 & 24.7 & 75.8 & 261.2 \\
2B & MAPL & 200 & 6.03 & 23.7 & 63.6 & 250.0 \\
\denserule
2B & SSN++ & 200 & 9.60 & 25.2 & 101.3 & 266.5 \\
2B & SSN++ INT8 & 204 & 10.10 & 25.8 & 106.6 & 272.6 \\
2B & SSN++ INT8/INT4 & 199 & 10.45 & 26.3 & 110.3 & 278.0 \\
\bottomrule
\end{tabular}
\end{table}

%% file: sections/evidence_appendix.tex
\section{Additional results}
\label{app:evidence}
\label{app:extended-results}

This appendix collects the results that the main text summarises.
Appendix~\ref{app:transfer-results} breaks the mean eval accuracy into its
four tasks and follows each task across training checkpoints,
Appendix~\ref{app:ablation-study} describes the separate 10,000-update 1B study
and compares communication precision and rank within it, and
Appendix~\ref{app:architecture-ablations} reports its sequence of
architectural additions.

\subsection{Eval accuracy by task}
\label{app:transfer-results}

Table~\ref{tab:per-task-evals} breaks the mean eval accuracy of
Table~\ref{tab:benchmarks} into its four tasks, each scored by normalised
accuracy on the full benchmark split (Appendix~\ref{app:budgets-evaluation}).
SSN++ improves on the parameter-matched SSN on ARC-Easy and HellaSwag at
229M and 1B, by 3.9 to 4.3 and 1.5 to 2.1 points, and with quantised
communication at higher rank the HellaSwag gain grows to 2.5 to 5.1 points.
ARC-Challenge and PIQA are noisier, with standard errors of about 1.3 and 1.1
points against 0.5 for HellaSwag, and the only case in which an SSN++ model
falls below the matched SSN, on ARC-Challenge at 1B, is smaller than one
standard error. At 2B, SSN++ improves on the matched SSN by 2.6 points on
ARC-Easy and 3.1 on HellaSwag, SSN++ INT8 by 2.8 and 6.5, and SSN++ INT8/INT4
by 4.8 and 7.5.

\begin{figure}[htbp]
\centering
\includegraphics[width=\linewidth]{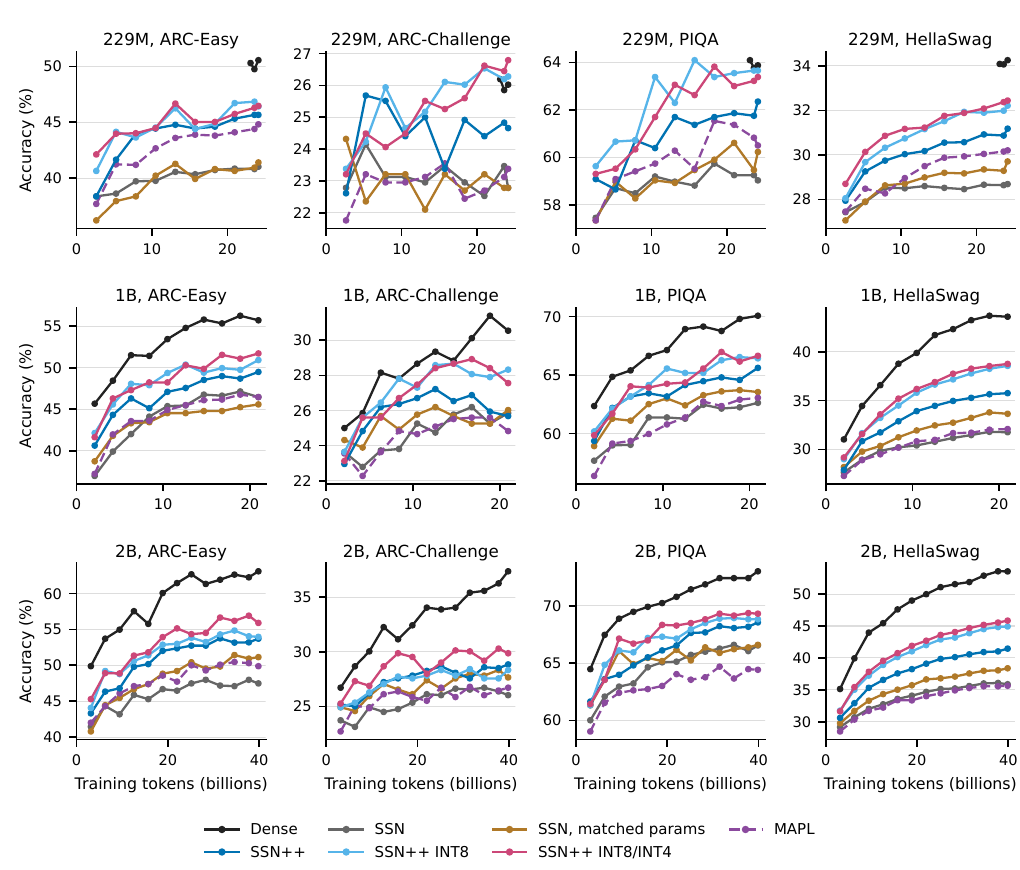}
\caption{Eval accuracy on each task across the evaluated checkpoints, at 229M
(every 5,000 updates and the final update), 1B (every 2,000 updates), and 2B
(every 3,000 updates and the final update). For the 229M dense transformer, we
provide only the last three checkpoints. Standard errors are
about 1.0 points on ARC-Easy, 1.3 on ARC-Challenge, 1.1 on PIQA, and 0.5 on
HellaSwag.}
\label{fig:eval-trajectories}
\end{figure}

Figure~\ref{fig:eval-trajectories} follows each task across the evaluated
checkpoints at the three sizes. At 229M and 1B, SSN++ INT8/INT4 scores above
every compressed baseline on ARC-Easy, PIQA and HellaSwag at every checkpoint,
and on ARC-Challenge at 17 of the 20; at 2B it does so on ARC-Easy,
ARC-Challenge and HellaSwag at every checkpoint and on PIQA at 12 of the 13.
The dense transformer stays ahead of
every compressed model on ARC-Easy, PIQA and HellaSwag throughout training at
1B, and of every compressed model on all four tasks at 2B.

\begin{table}[htbp]
\caption{Eval accuracy (\%) by task. The mean is the four-task average of
Table~\ref{tab:benchmarks}.}
\label{tab:per-task-evals}
\centering
\footnotesize
\setlength{\tabcolsep}{5pt}
\begin{tabular}{llrrrrr}
\toprule
Size & Model & ARC-Easy & ARC-Challenge & PIQA & HellaSwag & Mean \\
\midrule
229M & Dense & 50.55 & 26.02 & 63.87 & 34.26 & 43.68 \\
\denserule
 & SSN & 41.04 & 22.78 & 59.03 & 28.69 & 37.88 \\
 & SSN, matched params & 41.41 & 22.78 & 60.23 & 29.71 & 38.53 \\
 & MAPL & 44.82 & 23.38 & 60.50 & 30.20 & 39.73 \\
\denserule
 & SSN++ & 45.66 & 24.66 & 62.35 & 31.18 & 40.96 \\
 & SSN++ INT8 & 46.42 & 26.28 & \textbf{63.66} & 32.21 & 42.14 \\
 & SSN++ INT8/INT4 & \textbf{46.46} & \textbf{26.79} & 63.38 & \textbf{32.44} & \textbf{42.27} \\
\midrule
1B & Dense & 55.72 & 30.55 & 70.08 & 43.60 & 49.99 \\
\denserule
 & SSN & 46.46 & 25.85 & 62.62 & 31.76 & 41.67 \\
 & SSN, matched params & 45.58 & 26.02 & 63.55 & 33.65 & 42.20 \\
 & MAPL & 46.46 & 24.83 & 63.06 & 32.09 & 41.61 \\
\denserule
 & SSN++ & 49.49 & 25.68 & 65.61 & 35.76 & 44.14 \\
 & SSN++ INT8 & 50.93 & \textbf{28.33} & 66.43 & 38.56 & 46.06 \\
 & SSN++ INT8/INT4 & \textbf{51.73} & 27.56 & \textbf{66.65} & \textbf{38.76} & \textbf{46.17} \\
\midrule
2B & Dense & 63.09 & 37.37 & 73.01 & 53.55 & 56.76 \\
\denserule
 & SSN & 47.47 & 26.02 & 66.54 & 35.88 & 43.98 \\
 & SSN, matched params & 51.14 & 27.65 & 66.59 & 38.38 & 45.94 \\
 & MAPL & 49.87 & 26.71 & 64.42 & 35.64 & 44.16 \\
\denserule
 & SSN++ & 53.70 & 28.84 & 68.55 & 41.46 & 48.14 \\
 & SSN++ INT8 & 53.96 & 28.33 & 68.82 & 44.92 & 49.01 \\
 & SSN++ INT8/INT4 & \textbf{55.89} & \textbf{29.86} & \textbf{69.31} & \textbf{45.84} & \textbf{50.23} \\
\bottomrule
\end{tabular}
\end{table}

\FloatBarrier
\subsection{1B ablation study}
\label{app:ablation-study}
\label{app:ablation-aggregation}

The ablations, the fixed-rank controls of communication precision, and the
training dynamics of Appendix~\ref{app:fresh-measurements} come from a
separate set of 1B models trained for 10,000 updates, or 10.49B tokens, with
the 1B configuration of Appendix~\ref{app:setup-models} and the training
setup of Appendix~\ref{app:budgets-evaluation}. Every model in the study completes
this schedule, so all share a common endpoint. Losses average the six C4
validation evaluations at updates 9500 to 10,000 and the 51 logged training
losses at updates $9500,9510,\ldots,10000$, without smoothing, minimum
selection, or interpolation across runs, and the validation loss at update
10,000 differs from this mean by at most 0.006 nats.
Table~\ref{tab:tail1-main} compares communication precision at the fixed
rank $k=40$ with the higher ranks that the same bytes allow.

\begin{table}[!htb]
\caption{Cross-entropy loss (nats/token) in the 10,000-update 1B study on
FineWeb-Edu training data and C4 validation data, averaged over updates 9500
to 10,000. F/B gives the communication precision of the activations and of
their gradients, and bytes are per token and stage boundary. The last column
is the difference in C4 loss from the SSN, computed from the unrounded
losses.}
\label{tab:tail1-main}
\centering
\small
\setlength{\tabcolsep}{5pt}
\begin{tabular}{lrrrrrr}
\toprule
Model & $k$ & Bits F/B & Bytes F+B & FineWeb & C4 & \shortstack{$\Delta$ C4 vs SSN\\(nats)} \\
\midrule
SSN & 40 & 16/16 & 160 & 3.2238 & 3.6941 & --- \\
SSN, matched params & 40 & 16/16 & 160 & 3.1426 & 3.6215 & $-0.0726$ \\
\denserule
SSN++ & 40 & 16/16 & 160 & 3.0255 & 3.4993 & $-0.1948$ \\
SSN++ INT8 & 40 & 8/8 & 84 & 3.0274 & 3.5016 & $-0.1926$ \\
SSN++ INT8/INT4 & 40 & 8/4 & 64 & 3.0325 & 3.5056 & $-0.1885$ \\
SSN++ INT8 & 80 & 8/8 & 164 & 2.9373 & 3.4116 & $-0.2825$ \\
SSN++ INT8/INT4 & 104 & 8/4 & 160 & \textbf{2.9102} & \textbf{3.3843} & $\mathbf{-0.3098}$ \\
\bottomrule
\end{tabular}
\end{table}

\FloatBarrier
\subsection{Architectural ablations}
\label{app:architecture-ablations}

Table~\ref{tab:architecture-ablations} adds the components of SSN++ to the
SSN in stages within the 10,000-update study, keeping rank $k=40$ and BF16
communication, so that every row communicates 160 bytes per token and stage
boundary.

\begin{table}[htbp]
\caption{Cumulative architectural additions in the 10,000-update 1B study,
each row keeping the preceding additions. C4 loss averages the evaluations at
updates 9500 to 10,000, and the last column is the change from the previous
row, computed from the unrounded losses.}
\label{tab:architecture-ablations}
\centering
\small
\setlength{\tabcolsep}{4pt}
\begin{tabularx}{\linewidth}{Xrrr}
\toprule
Architectural addition & Params (M) & Loss & \shortstack{$\Delta$ vs previous\\(nats)} \\
\midrule
SSN & 800.684 & 3.6941 & --- \\
Layer and sublayer subspaces, grouped attention & 800.684 & 3.6566 & $-0.0376$ \\
Grouped MLP outputs and aggregation gates, $\delta=1$ & 800.686 & 3.6017 & $-0.0549$ \\
Temporal decoder, attention and MLP decoders & 801.291 & 3.5799 & $-0.0218$ \\
Embedding reparametrisation and SwiGLU values & 1077.801 & 3.4976 & $-0.0822$ \\
Value-input RMS normalisation & 1077.801 & 3.4993 & $+0.0016$ \\
\bottomrule
\end{tabularx}
\end{table}

\paragraph{Interpretation of the additions.}
The first comparison jointly relaxes the shared-subspace constraint across
layers and across the attention and MLP sublayers and adds grouped attention,
so it does not isolate those choices. Adding eight MLP groups and aggregation gates for both
sublayers with amplitude $\delta=1$ jointly reduces loss by $0.0549$ nats,
and Table~\ref{tab:all-compressed-ladder} adds these components one at a
time.
The temporal decoder and the attention and MLP decoders reduce it by a
further $0.0218$ nats. Those decoders include terms in the current compressed
activation as well as lagged terms. Retrained with all three restricted
to the current activation, they gain nothing (Table~\ref{tab:decoder-history}),
so the decoder gain comes entirely from the lagged terms, that is, from the
history of transmitted activations. The next addition combines embedding
reparametrisation with width-5688 SwiGLU value networks and lowers the loss
by $0.0822$ nats while adding 276,509,864 parameters. This comparison does
not separate the two, and the parameter-matched SSN of
Table~\ref{tab:tail1-main} controls for the added value capacity when the
complete SSN++ is evaluated.

\paragraph{Value-input normalisation.}
Normalising the input of the value network adds no parameters and mainly
speeds up early training. C4 loss is lower by $0.051$, $0.025$, and $0.005$
nats at updates 500, 1000, and 2000, and by $0.034$ and $0.033$ nats on
average over the 11 validation evaluations and the 101 logged training losses
through update 1000, although the unnormalised model is ahead at update 200.
The final-window means differ by only $0.0016$ nats.

\paragraph{Parameter accounting.}
Starting from 800,684,032 trainable parameters, the aggregation gates add
$14\cdot2\cdot(8^2+8)=2016$, and the temporal decoder with the attention and
MLP decoders adds $3\cdot14\cdot9\cdot40^2=604{,}800$. Embedding
reparametrisation removes $50{,}257(2048-40)=100{,}916{,}056$ parameters, and
SwiGLU values add $15[5688(2\cdot2048+512)-2048\cdot512]=377{,}425{,}920$.
The fixed orthonormal bases are not trainable and are excluded from these
counts.

\paragraph{Decoders on the current activation only.}
To isolate the use of history, we retrained the configuration of the
fourth row of Table~\ref{tab:architecture-ablations} with all three decoders
restricted to the current compressed activation, lag 0, and the recipe
otherwise unchanged. The decoders then gain nothing over no decoders
(Table~\ref{tab:decoder-history}), although the lag-0 model is within $0.07\%$
of the parameters of the model with eight lags.

\begin{table}[htbp]
\caption{Decoders on the current activation only, in the 10,000-update 1B study
with the configuration of Table~\ref{tab:architecture-ablations}. C4 loss
averages the evaluations at updates 9500 to 10,000, and the last column is the
change from the model without decoders, computed from the unrounded losses.}
\label{tab:decoder-history}
\centering
\small
\setlength{\tabcolsep}{4pt}
\begin{tabularx}{\linewidth}{Xrrr}
\toprule
Decoders & Params (M) & Loss & \shortstack{$\Delta$ vs no decoders\\(nats)} \\
\midrule
None (third row of Table~\ref{tab:architecture-ablations}) & 800.686 & 3.6017 & --- \\
Current activation only, lag 0 & 800.753 & 3.6017 & $+0.00003$ \\
Current activation and 8 lags (fourth row) & 801.291 & 3.5799 & $-0.0218$ \\
\bottomrule
\end{tabularx}
\end{table}

\paragraph{Components one at a time.}
Table~\ref{tab:architecture-ablations} adds the aggregation gates with the
MLP groups and the three decoders together. Runs from an earlier, stricter
setting of the same study, which also compresses the last block, add these
components one at a time with the recipe otherwise unchanged
(Table~\ref{tab:all-compressed-ladder}). Each component lowers the loss on its
own.

\begin{table}[htbp]
\caption{Components added one at a time in the 10,000-update 1B study with all
16 blocks compressed, each row keeping the preceding additions. Rank 40, BF16
communication and 160 bytes per token and stage boundary. C4 loss averages the
evaluations at updates 9500 to 10,000, and the last column is the change from
the previous row, computed from the unrounded losses.}
\label{tab:all-compressed-ladder}
\centering
\small
\setlength{\tabcolsep}{4pt}
\begin{tabularx}{\linewidth}{Xrr}
\toprule
Addition, all 16 blocks compressed & Loss & \shortstack{$\Delta$ vs previous\\(nats)} \\
\midrule
Layer and sublayer subspaces, grouped attention & 3.8951 & --- \\
Aggregation gates for the attention groups, $\delta=0.5$ & 3.8863 & $-0.0087$ \\
Grouped MLP outputs, with gates for their groups & 3.8153 & $-0.0710$ \\
Gate amplitude $\delta=0.5\to1$ & 3.7918 & $-0.0235$ \\
Temporal decoder & 3.7652 & $-0.0266$ \\
Attention and MLP decoders & 3.7494 & $-0.0158$ \\
\bottomrule
\end{tabularx}
\end{table}

\subsection{\texorpdfstring{A quantised SSN at higher rank}{A quantised SSN at higher rank}}
\label{app:quantised-ssn}

SSN++ INT8/INT4 spends the bytes that quantisation saves on rank.
Table~\ref{tab:quantised-ssn} gives the parameter-matched SSN the same
communication, INT8 activations and stochastically rounded INT4 gradients at
$k=104$, trained at 1B for the 20,000 updates of
Table~\ref{tab:multiscale-validation} with the same recipe.
Section~\ref{sec:quantisation-results} compares it with SSN++.

\begin{table}[htbp]
\caption{The parameter-matched SSN with the INT8/INT4 communication of
SSN++ INT8/INT4, against the 1B models of Table~\ref{tab:multiscale-validation},
after 20,000 updates. Losses are those of
Table~\ref{tab:multiscale-validation}. F/B gives the communication precision of
the activations and of their gradients, bytes are per token and stage
boundary, and parameters are trainable parameters in millions, as in
Table~\ref{tab:current-parameter-ledger}.}
\label{tab:quantised-ssn}
\centering
\small
\setlength{\tabcolsep}{5pt}
\begin{tabular}{lrrrrrr}
\toprule
Model (1B) & $k$ & Bits F/B & Bytes F+B & Params (M) & FineWeb & C4 \\
\midrule
SSN, matched params & 40 & 16/16 & 160 & 1077.19 & 3.0321 & 3.5102 \\
SSN, matched params, INT8/INT4 & 104 & 8/4 & 160 & 1089.26 & 2.8802 & 3.3578 \\
\denserule
SSN++ & 40 & 16/16 & 160 & 1077.80 & 2.9089 & 3.3824 \\
SSN++ INT8/INT4 & 104 & 8/4 & 160 & 1093.35 & \textbf{2.7915} & \textbf{3.2677} \\
\bottomrule
\end{tabular}
\end{table}

%% file: sections/superposition_appendix.tex
\section{Geometry and interpretation of superposition measurements}
\label{app:superposition}
\label{sp:appendix}

The normalised columns of an output projection form a dictionary of output
directions, and its geometry shows how the learned contributions of a layer
share the space they write into. The overlaps of these directions can be
measured without identifying them as semantic
features~\citep{elhage2022superposition}, and covariance rank likewise
describes how activity energy spreads rather than how many concepts are
represented. Covariance alone also misses sparsity, since a standard Gaussian
vector and a coordinate vector chosen uniformly at random, with a random sign
and scaled by $\sqrt{k}$, both have covariance $I_k$. The measurements
therefore characterise how tightly the directions pack, how many features are
active at once, and how the activations are distributed. The first two
paragraphs below compare directions across the local, ambient, and aggregated
spaces and connect packing to the approximation objective of
Appendix~\ref{lin:section} through signed moments. The next two separate
average from maximal overlap with the Welch bound and define the two
superposition measures of Section~\ref{sec:preliminaries}, with a random-sign
model that makes their combined interference an exact decoding error.
Appendix~\ref{app:fresh-measurements} applies these statistics through
training.

\paragraph{Local, ambient, and aggregated directions.}
Let $f_{gi}\in\mathbb R^k$ be a unit direction in group $g$'s local
dictionary, with ambient orthonormal basis $U_g\in\mathbb R^{d\times k}$.  Its
ambient direction is $U_gf_{gi}$, while its ungated direction in the
aggregated compressed activation is $R_gf_{gi}$, where
$R_g=T_g^\top\in O(k)$ under the convention that orthogonal transforms act on
row vectors. The local dictionaries, their ambient union, and their
aggregated dictionary in the space of compressed activations therefore define
three distinct objects.  Across groups,
\begin{equation}
 \langle U_gf_{gi},U_hf_{hj}\rangle
   =f_{gi}^\top U_g^\top U_h f_{hj},\qquad
 \langle R_gf_{gi},R_hf_{hj}\rangle
   =f_{gi}^\top R_g^\top R_h f_{hj}.
 \label{sp:eq:groupgram}
\end{equation}
Cross-group comparisons depend on the common space in which the directions
are expressed, since independently chosen local bases assign different
meanings to the same coordinates.
A common orthogonal change $F\mapsto QF$, $z\mapsto Qz$ preserves the Gram
matrices of the directions, norms, covariance spectra, and covariance overlap
when both arguments are transformed.  Indeed, $(QF)^\top QF=F^\top F$ and
transformed covariances are $QCQ^\top$. Trace cyclicity proves the remaining
claims. Independent orthogonal transforms of different groups need not
preserve cross-group overlaps.

\paragraph{Signed moments connect packing to approximation.}
Let $z=Fa$, with unit columns $f_i$ of $F\in\mathbb R^{k\times N}$.
The signed coefficients $a_i$ include activation magnitudes, the column norms
of the output projection and, when appropriate, scalar normalisation factors.
\begin{proposition}[Full and diagonal moments]
\label{sp:prop:moments}
For fixed $F$ and square-integrable $a$, put $M_a=\mathbb E[aa^\top]$ and
$C_a=\operatorname{Cov}(a)$.  Then
\begin{equation}
 M_z=FM_aF^\top,\qquad C_z=FC_aF^\top,\qquad
 M_z=C_z+(F\mathbb E a)(F\mathbb E a)^\top.
 \label{sp:eq:moments}
\end{equation}
The diagonal proxy $\sum_i\mathbb E[a_i^2]f_if_i^\top$ omits
$\sum_{i\ne j}\mathbb E[a_i a_j]f_if_j^\top$.
\end{proposition}
\begin{proof}
Expand $(Fa)(Fa)^\top$ and take expectations.  Applying the same argument
to $a-\mathbb E a$ proves the covariance identity; splitting $M_a$ into
its diagonal and off-diagonal entries proves the final statement.
\end{proof}
Thus the exact spectral-tail objective in Theorem~\ref{lin:covariance}
uses full, uncentred target moments. A normalised weighted sum of the outer
products of the directions, which keeps only diagonal terms, instead
summarises marginal contributions while omitting their signed interactions.
For the operators $S_b=\sum_i p_{bi}f_{bi}f_{bi}^\top$ of the attention and
MLP sublayers, expressed in a common basis, the normalised overlap is
$\operatorname{tr}(S_A S_M)/\sqrt{\operatorname{tr}(S_A^2)
\operatorname{tr}(S_M^2)}$. This compares marginal weighted directions,
not the signed cross-covariance between the activations of the two sublayers.

\paragraph{Tightness, coherence, and signed interference.}
For unit directions let $\rho_{ij}=f_i^\top f_j$ and
$\mu=\max_{i\ne j}|\rho_{ij}|$.  Their distinction is explicit in the
Welch bound~\citep{welch1974bounds}.
\begin{proposition}[Average and maximum coherence]
\label{sp:prop:welch}
If $N>k$, then
\begin{equation}
 \mu^2\ \ge\ \frac{\sum_{i\ne j}\rho_{ij}^2}{N(N-1)}
 \ \ge\ \frac{N-k}{k(N-1)}.
 \label{sp:eq:welch}
\end{equation}
Equality in the second inequality holds exactly when $FF^\top=(N/k)I_k$.
Equality throughout additionally requires equal absolute off-diagonal inner
products.
\end{proposition}
\begin{proof}
For $S=FF^\top$, $\operatorname{tr}S=N$ and
$\sum_{ij}\rho_{ij}^2=\operatorname{tr}(S^2)\ge N^2/k$ by
Cauchy--Schwarz on its $k$ eigenvalues.  Equality requires all eigenvalues
to equal $N/k$.  Subtract the $N$ diagonal terms and divide by $N(N-1)$.
The maximum is at least the average, with equality exactly when all terms
in that average coincide.
\end{proof}
A tight dictionary need not be equiangular, as repeating each vector of an
orthonormal basis twice gives a tight dictionary with $\mu=1$.  Low average squared
overlap therefore does not exclude highly overlapping pairs.  Moreover,
\begin{equation}
 \|Fa\|_2^2=\sum_i a_i^2+2\sum_{i<j}a_i a_j\rho_{ij}.
 \label{sp:eq:signed}
\end{equation}
Squared-overlap metrics discard these signs and correlations. The same
per-direction energies can produce either constructive or destructive
interaction.

\paragraph{Active features per dimension and the Welch ratio.}
Write the MLP output projection as $W=UB$ with $B\in\mathbb R^{k\times p}$, so
that hidden unit $i$ writes along the unit direction $f_i=b_i/\|b_i\|_2$ of its
column $b_i$, and let $h_{i,t}$ be its activation at token $t$. The energy
shares $p_{i,t}=h_{i,t}^2\|b_i\|_2^2/\sum_jh_{j,t}^2\|b_j\|_2^2$ give the
number of active features per dimension, and the $N$ directions of the nonzero
columns give the Welch ratio,
\begin{equation}
 \bar s=\frac1k\,\mathbb E_t\Bigl[\Bigl(\sum_ip_{i,t}^2\Bigr)^{-1}\Bigr],
 \qquad
 W=\frac{1}{N(N-1)}\sum_{i\ne j}\rho_{ij}^2\Big/\frac{N-k}{k(N-1)},
 \label{sp:eq:measures}
\end{equation}
where the expectation runs over the tokens with a nonzero output. By
Proposition~\ref{sp:prop:welch}, $W\ge1$, with equality exactly for a tight
dictionary. The two measures matter together because interference depends on
both. For a nonzero token with energy shares $p_i$, the statistic
$I(p,F)=\sum_{i\ne j}p_ip_j\rho_{ij}^2$ weights the squared overlap of every
pair of directions by how strongly the pair is active at once, and the
following reference model makes it an exact decoding error.
\begin{proposition}[Random-sign reference model]
\label{sp:prop:matchedfilter}
Fix $F$ and $p_i\ge0$ with $\sum_i p_i=1$.  Set
$a_i=\epsilon_i\sqrt{p_i}$ with independent equiprobable signs, and use
the hypothetical matched-filter decoder $\widehat a=F^\top Fa$.  Then
\begin{equation}
 \mathbb E_\epsilon\sum_i p_i(\widehat a_i-a_i)^2=I(p,F).
 \label{sp:eq:matchedfilter}
\end{equation}
If the unit directions are also independent isotropic draws, independently of
$p$, then $\mathbb E_F I(p,F)=(1-\sum_i p_i^2)/k$.
\end{proposition}
\begin{proof}
Unit diagonal entries give
$\widehat a_i-a_i=\sum_{j\ne i}\rho_{ij}\epsilon_j\sqrt{p_j}$.
Independence and zero sign means eliminate cross terms after squaring.
Multiplying by $p_i$ and summing proves Eq.~\eqref{sp:eq:matchedfilter}.
For independent isotropic unit directions,
$\mathbb E[\rho_{ij}^2]=\operatorname{tr}((I_k/k)^2)=1/k$;
sum $p_ip_j$ over $i\ne j$ to obtain the reference value.
\end{proof}
Interference therefore grows with the overlap of the directions and, for
random directions, with the number of active features $1/\sum_ip_i^2$, while
it falls as $1/k$ with the dimension. The model assumes independent signs and
a matched-filter decoder, so it interprets the statistic rather than
predicting the loss of the trained network.

%% file: sections/design_analysis_appendix.tex
\section{Representation analysis underlying the architectural choices}
\label{app:design-analysis}

The architectural development was informed by measurements of the
representations produced by trained networks. The measurements examine
which computations have sufficiently distinct structure to benefit from
their own subspaces and which local features remain restricted after those
subspaces have been introduced. Appendix~\ref{app:superposition-hierarchy}
compares superposition under a shared subspace, one subspace per layer, and
separate attention and MLP subspaces in each layer, which motivates the
separate attention and MLP subspaces of Section~\ref{sec:frame-hierarchy}.
Appendix~\ref{app:head-groups} clusters attention heads by the affinities of
their outputs and recovers the GQA groups used in
Section~\ref{sec:grouped-frames}. Appendix~\ref{app:value-spectra} measures
the value spectra behind the nonlinear values of
Section~\ref{sec:nonlinear-values}, and Appendix~\ref{app:dyn-values}
compares their attention sinks with those of a dense transformer. These
measurements concern development models that precede the final comparisons,
whereas Appendix~\ref{app:fresh-measurements} follows the completed
architecture through training.

\subsection{Superposition across the subspace hierarchy}
\label{app:superposition-hierarchy}

Before grouping heads, we measured how the subspace structure itself shapes
superposition. Three 1B development models with $k=40$ were trained with a
common recipe to 10,000 updates and differ only in their subspaces. They use
a shared subspace, one subspace per layer, or separate attention and MLP
subspaces in each layer. The model with separate attention and MLP subspaces
has none of the other SSN++ components, such as the grouped output
projections, the aggregation gates, the temporal decoder, or the nonlinear
values, so the comparison isolates the subspaces. The final checkpoints of
the three models were evaluated on a frozen measurement corpus, and all values
are means over the compressed layers. The number of active features per
dimension and the Welch ratio of the MLP output are those of
Eq.~\eqref{sp:eq:measures}. A number of active features per dimension above
one means more active features than the compressed activation has dimensions,
and a lower Welch ratio means less interference, with one the tightest
possible packing. The single-direction ablation
removes, at every stage boundary, the direction that the attention and MLP
outputs share most strongly, and reports the loss increase in excess of
removing a random direction. The utilisation of the compressed activation is
the participation ratio of its covariance divided by $k$, and the
activation--gradient alignment compares the covariances of the compressed
activation and of its gradient.

\begin{table}[!htb]
\caption{Superposition in three 1B development models that differ only in
their subspaces, as means over the compressed layers. The columns correspond
to a shared subspace, one subspace per layer, and separate attention and MLP
subspaces in each layer. The per-sublayer model has none of the other SSN++
components.}
\label{tab:superposition-hierarchy}
\centering
\small
\begin{tabular}{lrrr}
\toprule
 & Shared & Per layer & Per sublayer \\
\midrule
Active features per dimension & 1.44 & 1.52 & 1.52 \\
Welch ratio of the MLP output & 1.33 & 1.25 & 1.13 \\
Output-direction pairs with $|\cos|>0.25$ (\%) & 45.7 & 39.0 & 31.9 \\
Excess loss from removing one direction (nats) & 4.36 & 3.93 & 0.55 \\
Utilisation $r_{\rm PR}/k$ of the compressed activation & 0.68 & 0.67 & 0.76 \\
Activation--gradient alignment & 0.83 & 0.83 & 0.87 \\
Loss on the measurement corpus (nats) & 3.539 & 3.549 & 3.422 \\
\bottomrule
\end{tabular}
\end{table}

\begin{figure}[!htb]
\centering
\includegraphics[width=0.62\linewidth]{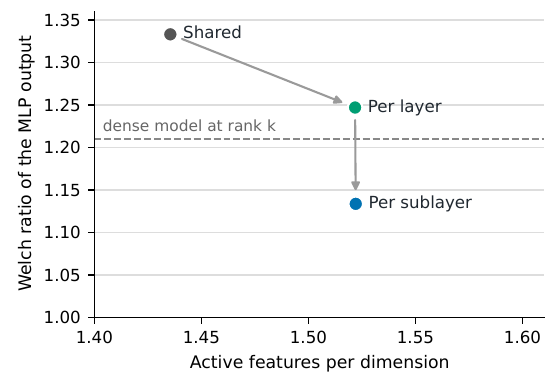}
\caption{Superposition with shared, per-layer, and per-sublayer subspaces for
the models of Table~\ref{tab:superposition-hierarchy}. Each point plots how
many features the compressed activation carries at once against how tightly
the MLP output packs them, where a lower Welch ratio means less interference,
and the arrows follow the order in which the subspaces are separated. The
dashed line is the dense model's MLP output projected to the same rank.}
\label{fig:superposition-hierarchy}
\end{figure}

Giving each layer its own subspace lets the compressed activation superpose
more features with less interference (Figure~\ref{fig:superposition-hierarchy}).
With one subspace per layer, the model carries 1.52 active features per
dimension against 1.44 with a shared subspace, packs them with a Welch ratio
of 1.25 against 1.33, and has 39.0\% rather than 45.7\% of its
output-direction pairs overlapping by more than 0.25 in absolute cosine. This
better superposition alone leaves the use of the compressed activation and
the loss unchanged. The utilisation and alignment of the model with one
subspace per layer match those of the model with a shared subspace, its loss
on the measurement corpus is within 0.01 nats of that model's, and both route
so much of the compressed activation through one direction that removing it
costs about four nats more than removing a random one. Separate attention and
MLP subspaces in each layer go further with the same number of active
features per dimension. The Welch ratio falls to 1.13, below the 1.21 of the
dense model's MLP output projected to the same rank, the utilisation and
alignment rise, the critical direction disappears, and the loss falls by 0.13
nats. The freedom that improves superposition across depth therefore pays off
in loss once it reaches the computations inside each layer, which motivates
the separate attention and MLP subspaces of SSN++.

\subsection{Attention groups and the structure of head outputs}
\label{app:head-groups}

For query head $h$, let $z_{h,t}$ denote its contribution to the compressed
attention output at token $t$. Two heads can be related geometrically, through
the directions they use, or statistically, through the tokens on which they
are active. We measure these relationships using the geometric and co-activation
affinities
\[
 A^{\mathrm{geo}}_{hh'}=
 \frac{\operatorname{tr}(C_hC_{h'})}
 {\sqrt{\operatorname{tr}(C_h^2)\operatorname{tr}(C_{h'}^2)}},
 \qquad
 A^{\mathrm{co}}_{hh'}=
 \operatorname{corr}_t\!\left(\|z_{h,t}\|^2,\|z_{h',t}\|^2\right),
 \qquad C_h=\operatorname{Cov}_t(z_{h,t}).
\]
The head outputs are compared in common coordinates. Both statistics are
invariant to a common orthogonal change of coordinates, and the orthogonal
transforms of the groups must therefore be applied before comparing heads
with different subspaces.

The grouping study evaluates $G\in\{2,4,8,12,16\}$ for nine architectural
variants with 32 query heads. Symmetrised affinities, with negative entries
clipped to zero and diagonal entries removed, define a normalised graph
Laplacian. Spectral clustering~\citep{ng2001spectral} uses its $G$ smallest-eigenvalue eigenvectors,
row normalisation, and seeded $k$-means with 20 restarts. A consensus
partition is obtained by clustering the pairwise co-membership matrix across
layer and architecture partitions. Its agreement is the mean adjusted Rand
index (ARI) with those partitions. The two stability measures average
pairwise ARIs across layers within each architecture, and across
architectures at each common layer, respectively.

\begin{figure}[!htb]
 \centering
 \includegraphics[width=\linewidth]{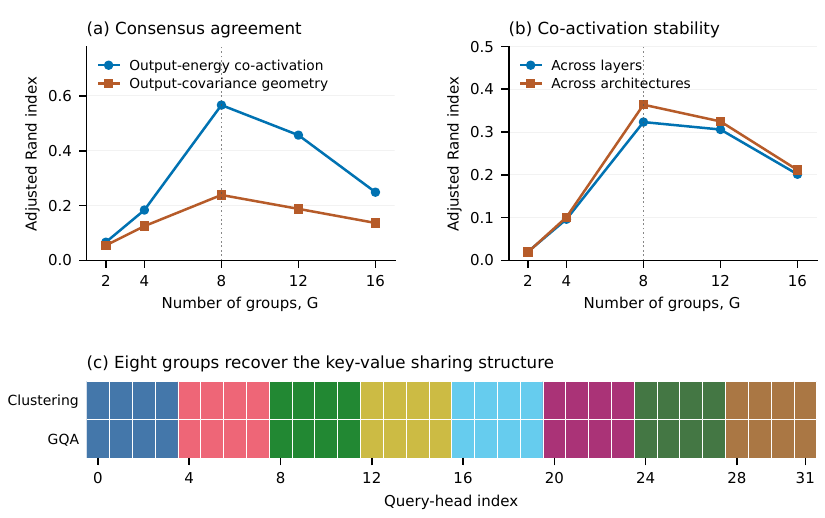}
 \caption{Head-output affinities recover the GQA groups. Panels (a,b) report
 partition agreement and stability, measured by adjusted Rand index, as a
 function of the number of clusters, and both peak at eight. Panel (c)
 compares the consensus eight-group partition (top) with the GQA key--value
 assignment (bottom), one cell per query head. Cluster labels are arbitrary,
 so the colours are matched between the rows and only which heads share a
 colour carries information, since a cluster with the right size but the
 wrong members would show its colour in separate segments of the row. The
 rows coincide for all 32 heads, so each recovered cluster is exactly one GQA
 group. The indices in (a,b) below one quantify how far individual layers and
 architecture variants deviate from this consensus. These measurements
 identify representation structure rather than the training-loss optimum
 over group counts.}
 \label{fig:head-group-selection}
\end{figure}

Figure~\ref{fig:head-group-selection} summarises the grouping measurements. For the co-activation affinity, the consensus ARIs at
$G=2,4,8,12,16$ are $0.066$, $0.184$, $0.566$, $0.457$, and $0.249$.
Eight groups achieve the strongest agreement, with layer and architecture
stability of $0.323$ and $0.364$. The resulting partition is exactly the
eight contiguous groups of four query heads that share keys and values.
The geometric affinity recovers the same eight-group partition, although
its agreement with individual partitions is weaker. This correspondence
motivates giving each GQA group its own attention subspace. It does not necessarily
establish, however, that eight groups minimise training loss, since the study measures
representation structure rather than retraining every candidate grouping.

An analogous study of MLP features provides a useful contrast. It does not
recover a stable discrete group count, with agreement between corresponding
feature partitions across trained variants remaining approximately
$0.00$--$0.03$. We therefore use eight equal MLP groups as an architectural
choice rather than as an identified set of feature classes. Moreover,
per-token and corpus-aggregate effective group counts are similar in the
ungated networks. The motivation for gated aggregation is to learn how
simultaneously active group contributions are combined, not to reproduce a
pre-existing sparse routing pattern. Grouping preserves local width, while a
gate makes the combination into the narrow compressed activation depend on
its content.

\subsection{Nonlinear values and activation spectra}
\label{app:value-spectra}

\begin{figure}[!htb]
 \centering
 \includegraphics[width=\linewidth]{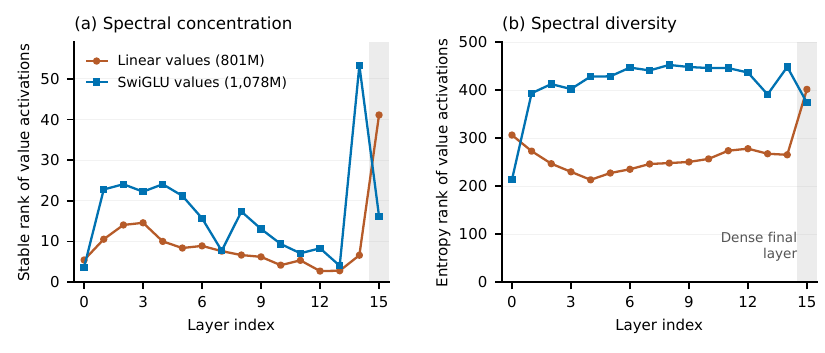}
 \caption{Nonlinear value features broaden the local activation spectrum.
 Stable rank and singular-value entropy rank are measured on the same
 eight sequences of 1,024 C4 tokens, and the shaded region marks the dense
 final layer. Lines show per-layer measurements for the 801M linear and
 1,078M nonlinear variants, and the nonlinear model in this diagnostic
 precedes the addition of value-input normalisation. Parameter count and
 embedding parameterisation also change in this comparison, so the spectra
 establish a difference in the learned value representations rather than
 isolating the effect of nonlinearity on prediction loss.
 The text below gives the definitions.}
 \label{fig:value-rank-motivation}
\end{figure}

The value comparison evaluates two trained configurations on the same
$8\times1024$ C4 tokens after 10,000 updates. The nonlinear configuration
precedes the addition of value-input normalisation. At each layer, the matrix
$V\in\mathbb{R}^{8192\times512}$ contains the uncentred value activations
before replication across query heads. We distinguish the stable rank
from the singular-value entropy rank, defined respectively as
\[
 \operatorname{sr}(V)=\frac{\sum_i\sigma_i^2}{\sigma_1^2},
 \qquad
 \operatorname{erank}(V)=
 \exp\!\left(-\sum_i p_i\log p_i\right),
 \quad p_i=\frac{\sigma_i}{\sum_j\sigma_j}.
\]
These are activation statistics, distinct from the weight-matrix rank
measurements that motivate compression in the original SSN work
\citep{ramasinghe2025protocol}. They do not compare the ranks of values,
queries, and output weights.

Figure~\ref{fig:value-rank-motivation} shows that nonlinear values have a
less concentrated spectrum through most of the compressed depth. Averaged
over layers 0--14, stable rank increases from $7.58$ to $16.92$, and entropy
rank from $254.53$ to $415.96$. Stable rank increases in 14 of the 15
compressed layers. At the dense final layer, where both configurations
retain a linear value map, the corresponding stable ranks are $41.11$ and
$16.20$. The two models' inputs and trained weights differ, so the dense
final layer offers a comparison of the same module type rather than a
controlled intervention.

For a linear value map, $\operatorname{rank}(XW_V)\leq
\operatorname{rank}(X)$ is an algebraic restriction, but it does not bound
stable rank by the input's stable rank. A nonlinear map can generate
linearly independent functions of the received representation without
increasing the number of transmitted coefficients. The measured spectral
change is consistent with this source of local capacity. It does not imply
that missing information is recovered from the compressed activation.

The linear-value and nonlinear-value configurations have approximately
801M and 1,078M trainable parameters, respectively, and the latter also
changes the embedding parameterisation. Their loss contrast therefore
measures the combined allocation of local capacity, not an isolated effect
of nonlinearity. The spectral measurements describe one batch per model.

%% file: sections/probe_results_appendix.tex
\section{Training dynamics}
\label{app:fresh-measurements}

This appendix follows the 1B models through training with five families of
measurements, each aimed at one part of the architecture, and with
interventions that switch off individual components.
Appendix~\ref{app:dyn-protocol} gives the protocol that all measurements share.
Appendix~\ref{app:dyn-capacity} measures the capacity of the local outputs
against the transmitted compressed activation, Appendix~\ref{app:dyn-gates}
the gated aggregation, Appendix~\ref{app:dyn-synthesis} the decoders at the
receiving layer, Appendix~\ref{app:dyn-values} the value features and
attention sinks, and Appendix~\ref{app:dyn-wire} the quantised communication
and its gradients, and tests the transmitted coefficients for outliers.
Appendix~\ref{app:dyn-interventions} reports the
interventions, and Appendix~\ref{app:dyn-depth} splits the cost of a
shared subspace by depth and module. Figures~\ref{fig:dyn-capacity}, \ref{fig:dyn-fold},
\ref{fig:dyn-values-wire}, and~\ref{fig:dyn-interventions} show every
measurement at the saved checkpoints.

\subsection{Protocol}
\label{app:dyn-protocol}

\paragraph{Models and evaluation data.}
We evaluate 40 model checkpoints from four configurations of the
10,000-update 1B study (Appendix~\ref{app:ablation-study}). These are the
parameter-matched SSN at $k=40$, SSN++ at $k=40$ with BF16 communication,
SSN++ INT8/INT4 at $k=104$ with INT8 activations and INT4 gradients, and the
fixed-rank SSN++ INT8/INT4 control at $k=40$. Each configuration is evaluated
at updates $1000,2000,\ldots,10000$. The first three configurations also have
30 value and attention evaluations and nine intervention evaluations, the
latter at updates $1000$, $5000$, and $10000$. The measurement corpus is a
fixed set of 977 FineWeb-Edu evaluation sequences of length 1024. The
dynamics measurements use the complete corpus, the value and attention
analysis uses its first 128 sequences, and the interventions and gradient
analysis use its first 32. FineWeb cross-entropy is evaluated on these tokens
and is distinct from the C4 validation loss in the main performance
comparison.

\paragraph{Numerical precision and measurement validation.}
The dynamics measurements, the value and attention measurements, and the
interventions use FP32 forward computation, whereas the gradient measurements
use BF16 autocast over FP32 stored parameters. Each model is evaluated with
the communication format used in its training. No GEMM quantisation is
evaluated. Checkpoint restoration requires matching model-tensor keys and
shapes, allowing deterministic regeneration of the RoPE buffer.
All 40 evaluations satisfy the reconstruction identities to the stated
numerical tolerances, with maximum relative residual below $10^{-6}$.
Instrumented and uninstrumented forward passes produce bitwise-equal logits
on an eight-sequence prefix at each checkpoint. This comparison covers eight
sequences per checkpoint, whereas moment estimation uses all 977 sequences.
Random-generator state, model parameters, and buffers remain unchanged
during measurement in all 40 evaluations.

\paragraph{Layer indexing and aggregation.}
Indices are zero-based. The main summaries of the ambient outputs average
over layers $0$--$13$, the layers that transmit a compressed activation, and
over the attention and MLP output projections with equal weight. They are
averages of per-projection ratios, not ratios of energies pooled across
output projections. The measurements also include the last compressed layer,
$14$, whose output passes to the dense final layer without another gated
aggregation. Projection interventions include layers $0$--$14$. Measurements
of the temporal decoder and of the attention and MLP decoders cover the
receiving layers $1$--$14$. 

\subsection{Local capacity and the transmitted activation}
\label{app:dyn-capacity}
\label{app:dyn-superposition}

\begin{figure}[!htb]
\centering
\includegraphics[width=\linewidth]{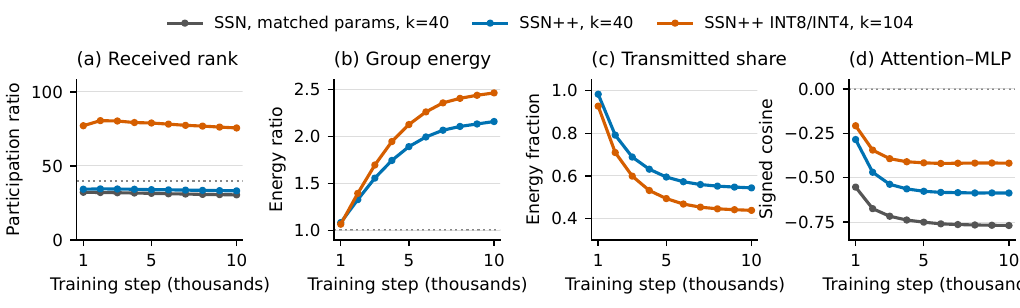}
\caption{The transmitted compressed activation against the capacity inside
the layers, whose participation ratio and covariance beyond rank $k$ are
panels (a) and (b) of Figure~\ref{fig:probe-dynamics-main}. (a) Participation
ratio of the compressed activation received by the next layer, with the rank
$k=40$ dotted. (b) Summed energy of the group coefficients relative to the
transmitted activation, with one dotted. (c) Share of the ambient output's
energy that is transmitted. (d) Signed cosine between the attention and MLP
contributions to the transmitted activation. Aggregation statistics average
layers 0 to 13, and statistics of the received activation average receiving
layers 1 to 14.}
\label{fig:dyn-capacity}
\end{figure}

The local outputs and the compressed activation that crosses each stage
boundary evolve differently (Figures~\ref{fig:probe-dynamics-main}a
and~\ref{fig:dyn-capacity}a). Between updates 1,000 and 10,000 the
participation ratio of the local outputs rises from 34.6 to 57.4 in SSN++ at
$k=40$ and from 58.0 to 98.5 in SSN++ INT8/INT4 at $k=104$, whereas the
participation ratio of the activation received at the next layer stays nearly
constant, moving from 34.2 to 33.1 and from 77.1 to 75.6. In the matched SSN
the participation ratio of the outputs stays between 20.0 and 22.3, and that
of the received activation declines from 32.1 to 30.4. The local outputs also
spread beyond one subspace (Figure~\ref{fig:probe-dynamics-main}b). The
fraction of their centred covariance outside the best rank-$k$ subspace grows
from 27.7\% to 37.2\% at $k=40$ and from 25.1\% to 31.0\% at $k=104$, and it
stays numerically zero in the matched SSN, whose outputs have rank $k$ by
construction. The corresponding uncentred energy tails at update 10,000 are
7.4\% and 10.8\%. The capacity that training adds therefore accumulates inside
the layers while the compressed activation keeps the same effective rank. In
the transmitted activation the attention and MLP contributions become
increasingly anti-aligned, with their signed cosine falling from $-0.29$ to
$-0.59$ at $k=40$ and from $-0.21$ to $-0.42$ at $k=104$
(Figure~\ref{fig:dyn-capacity}d). In the matched SSN the cosine starts lower
and ends at $-0.77$, so the two sublayers cancel each other in the transmitted
activation most strongly when they share one subspace.

\paragraph{Definitions.}
For a normalised ambient output $y$, define
$M=\mathbb E[yy^\top]$ and
$C=M-(\mathbb E y)(\mathbb E y)^\top$, where expectations are empirical
averages over selected token positions. For positive trace, define the spectral
tails
\begin{equation}
 \tau_k^{\rm cov}=1-\frac{\sum_{i=1}^k\lambda_i(C)}{\operatorname{tr}C},
 \qquad
 \tau_k^{\rm raw}=1-\frac{\sum_{i=1}^k\lambda_i(M)}{\operatorname{tr}M},
 \label{probe:eq:tails}
\end{equation}
with eigenvalues in descending order. Moments are accumulated in FP64, and
negative roundoff eigenvalues are clipped for these ratios. The covariance
tail measures centred variation outside the best fixed $k$-dimensional
subspace. The raw tail measures residual uncentred energy. Neither counts
semantic features or establishes a communication lower bound for the task.

\subsection{Gated aggregation}
\label{app:dyn-gates}

The gated energy of the eight groups concentrates within the first thousand
updates, reaching $\sum_g p_g^2=0.73$ at $k=40$ and $0.50$ at $k=104$ against
$1/8$ for equal use (Figure~\ref{fig:dyn-fold}d). The effective number of
groups, the inverse of this concentration, is therefore about 1.4 and 2.0,
although no group is ever unused. The aggregation gates, initialised at the
neutral value of one, move steadily toward attenuation
(Figure~\ref{fig:dyn-fold}a). Their mean falls from 0.93 at update 1,000 to
0.68 at update 10,000 at $k=40$ and from 0.89 to 0.59 at $k=104$, and the
fraction of the group-coefficient energy that they pass into the aggregation
falls from 0.81 to 0.52 and from 0.79 to 0.41 (Figure~\ref{fig:dyn-fold}b).
Meanwhile the summed energy of the group coefficients rises from 1.08 to 2.16
times the energy of the transmitted activation at $k=40$ and from 1.07 to 2.46
at $k=104$ (Figure~\ref{fig:dyn-capacity}b), and the transmitted share of the
ambient output's energy falls from 0.98 to 0.54 and from 0.93 to 0.44
(Figure~\ref{fig:dyn-capacity}c). The signed interference between the group
contributions after their orthogonal transforms stays positive but falls from
0.25 to 0.11 at $k=40$ and from 0.26 to 0.17 at $k=104$
(Figure~\ref{fig:dyn-fold}c), so the groups reinforce each other on average,
and less so as training proceeds. At individual output projections the groups
can interact negatively, but the means do not support globally destructive
aggregation. The gated aggregation thus becomes more selective, passing a
shrinking share of increasingly rich group coefficients into the compressed
activation.

\paragraph{Definition.}
For gated group contributions $c_g$ after their orthogonal transforms, the
signed group interference in the aggregation is
$I=(\mathbb E\|\sum_g c_g\|^2-\sum_g\mathbb E\|c_g\|^2)
/\sum_g\mathbb E\|c_g\|^2$.
Negative and positive values indicate net destructive and constructive
cross-group contributions, respectively. This estimate uses the full joint
moments of the gated contributions and the model's orthogonal transforms,
since input-dependent gates change the signed moments and cannot be averaged
separately from them. An aggregate $I=0$ means zero
net interaction, not pairwise orthogonality. Ratios of the energies of the
group coefficients, the ambient outputs, and the transmitted activation are
descriptive scale statistics, not fractions of retained information.

\subsection{Temporal, attention, and MLP decoders}
\label{app:dyn-synthesis}

\begin{figure}[!htb]
\centering
\includegraphics[width=\linewidth]{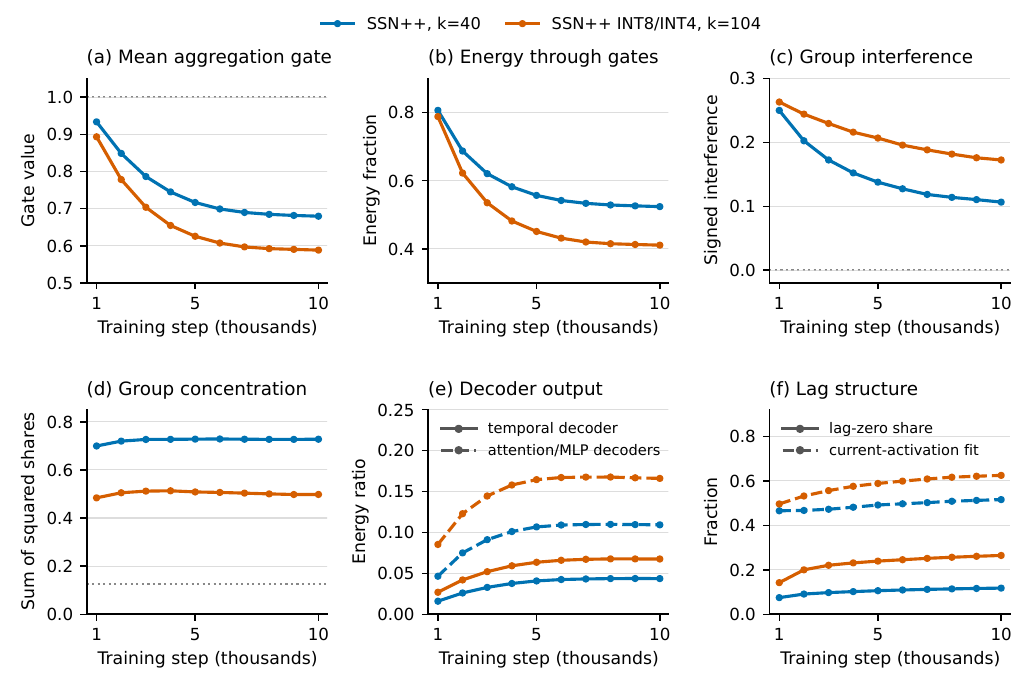}
\caption{The gated aggregation at the sending layer and the decoders at the
receiving layer in SSN++ at $k=40$ and SSN++ INT8/INT4 at $k=104$. (a) Mean
aggregation gate, with the neutral value one dotted. (b) Fraction of the
group-coefficient energy that the gates pass into the aggregation. (c) Signed
interference between the group contributions after their orthogonal
transforms. (d) Concentration of the gated group energies, with the value
$1/8$ of equal use dotted. (e) Energy of the temporal decoder's output
relative to the decoded residual stream (solid) and of the outputs of the
attention and MLP decoders relative to the inputs of the sublayers that use
them (dashed). (f) Lag-zero share of the temporal decoder's term energy
(solid) and the share of its output that the current activation predicts
linearly (dashed). Aggregation statistics average layers 0 to 13 and decoder
statistics average receiving layers 1 to 14.}
\label{fig:dyn-fold}
\end{figure}

The decoders at the receiving layer grow during the first half of training
and then settle (Figure~\ref{fig:dyn-fold}e). The output of the temporal
decoder rises from 1.6\% to 4.4\% of the energy of the decoded residual
stream at $k=40$ and from 2.7\% to 6.8\% at $k=104$, and the outputs of the
attention and MLP decoders rise from 4.7\% to 10.9\% and from 8.5\% to
16.6\% of the energy of the inputs to the sublayers that use them. Most of
the energy of the temporal decoder's terms comes from past activations
throughout. The lag-zero share rises only from 0.075 to 0.118 at $k=40$ and
from 0.14 to 0.27 at $k=104$ (Figure~\ref{fig:dyn-fold}f), the
energy-weighted mean lag stays near 2.2 positions, and the cross-lag
interference falls from 0.026 to $-0.005$, so the lagged terms become nearly
orthogonal. The current activation linearly accounts for about half of the
temporal decoder's output, rising from 0.47 to 0.52 at $k=40$ and from 0.50
to 0.63 at $k=104$. The attention decoder relies on history even more, with a
lag-zero share of 0.027 and 0.065 and a current-activation score of 0.363 and
0.376 at update 10,000. These statistics document the use of lagged terms,
and a controlled retraining shows that the decoders' benefit to the loss comes
from them, since decoders restricted to the current activation gain nothing
(Appendix~\ref{app:architecture-ablations}).

\paragraph{Definitions.}
Let the decoder output be $s_t=\sum_{j=0}^{8}c_{j,t}$, where $c_{j,t}$ is the
term at lag $j$, and let $H_{ij}=\mathbb E\langle c_{i,t},c_{j,t}\rangle$. The
lag-zero term-energy share is $H_{00}/\operatorname{tr}H$. Its denominator is
the sum of individual term energies, whereas total output energy is
$\boldsymbol{1}^\top H\boldsymbol{1}$ and includes cross-lag interactions.
Consequently, lag shares do not partition total output energy.
For the current received activation $z_t$, put
$A=\mathbb E[s_tz_t^\top]$ and $S=\mathbb E[z_tz_t^\top]$. Define the
current-activation linear-predictability score, for positive output and
activation energy, as
\begin{equation}
 P_{\rm cur}=
 \frac{\operatorname{tr}\!\left[A(S+\eta I)^{-1}A^\top\right]}
 {\mathbb E\|s_t\|^2},
 \qquad \eta=10^{-9}\operatorname{tr}(S)/k.
 \label{probe:eq:predictability}
\end{equation}
This uses uncentred moments without an intercept and the same sample for
fitting and evaluation. Its numerator is the reduction in the optimal
ridge-penalised squared-error objective relative to the zero predictor, so
the score is not exactly the unpenalised explained-energy fraction or a
centred test-set $R^2$. We note that, the score does not establish that past activations
improve task loss, or that the current activation contains no nonlinearly
accessible equivalent information.

\subsection{Values and attention sinks}
\label{app:dyn-values}

The value features widen during training in both SSN++ models but not in the
matched SSN (Figure~\ref{fig:dyn-values-wire}a). The mean stable rank of the value output
rises from 9.1 to 15.8 at $k=40$ and from 10.0 to 17.0 at $k=104$, while in
the matched SSN it peaks at 13.8 after 2,000 updates and ends at 12.5. All three models
use the nonlinear value map, so the difference reflects how the surrounding
architecture uses the value features rather than the map itself, and these
measurements do not isolate the effect of nonlinear values over linear ones.

Attention sinks are weak in every SSN we measured. In the development models of
Appendix~\ref{app:design-analysis}, the attention mass on the first four key
positions, averaged over query positions 128 to 1023, heads, sequences, and
layers of $2\times1024$ C4 tokens, is $5.93\%$ for the dense transformer
against $0.39\%$ for SSN++ with linear values and $0.48\%$ with SwiGLU
values. The sinks are thus already weak with linear values, and sink removal
does not explain the wider value spectrum of Appendix~\ref{app:value-spectra}.
The first query positions are omitted
because their mass is high by construction when only a few keys are
available. Through training, first-token attention mass stays below
$0.25\%$ in every model (Figure~\ref{fig:dyn-values-wire}b), and mean
attention entropy decreases only slightly. The model with the lowest loss, SSN++ INT8/INT4 at
$k=104$, has the largest first-token mass, 0.24\% at update 10,000 against
0.16\% for the matched SSN and 0.15\% for SSN++ at $k=40$, which limits a monotonic
sink-reduction explanation of the gains while leaving open how nonlinear
values change useful content.

\begin{figure}[!htb]
\centering
\includegraphics[width=0.66\linewidth]{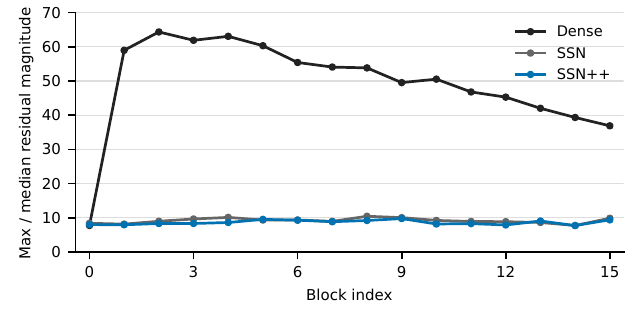}
\caption{Largest over median coordinate magnitude of the residual stream
entering each block, over $2\times1024$ C4 tokens, in 1B models after 10,000
updates. The dense transformer develops a fixed massive activation from block
1 onward, while SSN and SSN++ stay below 11 in every block.}
\label{fig:massive-activations}
\end{figure}

The residual streams show the same contrast
(Figure~\ref{fig:massive-activations}). We ran a controlled experiment on the
attention-sink phenomenon to the final SSN and SSN++ of the 10,000-update
study and to a dense 1B transformer trained on the same data for as many
updates, on $2\times1024$ C4 tokens. In the dense transformer the largest
coordinate of the residual stream entering blocks 1 to 15 is 37 to 64 times
the median coordinate, and on 70 to 90\% of tokens it is the same coordinate,
the fixed massive activation that accompanies attention sinks in dense
models. From block 5 onward the dense model also has keys that collect more
than 100 times the mean attention mass, and its later layers drain the
first-token value norm to as little as 0.30 times the median. In SSN and
SSN++ the ratio stays between 7.7 and 10.4 in every block, the largest
coordinate changes from token to token, no key exceeds 100 times the mean
attention mass, and the first-token value norm averages 1.30 and 1.34 times
the median across layers, against 0.81 in the dense model. Every output
projection of an SSN writes into the residual stream through an orthonormal
basis $U\in\mathbb R^{d\times k}$, whose rows have root-mean-square norm
$\sqrt{k/d}$. With $P=UU^\top$, every $v$ in the span of $U$ satisfies
$v_i^2\le P_{ii}\|v\|_2^2$, so the squared row norm $P_{ii}$ is the largest share
of a write's energy that coordinate $i$ can receive. For a Haar-distributed
basis, $P_{ii}$ follows a $\mathrm{Beta}(k/2,(d-k)/2)$ law with mean $k/d$,
which is $1.95\%$ at $k=40$ and $d=2048$, with a standard deviation of 0.43
percentage points. The largest row bounds every coordinate deterministically
for a fixed basis, and over 50 Haar draws $\max_jP_{jj}$ lies between $3.4\%$
and $4.4\%$, so no single coordinate is favoured.
A vector in a random 40-dimensional subspace of $\mathbb R^{2048}$ has a
max/median coordinate ratio of at most about 15, or about 20 with the
embedding's own subspace, against about 5 for a typical vector, so the residual
stream of an SSN cannot form a massive activation, and the measured 7.7 to
10.4 lie within this bound. Normalising the sublayer outputs rescales each
write uniformly and leaves this ratio unchanged. The residual stream of an SSN is therefore
outlier-free, and Appendix~\ref{app:dyn-wire} shows that the transmitted
coefficients are as well, which is why quantising them costs little
(Section~\ref{sec:quantisation-results}).

\subsection{Quantised communication and gradients}
\label{app:dyn-wire}

\begin{figure}[!htb]
\centering
\includegraphics[width=\linewidth]{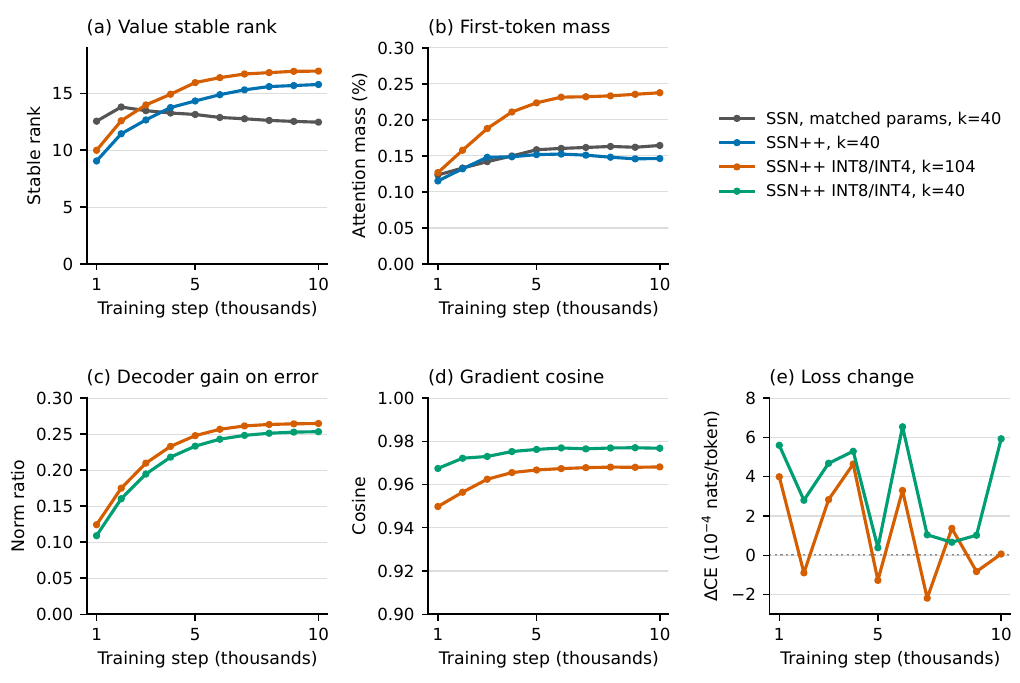}
\caption{Values, attention sinks and quantised communication. (a) Mean stable
rank of the value output and (b) mean attention mass on the first token, over
all 16 layers. (c) Gain of the temporal decoder on the forward quantisation
error, measured as the norm of its response relative to the error. (d) Cosine
between the whole-model parameter gradient with the trained quantisers and
that of the same weights under unquantised communication. (e) Change in
cross-entropy on the measurement corpus caused by quantised communication.
Panels (c) to (e) show the two models trained with INT8/INT4 communication,
SSN++ INT8/INT4 at $k=104$ and the SSN++ INT8/INT4 control at $k=40$.}
\label{fig:dyn-values-wire}
\end{figure}

Quantised communication behaves the same at every checkpoint
(Figure~\ref{fig:dyn-values-wire}c--e). The forward INT8 error energy is
$3.1\times10^{-5}$ of the activation energy in the SSN++ INT8/INT4 control at
$k=40$ and $4.0\times10^{-5}$ in SSN++ INT8/INT4 at $k=104$, and no quantised
coefficient saturates. One stochastically rounded INT4 gradient deviates from
the unquantised gradient by 14\% and 16\% in relative norm at every
checkpoint, with cosines of
0.990 and 0.987, and the mean of eight independent roundings deviates by
5.0\% and 5.7\%, smaller by the factor $\sqrt 8$ expected of unbiased
rounding. The temporal decoder's response to the forward error grows with the
decoder, from 0.11 to 0.25 of the error's norm in the control and from 0.12
to 0.27 at $k=104$, but stays well below one. The whole-model parameter
gradient with the trained quantisers keeps a cosine between 0.95 and 0.98
with the gradient of the same weights under unquantised communication, and
quantisation changes the loss on the measurement corpus by between
$-2.2\times10^{-4}$ and $6.5\times10^{-4}$ nats per token at every checkpoint.

\begin{figure}[!htb]
\centering
\includegraphics[width=\linewidth]{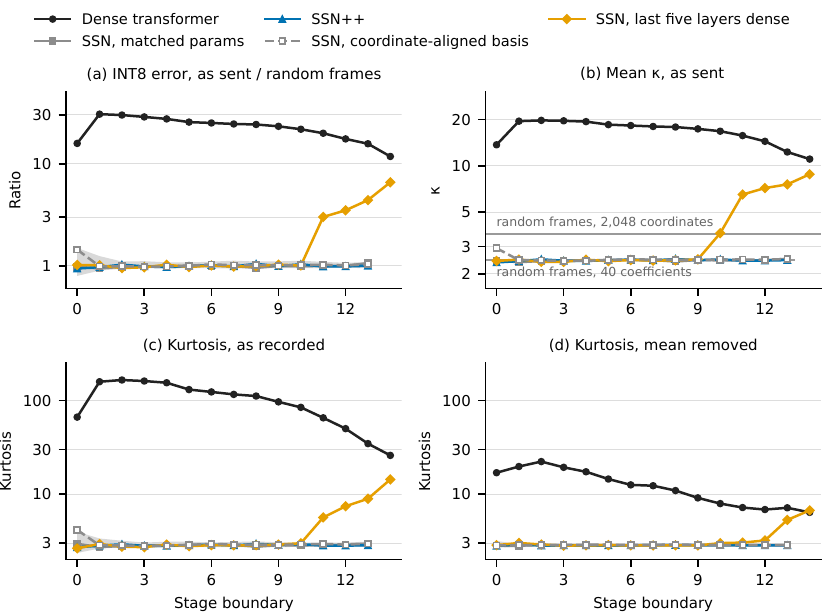}
\caption{Outlier tests on the activations that cross each stage boundary, in
1B models after 10,000 updates. (a) INT8 rounding-error energy as sent,
divided by its mean over random orthogonal frames. (b) Mean $\kappa$ of the
transmitted vectors as sent (Appendix~\ref{bd:quantisation}), with grey lines
at its mean in random frames for 40 coefficients and for 2,048 coordinates.
(c) Kurtosis across the entries of each transmitted vector in the model's
basis, averaged over tokens, and (d) the same after removing each coordinate's
mean over tokens. The grey bands in (a), (c) and (d) are the central 99\% of
200 random rotations of the 40 SSN coefficients at each boundary. For the 2,048-wide residual stream of the dense transformer,
random rotations give ratios of 0.95 to 1.04 and kurtosis of 2.97 to 3.02. The
SSN whose last five layers are dense transmits 40 coefficients at boundaries 0
to 9 and its full residual stream from boundary 10.}
\label{fig:outlier-tests}
\end{figure}

\paragraph{Outliers in the transmitted coefficients.}
The bound of Eq.~\eqref{bd:crest} concerns the coefficients that cross
each stage boundary, not the residual stream of Appendix~\ref{app:dyn-values}.
At every stage boundary of three 1B SSNs and of the dense transformer of
Figure~\ref{fig:massive-activations}, all from the 10,000-update study, we
recorded the transmitted activations on 32 held-out sequences, 32,768 tokens
per boundary. We quantised them with the per-token quantiser of
Appendix~\ref{app:detail-wire-budget}, once as sent and once in random
orthogonal frames, undoing the rotation after dequantising. Outlier
coordinates make the error as sent larger than the error in random frames,
which is why rotation-based quantisers help~\citep{ashkboos2024quarot}, and
without outliers the two coincide. Every SSN ratio lies inside the 99\% range
of 200 random frames at its boundary, whereas the error of the dense
transformer as sent is 12 to 31 times that of random frames
(Figure~\ref{fig:outlier-tests}a). The coefficients that SSNs transmit also
have the $\kappa$ of random directions. Their mean $\kappa$ is 2.4 to 2.5 at
every boundary but one discussed below, against 2.44 in random frames, and at
most 0.11\% of their tokens have $\kappa\ge4.25$, against the 1\% that
Proposition~\ref{bd:haar} allows in an independent random frame. In the dense
residual stream the mean $\kappa$ is 11 to 20, against 3.6 in random frames
(Figure~\ref{fig:outlier-tests}b). Table~\ref{tab:wire-test} gives the
resulting loss changes. Forward INT4 quantisation is a stress test here, since
our quantised models send INT4 only for gradients. The test therefore detects
outliers where they exist and finds none in the coefficients that SSNs
transmit.

\begin{table}[htbp]
\caption{Loss change from quantising the transmitted activations at every
stage boundary, as sent and, in parentheses, in two random orthogonal frames,
in nats per token relative to unquantised communication, for the models of
Figure~\ref{fig:outlier-tests}. The paired standard error of the INT8 changes
is 0.0001 to 0.0002 nats for the SSNs.}
\label{tab:wire-test}
\centering
\small
\setlength{\tabcolsep}{6pt}
\begin{tabular}{lrr}
\toprule
Model (1B) & INT8 & INT4 \\
\midrule
SSN, matched params & $+0.0004$ ($+0.0003$, $+0.0003$) & $+0.104$ ($+0.103$, $+0.109$) \\
SSN++ & $+0.0003$ ($+0.0002$, $+0.0004$) & $+0.092$ ($+0.090$, $+0.092$) \\
SSN, coordinate-aligned basis & $+0.0002$ ($0.0000$, $0.0000$) & $+0.069$ ($+0.066$, $+0.070$) \\
Dense transformer & $+0.0078$ ($+0.0002$, $+0.0003$) & $+3.74$ ($+0.13$, $+0.13$) \\
\bottomrule
\end{tabular}
\end{table}

\paragraph{The random basis is sufficient but not necessary.}
To test whether the random basis is what keeps the coefficients free of
outliers, we retrained the parameter-matched SSN for the 10,000 updates of the
study with its basis replaced by the first $k$ standard coordinates. Every
transmitted coefficient is then a coordinate of the residual stream that AdamW
updates individually, which Proposition~\ref{bd:haar} does not cover. The
model trains normally, and its coefficients are as free of outliers as those
of the random-basis model (Figure~\ref{fig:outlier-tests}). At the first
boundary, a constant offset that the model learns as a bias sits on a few
coordinates. It raises the INT8 error ratio there to 1.44, which stays within the
range of random frames, and the mean $\kappa$ to 2.9. It has no measurable
effect on the loss. The random basis is
therefore a sufficient condition, and trained SSNs keep the property without
it.

\paragraph{SSN coefficients have no privileged basis.}
\citet{elhage2023privileged} attribute the basis-aligned outliers of
transformer residual streams to Adam's per-coordinate normalisation, and detect
them as excess kurtosis of the activation vectors in the model's own basis
relative to random rotations. Random rotations give the expected sample
kurtosis of Gaussian vectors of the same length, $3(n-1)/(n+1)$ for $n$
entries, which is 3.0 for the 2,048-wide residual stream and 2.85 for 40
coefficients. We applied this test to the transmitted activations, both as
recorded and after removing each coordinate's mean over tokens, which separates
a constant learned offset from structure that varies between tokens
(Figure~\ref{fig:outlier-tests}c and d). Once the constant offset is removed,
no SSN coefficient frame is privileged, including that of the
coordinate-aligned SSN, whose transmitted coordinates are AdamW's own
coordinates for both the weights that write them and the weights that read
them. The residual stream of the dense transformer is privileged at every
boundary.

\paragraph{Outliers appear only where the SSN constraint is lifted.}
Our compressed models keep only the last layer dense. To check whether
outliers emerge towards the tail, we also trained an SSN whose last five
layers are dense, so one model has both kinds of boundary
(Figure~\ref{fig:outlier-tests}). Quantising its SSN boundaries to INT4 costs
0.039 nats as sent and 0.038 to 0.039 in random frames, while quantising the
five full-width boundaries of the tail costs 0.197 nats as sent and 0.049 to
0.054 in random frames. The outlier-free behaviour therefore comes from the SSN
construction.

\subsection{Interventions over training}
\label{app:dyn-interventions}

\begin{figure}[!htb]
\centering
\includegraphics[width=\linewidth]{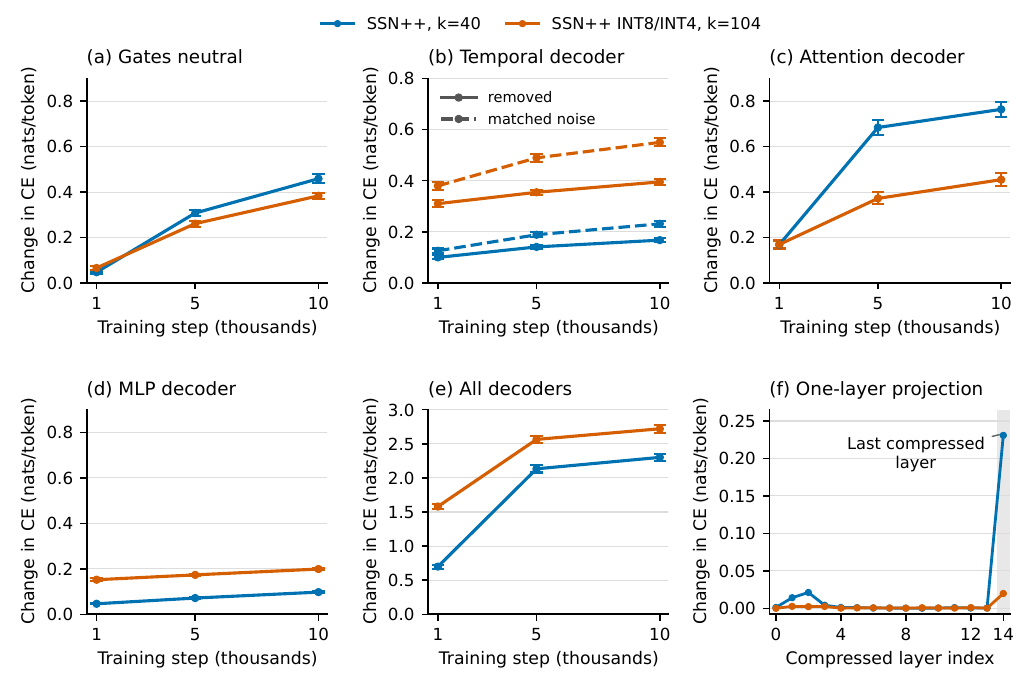}
\caption{Interventions over training in SSN++ at $k=40$ and SSN++ INT8/INT4 at
$k=104$, as paired increases in cross-entropy on 32 sequences of the
measurement corpus, with sequence standard errors as bars. (a) Aggregation
gates set to neutral. (b) Temporal decoder removed (solid) or its output
replaced by norm-matched noise (dashed). (c) Attention decoder removed. (d)
MLP decoder removed. (e) All three decoders removed together. (f) Projection
of the attention output of one layer onto its top-$k$ subspace at update
10,000, plotted against the compressed layer index, where layer 14 is the
last compressed layer, which feeds the dense final layer.}
\label{fig:dyn-interventions}
\end{figure}

Reliance on every component grows during training
(Figure~\ref{fig:dyn-interventions}). Setting the aggregation gates to
neutral raises the loss by 0.047 nats at update 1,000 and 0.459 at update
10,000 in SSN++ at $k=40$, and by 0.066 and 0.384 in SSN++ INT8/INT4 at
$k=104$. Removing the attention decoder costs 0.169 and 0.764 nats at $k=40$
and 0.169 and 0.455 at $k=104$, far more than removing the MLP decoder, which
costs 0.046 to 0.097 and 0.152 to 0.199. Removing the temporal decoder costs
0.100 to 0.168 at $k=40$ and 0.310 to 0.395 at $k=104$, and replacing its
output with norm-matched noise costs more, 0.126 to 0.231 and 0.380 to 0.550,
so the models rely on the content of the temporal decoder's output and not
only on its scale. Removing all three decoders together costs 0.699 to 2.301
nats at $k=40$ and 1.580 to 2.721 at $k=104$, more than the separate removals
combined, so the decoders at the receiving layer depend on one another. For
$k=40$, projecting the attention output of one layer onto its top-$k$
subspace at update 10,000 changes the loss by at most 0.021 nats at layers 0
to 13 and by 0.231 at layer 14, the last compressed layer, which feeds the
dense final layer (Figure~\ref{fig:dyn-interventions}f). The growing
sensitivity shows that the trained models rely more on these components as
learning proceeds, which need not equal the gain from including a component
throughout training.

\paragraph{Intervention estimates and controls.}
Each intervention is compared with the untouched checkpoint on the same
32 sequences, and the error bars of Figure~\ref{fig:dyn-interventions} are the
standard errors $s_{\Delta\ell}/\sqrt{32}$ of the paired per-sequence
next-token losses, which summarise sequence variation for a fixed checkpoint.
At update 10,000, removing the attention and MLP decoders together raises the
loss by $1.29\pm0.04$ nats in SSN++ at $k=40$ and by $1.04\pm0.03$ in SSN++
INT8/INT4 at $k=104$, and projecting the attention outputs of all compressed
layers onto their top-$k$ subspaces raises it by $0.285\pm0.014$ and
$0.031\pm0.005$ nats. The top-$k$ projection uses leading eigenvectors of the
\emph{uncentred} second moment of the output, fitted on those same 32
sequences, so projector fitting and sensitivity evaluation use the same
sample. The study also includes random-subspace and norm-matched noise
controls. Removing a whole decoder also removes its current-activation term, and
Appendix~\ref{app:architecture-ablations} separates the two by retraining with
decoders on the current activation only.

\paragraph{The MLP projection effect is localised to the last compressed layer.}
At a stage boundary with gated aggregation, compression subtracts the ambient
MLP output from the residual stream and aggregates the cached group
coefficients. The projection intervention changes the ambient output but
leaves those cached coefficients intact. Accordingly, at step 10,000 the MLP
top-$k$ intervention at all layers of SSN++ at $k=40$ changes the
cross-entropy by $0.1803$, and projecting layer $14$ alone changes it by also
$0.1803$, whereas the individual effects at layers $0$--$13$ are below
$6\times10^{-8}$ in magnitude. For SSN++ INT8/INT4 at $k=104$, the
corresponding changes are $0.0873$ and $0.0876$, with effects at
earlier layers below $6.5\times10^{-5}$ in magnitude. These results support
reliance on the ambient MLP output at the last compressed layer, which feeds
the dense final layer, and not throughout the layers with gated aggregation.
Projecting an attention output also changes the MLP input in the same layer
and therefore tests how that MLP uses the ambient attention output.

\subsection{\texorpdfstring{The shared-subspace constraint across depth and modules}{The shared-subspace constraint across depth and modules}}
\label{app:dyn-depth}

\begin{figure}[!htb]
\centering
\includegraphics[width=\linewidth]{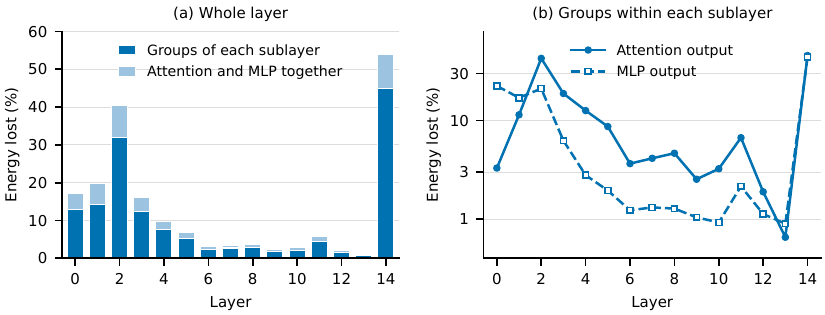}
\caption{Cost of the shared-subspace constraint by layer in the 1B SSN++ at
$k=40$ after 10,000 updates, as the share of output energy that one shared
subspace would miss (Theorem~\ref{lin:covariance}). (a) One subspace for the
whole layer, as the cost of the groups of each sublayer sharing one subspace
plus the further cost of attention and the MLP sharing it. (b) One subspace for
the groups of the attention or the MLP output.}
\label{fig:depth-sharing}
\end{figure}

Theorem~\ref{lin:covariance} gives the exact cost of the shared-subspace
constraint for any assignment of output projections to shared subspaces. If
outputs with uncentred second moments $C_j$ share one rank-$k$ subspace, the
best such subspace misses $\tau_k(\sum_jC_j)$ of their energy, against
$\sum_j\tau_k(C_j)$ when each output has its own, where $\tau_k$ sums all but
the $k$ largest eigenvalues (Eq.~\eqref{lin:spectralgain}). Each normalised
sublayer output of SSN++ is $y=Wc$, with $W$ the eight group bases of the
sublayer and $c$ its group coefficients, so its second moment is $WSW^\top$,
where $S$ is the second moment of the group coefficients that the
measurements of this appendix record. The theorem can therefore be evaluated
for every layer and module of the trained SSN++ without further training.
Figure~\ref{fig:depth-sharing} gives these costs, with unit weights, as shares
of the output energy of each layer, and Figure~\ref{fig:depth-statistics}
splits by layer the measurements of Appendix~\ref{app:dyn-capacity} that the
main summaries average over layers.

The constraint costs most in the early layers and at the last compressed
layer. One subspace for a whole layer would lose 9.7\% to 40.4\% of its output
energy in layers 0 to 4, 6.7\% at layer 5, 1.1\% to 5.6\% in layers 6 to 13,
and 53.9\% at layer 14, and sharing among the groups of each sublayer accounts
for 72\% to 83\% of this cost. The attention groups cost more than the MLP
groups from layer 2 to layer 12, while the MLP groups cost more in the first
two layers. Separation raises the participation ratio of the attention output
at every layer, most at layers 2 and 14, and reduces the cancellation between
attention and the MLP most at layers 0 and 2 (Figure~\ref{fig:depth-statistics}).
Hybrid architectures are
therefore possible, with separate subspaces in the early layers and the last
compressed layer and a shared subspace in layers 6 to 13. We leave a study of
such hybrids to future work.

\makeatletter\setlength{\@fptop}{0pt}\makeatother
\begin{figure}[!htb]
\centering
\includegraphics[width=\linewidth]{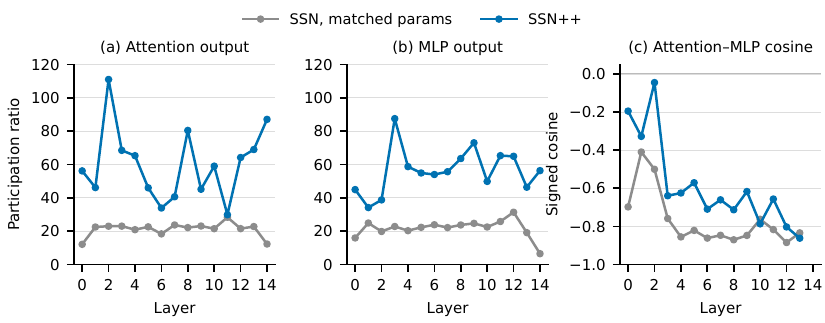}
\caption{Measurements of Appendix~\ref{app:dyn-capacity} by layer, in the 1B
parameter-matched SSN and SSN++ at $k=40$ after 10,000 updates. Participation
ratio of (a) the attention and (b) the MLP output, and (c) signed cosine
between their contributions to the transmitted activation. Layer 14 passes its
full residual stream to the dense final layer, so it transmits no compressed
activation.}
\label{fig:depth-statistics}
\end{figure}

%% file: references.bib
@inproceedings{zhang2016cfsmn,
  title = {Compact Feedforward Sequential Memory Networks for Large Vocabulary Continuous Speech Recognition},
  author = {Shiliang Zhang and Hui Jiang and Shifu Xiong and Si Wei and Li-Rong Dai},
  booktitle = {Proceedings of Interspeech},
  pages = {3389--3393},
  year = {2016},
  doi = {10.21437/Interspeech.2016-121},
  url = {https://www.isca-archive.org/interspeech_2016/zhang16i_interspeech.html}
}

@inproceedings{dauphin2017gatedconv,
  title = {Language Modeling with Gated Convolutional Networks},
  author = {Yann N. Dauphin and Angela Fan and Michael Auli and David Grangier},
  booktitle = {Proceedings of the 34th International Conference on Machine Learning},
  series = {Proceedings of Machine Learning Research},
  volume = {70},
  pages = {933--941},
  publisher = {PMLR},
  year = {2017},
  url = {https://proceedings.mlr.press/v70/dauphin17a.html}
}

@inproceedings{so2021primer,
  title = {Searching for Efficient Transformers for Language Modeling},
  author = {David R. So and Wojciech Ma{\'n}ke and Hanxiao Liu and Zihang Dai and Noam Shazeer and Quoc V. Le},
  booktitle = {Advances in Neural Information Processing Systems},
  volume = {34},
  year = {2021},
  url = {https://proceedings.neurips.cc/paper/2021/hash/2f3c6a4cd8af177f6456e7e51a916ff3-Abstract.html}
}

@article{kolmogoroff1936widths,
  title = {{\"U}ber die beste Ann{\"a}herung von Funktionen einer gegebenen Funktionenklasse},
  author = {A. Kolmogoroff},
  journal = {Annals of Mathematics},
  volume = {37},
  number = {1},
  pages = {107--110},
  year = {1936},
  doi = {10.2307/1968691},
  url = {https://www.jstor.org/stable/1968691}
}

@book{pinkus1985widths,
  title = {$n$-Widths in Approximation Theory},
  author = {Allan Pinkus},
  series = {Ergebnisse der Mathematik und ihrer Grenzgebiete, 3. Folge},
  volume = {7},
  publisher = {Springer},
  address = {Berlin, Heidelberg},
  year = {1985},
  doi = {10.1007/978-3-642-69894-1},
  url = {https://link.springer.com/book/10.1007/978-3-642-69894-1}
}

@article{birman1967piecewise,
  title = {Piecewise-polynomial approximations of functions of the classes {$W_p^\alpha$}},
  author = {M. Sh. Birman and M. Z. Solomyak},
  journal = {Mathematics of the USSR-Sbornik},
  volume = {2},
  number = {3},
  pages = {295--317},
  year = {1967},
  doi = {10.1070/SM1967v002n03ABEH002343},
  url = {https://www.mathnet.ru/eng/sm4132}
}

@article{devore1989nonlinear,
  title = {Optimal nonlinear approximation},
  author = {Ronald A. DeVore and Ralph Howard and Charles Micchelli},
  journal = {Manuscripta Mathematica},
  volume = {63},
  number = {4},
  pages = {469--478},
  year = {1989},
  doi = {10.1007/BF01171759},
  url = {https://link.springer.com/article/10.1007/BF01171759}
}

@inproceedings{ashkboos2024quarot,
  title = {{QuaRot}: Outlier-Free 4-Bit Inference in Rotated {LLMs}},
  author = {Saleh Ashkboos and Amirkeivan Mohtashami and Maximilian L. Croci and Bo Li and Pashmina Cameron and Martin Jaggi and Dan Alistarh and Torsten Hoefler and James Hensman},
  booktitle = {Advances in Neural Information Processing Systems},
  volume = {37},
  year = {2024},
  url = {https://proceedings.neurips.cc/paper_files/paper/2024/hash/b5b939436789f76f08b9d0da5e81af7c-Abstract-Conference.html}
}

@inproceedings{bondarenko2023quantizable,
  title = {Quantizable Transformers: Removing Outliers by Helping Attention Heads Do Nothing},
  author = {Yelysei Bondarenko and Markus Nagel and Tijmen Blankevoort},
  booktitle = {Advances in Neural Information Processing Systems},
  volume = {36},
  year = {2023},
  url = {https://proceedings.neurips.cc/paper_files/paper/2023/hash/edbcb7583fd8921dad78adecfe06a99b-Abstract-Conference.html}
}

@misc{janson2026mapl,
  title = {Learned Subspace Compression for Communication-Efficient Pipeline Parallelism},
  author = {Paul Janson and Edouard Oyallon and Eugene Belilovsky},
  year = {2026},
  eprint = {2606.05484},
  archivePrefix = {arXiv},
  url = {https://arxiv.org/abs/2606.05484}
}

@misc{ramasinghe2025protocol,
  title = {Subspace Networks: Scaling Decentralized Training with Communication-Efficient Model Parallelism},
  author = {Sameera Ramasinghe and Thalaiyasingam Ajanthan and Gil Avraham and Yan Zuo and Alexander Long},
  year = {2025},
  eprint = {2506.01260},
  archivePrefix = {arXiv},
  primaryClass = {cs.LG},
  note = {Version 3; originally released as Protocol Models},
  url = {https://arxiv.org/abs/2506.01260v3}
}

@article{cohen2022stable,
  title = {Optimal Stable Nonlinear Approximation},
  author = {Albert Cohen and Ronald DeVore and Guergana Petrova and Przemyslaw Wojtaszczyk},
  journal = {Foundations of Computational Mathematics},
  volume = {22},
  number = {3},
  pages = {607--648},
  year = {2022},
  doi = {10.1007/s10208-021-09494-z},
  url = {https://link.springer.com/article/10.1007/s10208-021-09494-z}
}

@misc{elhage2022superposition,
  title = {Toy Models of Superposition},
  author = {Nelson Elhage and Tristan Hume and Catherine Olsson and Nicholas Schiefer and Tom Henighan and Shauna Kravec and Zac Hatfield-Dodds and Robert Lasenby and Dawn Drain and Carol Chen and Roger Grosse and Sam McCandlish and Jared Kaplan and Dario Amodei and Martin Wattenberg and Christopher Olah},
  year = {2022},
  eprint = {2209.10652},
  archivePrefix = {arXiv},
  url = {https://arxiv.org/abs/2209.10652}
}

@article{welch1974bounds,
  title = {Lower Bounds on the Maximum Cross Correlation of Signals (Corresp.)},
  author = {L. R. Welch},
  journal = {IEEE Transactions on Information Theory},
  volume = {20},
  number = {3},
  pages = {397--399},
  year = {1974},
  doi = {10.1109/TIT.1974.1055219}
}

@inproceedings{xiao2024streaming,
  title = {Efficient Streaming Language Models with Attention Sinks},
  author = {Guangxuan Xiao and Yuandong Tian and Beidi Chen and Song Han and Mike Lewis},
  booktitle = {International Conference on Learning Representations},
  year = {2024},
  url = {https://arxiv.org/abs/2309.17453}
}

@inproceedings{qiu2025gated,
  title = {Gated Attention for Large Language Models: Non-linearity, Sparsity, and Attention-Sink-Free},
  author = {Zihan Qiu and Zekun Wang and Bo Zheng and Zeyu Huang and Kaiyue Wen and Songlin Yang and Rui Men and Le Yu and Fei Huang and Suozhi Huang and Dayiheng Liu and Jingren Zhou and Junyang Lin},
  year = {2025},
  booktitle = {Advances in Neural Information Processing Systems},
  volume = {38},
  url = {https://proceedings.neurips.cc/paper_files/paper/2025/hash/904e89bb4e632e75fb47f093b620b257-Abstract-Conference.html}
}

@inproceedings{huang2019gpipe,
  title = {{GPipe}: Efficient Training of Giant Neural Networks using Pipeline Parallelism},
  author = {Yanping Huang and Youlong Cheng and Ankur Bapna and Orhan Firat and Mia Xu Chen and Dehao Chen and HyoukJoong Lee and Jiquan Ngiam and Quoc V. Le and Yonghui Wu and Zhifeng Chen},
  booktitle = {Advances in Neural Information Processing Systems},
  volume = {32},
  year = {2019}
}

@inproceedings{narayanan2019pipedream,
  title = {{PipeDream}: Generalized Pipeline Parallelism for {DNN} Training},
  author = {Deepak Narayanan and Aaron Harlap and Amar Phanishayee and Vivek Seshadri and Nikhil R. Devanur and Gregory R. Ganger and Phillip B. Gibbons and Matei Zaharia},
  booktitle = {Proceedings of the 27th ACM Symposium on Operating Systems Principles},
  pages = {1--15},
  year = {2019},
  doi = {10.1145/3341301.3359646}
}

@inproceedings{vogels2019powersgd,
  title = {{PowerSGD}: Practical Low-Rank Gradient Compression for Distributed Optimization},
  author = {Thijs Vogels and Sai Praneeth Karimireddy and Martin Jaggi},
  booktitle = {Advances in Neural Information Processing Systems},
  volume = {32},
  year = {2019},
  url = {https://proceedings.neurips.cc/paper/2019/hash/d9fbed9da256e344c1fa46bb46c34c5f-Abstract.html}
}

@misc{shazeer2020glu,
  title = {{GLU} Variants Improve Transformer},
  author = {Noam Shazeer},
  year = {2020},
  eprint = {2002.05202},
  archivePrefix = {arXiv},
  primaryClass = {cs.LG},
  url = {https://arxiv.org/abs/2002.05202}
}

@inproceedings{ryabinin2023swarm,
  title = {{SWARM} Parallelism: Training Large Models Can Be Surprisingly Communication-Efficient},
  author = {Max Ryabinin and Tim Dettmers and Michael Diskin and Alexander Borzunov},
  booktitle = {Proceedings of the 40th International Conference on Machine Learning},
  volume = {202},
  series = {Proceedings of Machine Learning Research},
  pages = {29416--29440},
  year = {2023},
  url = {https://proceedings.mlr.press/v202/ryabinin23a.html}
}

@inproceedings{alistarh2017qsgd,
  title = {{QSGD}: Communication-Efficient {SGD} via Gradient Quantization and Encoding},
  author = {Dan Alistarh and Demjan Grubic and Jerry Li and Ryota Tomioka and Milan Vojnovic},
  booktitle = {Advances in Neural Information Processing Systems},
  volume = {30},
  year = {2017},
  url = {https://proceedings.neurips.cc/paper_files/paper/2017/hash/6c340f25839e6acdc73414517203f5f0-Abstract.html}
}

@inproceedings{wang2021pufferfish,
  title = {{Pufferfish}: Communication-Efficient Models at No Extra Cost},
  author = {Hongyi Wang and Saurabh Agarwal and Dimitris Papailiopoulos},
  booktitle = {Proceedings of Machine Learning and Systems},
  volume = {3},
  pages = {365--386},
  year = {2021},
  url = {https://proceedings.mlsys.org/paper_files/paper/2021/hash/94cb28874a503f34b3c4a41bddcea2bd-Abstract.html}
}

@inproceedings{bian2024activations,
  title = {Does Compressing Activations Help Model Parallel Training?},
  author = {Song Bian and Dacheng Li and Hongyi Wang and Eric P. Xing and Shivaram Venkataraman},
  booktitle = {Proceedings of Machine Learning and Systems},
  volume = {6},
  pages = {239--252},
  year = {2024},
  url = {https://proceedings.mlsys.org/paper_files/paper/2024/hash/71381211d0abef73ed1887b83c4547b1-Abstract-Conference.html}
}

@inproceedings{penedo2024fineweb,
  title = {The {FineWeb} Datasets: Decanting the Web for the Finest Text Data at Scale},
  author = {Guilherme Penedo and Hynek Kydl{\'{i}}{\v{c}}ek and {Ben allal}, Loubna and Anton Lozhkov and Margaret Mitchell and Colin Raffel and {Von Werra}, Leandro and Thomas Wolf},
  booktitle = {Advances in Neural Information Processing Systems},
  volume = {37},
  year = {2024},
  url = {https://arxiv.org/abs/2406.17557}
}

@article{raffel2020t5,
  title = {Exploring the Limits of Transfer Learning with a Unified Text-to-Text Transformer},
  author = {Colin Raffel and Noam Shazeer and Adam Roberts and Katherine Lee and Sharan Narang and Michael Matena and Yanqi Zhou and Wei Li and Peter J. Liu},
  journal = {Journal of Machine Learning Research},
  volume = {21},
  number = {140},
  pages = {1--67},
  year = {2020},
  url = {https://www.jmlr.org/papers/v21/20-074.html}
}

@inproceedings{loshchilov2019adamw,
  title = {Decoupled Weight Decay Regularization},
  author = {Ilya Loshchilov and Frank Hutter},
  booktitle = {International Conference on Learning Representations},
  year = {2019},
  url = {https://arxiv.org/abs/1711.05101}
}

@inproceedings{ashkboos2024slicegpt,
  title = {{SliceGPT}: Compress Large Language Models by Deleting Rows and Columns},
  author = {Saleh Ashkboos and Maximilian L. Croci and Marcelo Gennari do Nascimento and Torsten Hoefler and James Hensman},
  booktitle = {International Conference on Learning Representations},
  year = {2024},
  url = {https://arxiv.org/abs/2401.15024}
}

@inproceedings{chen2021drone,
  title = {{DRONE}: Data-aware Low-rank Compression for Large {NLP} Models},
  author = {Patrick Chen and Hsiang-Fu Yu and Inderjit S. Dhillon and Cho-Jui Hsieh},
  booktitle = {Advances in Neural Information Processing Systems},
  volume = {34},
  year = {2021},
  url = {https://proceedings.neurips.cc/paper/2021/hash/f56de5ef149cf0aedcc8f4797031e229-Abstract.html}
}

@inproceedings{wang2025svdllm,
  title = {{SVD-LLM}: Truncation-aware Singular Value Decomposition for Large Language Model Compression},
  author = {Xin Wang and Yu Zheng and Zhongwei Wan and Mi Zhang},
  booktitle = {International Conference on Learning Representations},
  year = {2025},
  url = {https://arxiv.org/abs/2403.07378v5}
}

@misc{yuan2025asvd,
  title = {{ASVD}: Activation-aware Singular Value Decomposition for Compressing Large Language Models},
  author = {Zhihang Yuan and Yuzhang Shang and Yue Song and Dawei Yang and Qiang Wu and Yan Yan and Guangyu Sun},
  year = {2025},
  eprint = {2312.05821},
  archivePrefix = {arXiv},
  primaryClass = {cs.CL},
  note = {Version 5; originally submitted in 2023},
  url = {https://arxiv.org/abs/2312.05821v5}
}

@inproceedings{zhang2023adalora,
  title = {Adaptive Budget Allocation for Parameter-Efficient Fine-Tuning},
  author = {Qingru Zhang and Minshuo Chen and Alexander Bukharin and Pengcheng He and Yu Cheng and Weizhu Chen and Tuo Zhao},
  booktitle = {International Conference on Learning Representations},
  year = {2023},
  url = {https://openreview.net/forum?id=lq62uWRJjiY}
}

@inproceedings{hu2022lora,
  title = {{LoRA}: Low-Rank Adaptation of Large Language Models},
  author = {Edward J. Hu and Yelong Shen and Phillip Wallis and Zeyuan Allen-Zhu and Yuanzhi Li and Shean Wang and Lu Wang and Weizhu Chen},
  booktitle = {International Conference on Learning Representations},
  year = {2022},
  url = {https://openreview.net/forum?id=nZeVKeeFYf9}
}

@inproceedings{zhao2024galore,
  title = {{GaLore}: Memory-Efficient {LLM} Training by Gradient Low-Rank Projection},
  author = {Jiawei Zhao and Zhenyu Zhang and Beidi Chen and Zhangyang Wang and Anima Anandkumar and Yuandong Tian},
  booktitle = {Proceedings of the 41st International Conference on Machine Learning},
  series = {Proceedings of Machine Learning Research},
  volume = {235},
  pages = {61121--61143},
  year = {2024},
  publisher = {PMLR},
  url = {https://proceedings.mlr.press/v235/zhao24s.html}
}

@misc{gurari2018tiny,
  title = {Gradient Descent Happens in a Tiny Subspace},
  author = {Guy Gur-Ari and Daniel A. Roberts and Ethan Dyer},
  year = {2018},
  eprint = {1812.04754},
  archivePrefix = {arXiv},
  primaryClass = {cs.LG},
  url = {https://arxiv.org/abs/1812.04754}
}

@article{eckart1936approximation,
  title = {The Approximation of One Matrix by Another of Lower Rank},
  author = {Carl Eckart and Gale Young},
  journal = {Psychometrika},
  volume = {1},
  number = {3},
  pages = {211--218},
  year = {1936},
  doi = {10.1007/BF02288367}
}

@article{fan1949eigenvalues,
  title = {On a Theorem of {Weyl} Concerning Eigenvalues of Linear Transformations {I}},
  author = {Ky Fan},
  journal = {Proceedings of the National Academy of Sciences},
  volume = {35},
  number = {11},
  pages = {652--655},
  year = {1949},
  doi = {10.1073/pnas.35.11.652}
}

@misc{avraham2026agora,
  title = {Agora: Collective and Permissionless Internet-Scale Pretraining of Large Language Models},
  author = {Gil Avraham and Violetta Shevchenko and Hadi Mohaghegh Dolatabadi and Karol Pajak and James Snewin and Harry Xi and Rodney O'Donnell and Thalaiyasingam Ajanthan and Sameera Ramasinghe and Chamin Hewa Koneputugodage and Shamane Siriwardhana and Alexander Long},
  year = {2026},
  eprint = {2607.13332},
  archivePrefix = {arXiv},
  url = {https://arxiv.org/abs/2607.13332}
}

@inproceedings{ainslie2023gqa,
  title = {{GQA}: Training Generalized Multi-Query Transformer Models from Multi-Head Checkpoints},
  author = {Joshua Ainslie and James Lee-Thorp and Michiel de Jong and Yury Zemlyanskiy and Federico Lebron and Sumit Sanghai},
  booktitle = {Proceedings of the 2023 Conference on Empirical Methods in Natural Language Processing},
  year = {2023},
  pages = {4895--4901},
  doi = {10.18653/v1/2023.emnlp-main.298},
  url = {https://aclanthology.org/2023.emnlp-main.298/}
}

@article{schonemann1966procrustes,
  title = {A Generalized Solution of the Orthogonal Procrustes Problem},
  author = {Peter H. Sch{\"o}nemann},
  journal = {Psychometrika},
  volume = {31},
  number = {1},
  pages = {1--10},
  year = {1966},
  doi = {10.1007/BF02289451}
}

@misc{grattafiori2024llama3,
  title = {The {Llama 3} Herd of Models},
  author = {Aaron Grattafiori and Abhimanyu Dubey and Abhinav Jauhri and Abhinav Pandey and Abhishek Kadian and others},
  year = {2024},
  eprint = {2407.21783},
  archivePrefix = {arXiv},
  url = {https://arxiv.org/abs/2407.21783}
}

@inproceedings{hoffmann2022chinchilla,
  title = {Training Compute-Optimal Large Language Models},
  author = {Jordan Hoffmann and Sebastian Borgeaud and Arthur Mensch and Elena Buchatskaya and Trevor Cai and Eliza Rutherford and Diego de Las Casas and Lisa Anne Hendricks and Johannes Welbl and Aidan Clark and Tom Hennigan and Eric Noland and Katie Millican and George van den Driessche and Bogdan Damoc and Aurelia Guy and Simon Osindero and Karen Simonyan and Erich Elsen and Jack W. Rae and Oriol Vinyals and Laurent Sifre},
  booktitle = {Advances in Neural Information Processing Systems},
  volume = {35},
  year = {2022},
  url = {https://arxiv.org/abs/2203.15556}
}

@misc{biderman2024evaluation,
  title = {Lessons from the Trenches on Reproducible Evaluation of Language Models},
  author = {Stella Biderman and Hailey Schoelkopf and Lintang Sutawika and Leo Gao and Jonathan Tow and Baber Abbasi and others},
  year = {2024},
  eprint = {2405.14782},
  archivePrefix = {arXiv},
  url = {https://arxiv.org/abs/2405.14782}
}

@misc{clark2018arc,
  title = {Think You Have Solved Question Answering? Try {ARC}, the {AI2} Reasoning Challenge},
  author = {Peter Clark and Isaac Cowhey and Oren Etzioni and Tushar Khot and Ashish Sabharwal and Carissa Schoenick and Oyvind Tafjord},
  year = {2018},
  eprint = {1803.05457},
  archivePrefix = {arXiv},
  url = {https://arxiv.org/abs/1803.05457}
}

@inproceedings{bisk2020piqa,
  title = {{PIQA}: Reasoning about Physical Commonsense in Natural Language},
  author = {Yonatan Bisk and Rowan Zellers and Ronan Le Bras and Jianfeng Gao and Yejin Choi},
  booktitle = {Proceedings of the AAAI Conference on Artificial Intelligence},
  year = {2020},
  url = {https://arxiv.org/abs/1911.11641}
}

@inproceedings{zellers2019hellaswag,
  title = {{HellaSwag}: Can a Machine Really Finish Your Sentence?},
  author = {Rowan Zellers and Ari Holtzman and Yonatan Bisk and Ali Farhadi and Yejin Choi},
  booktitle = {Proceedings of the 57th Annual Meeting of the Association for Computational Linguistics},
  year = {2019},
  doi = {10.18653/v1/P19-1472},
  url = {https://aclanthology.org/P19-1472/}
}

@inproceedings{rajabi2026randomright,
  title = {Random but Right: A Geometric Explanation for Efficient {LLM} Training},
  author = {Sahar Rajabi and Nayeema Nonta and Sirisha Rambhatla},
  booktitle = {ICLR Workshop on Geometry-grounded Representation Learning and Generative Modeling},
  year = {2026},
  url = {https://openreview.net/forum?id=79FGd2bYnJ}
}

@inproceedings{rajabi2026principled,
  title = {Principled Randomized Exploration of Gradient Subspaces for Efficient {LLM} Training},
  author = {Sahar Rajabi and Nayeema Nonta and Sirisha Rambhatla},
  booktitle = {ICLR Workshop on Deep Generative Model in Machine Learning: Theory, Principle and Efficacy},
  year = {2026},
  url = {https://openreview.net/forum?id=vhd6SMnkI6}
}

@misc{rajabi2026geometrically,
  title = {Geometrically Principled Randomized Optimization for Efficient {LLM} Training},
  author = {Sahar Rajabi and Nayeema Nonta and Sirisha Rambhatla},
  year = {2026},
  eprint = {2510.01878},
  archivePrefix = {arXiv},
  note = {Version 2},
  url = {https://arxiv.org/abs/2510.01878v2}
}

@misc{thomas2026nosubspace,
  title = {No Subspace to Track: Non-Identifiability and Optimizer State in Low-Rank Training},
  author = {Noel Thomas},
  year = {2026},
  eprint = {2607.05872},
  archivePrefix = {arXiv},
  note = {Version 2},
  url = {https://arxiv.org/abs/2607.05872v2}
}

@article{marchenko1967distribution,
  title = {Distribution of Eigenvalues for Some Sets of Random Matrices},
  author = {V. A. Marchenko and L. A. Pastur},
  journal = {Mathematics of the USSR-Sbornik},
  volume = {1},
  number = {4},
  pages = {457--483},
  year = {1967},
  doi = {10.1070/SM1967v001n04ABEH001994}
}

@article{hubert1985comparing,
  title = {Comparing Partitions},
  author = {Lawrence Hubert and Phipps Arabie},
  journal = {Journal of Classification},
  volume = {2},
  number = {1},
  pages = {193--218},
  year = {1985},
  doi = {10.1007/BF01908075}
}

@inproceedings{ng2001spectral,
  title = {On Spectral Clustering: Analysis and an Algorithm},
  author = {Andrew Y. Ng and Michael I. Jordan and Yair Weiss},
  booktitle = {Advances in Neural Information Processing Systems},
  volume = {14},
  pages = {849--856},
  year = {2001}
}

@article{yomdin1987resolution,
  title = {{$C^k$}-resolution of semialgebraic mappings. {A}ddendum to: {V}olume growth and entropy},
  author = {Yosef Yomdin},
  journal = {Israel Journal of Mathematics},
  volume = {57},
  number = {3},
  pages = {301--317},
  year = {1987}
}

@incollection{gromov1987entropy,
  title = {Entropy, homology and semialgebraic geometry},
  author = {Mikhael Gromov},
  booktitle = {S{\'e}minaire Bourbaki, Vol.\ 1985/86},
  series = {Ast{\'e}risque},
  volume = {145--146},
  pages = {225--240},
  year = {1987}
}

@article{pila2006rational,
  title = {The rational points of a definable set},
  author = {Jonathan Pila and Alex J. Wilkie},
  journal = {Duke Mathematical Journal},
  volume = {133},
  number = {3},
  pages = {591--616},
  year = {2006}
}

@book{vandendries1998tame,
  title = {Tame Topology and O-minimal Structures},
  author = {Lou van den Dries},
  series = {London Mathematical Society Lecture Note Series},
  volume = {248},
  publisher = {Cambridge University Press},
  address = {Cambridge},
  year = {1998}
}

@article{vandendries1994elementary,
  title = {The elementary theory of restricted analytic fields with exponentiation},
  author = {Lou van den Dries and Angus Macintyre and David Marker},
  journal = {Annals of Mathematics},
  volume = {140},
  number = {1},
  pages = {183--205},
  year = {1994}
}

@inproceedings{chee2023quip,
  title = {{QuIP}: 2-Bit Quantization of Large Language Models With Guarantees},
  author = {Jerry Chee and Yaohui Cai and Volodymyr Kuleshov and Christopher De Sa},
  booktitle = {Advances in Neural Information Processing Systems},
  volume = {36},
  year = {2023}
}

@misc{elhage2023privileged,
  title = {Privileged Bases in the Transformer Residual Stream},
  author = {Nelson Elhage and Robert Lasenby and Christopher Olah},
  howpublished = {Transformer Circuits Thread},
  year = {2023},
  url = {https://transformer-circuits.pub/2023/privileged-basis/index.html}
}

@incollection{ball1997elementary,
  title = {An Elementary Introduction to Modern Convex Geometry},
  author = {Keith Ball},
  booktitle = {Flavors of Geometry},
  editor = {Silvio Levy},
  series = {Mathematical Sciences Research Institute Publications},
  volume = {31},
  pages = {1--58},
  publisher = {Cambridge University Press},
  year = {1997}
}
